\documentclass{article}

\usepackage[preprint]{icml2027}

\usepackage{url}
\usepackage{latexsym}
\usepackage[T1]{fontenc}
\usepackage[utf8]{inputenc}
\usepackage{microtype}
\usepackage{inconsolata}
\usepackage{graphicx}
\usepackage{array}
\usepackage{booktabs}
\usepackage{multirow}
\usepackage{placeins}
\usepackage{subcaption}
\usepackage[svgnames]{xcolor}
\usepackage{etoc}
\graphicspath{{figures/}{sections/diagrams/}} 

\usepackage{amsthm}
\usepackage{thmtools}
\usepackage{thm-restate}
\usepackage{amsmath}
\usepackage{amssymb}
\usepackage{mathtools}
\usepackage{dsfont} 
\usepackage{bm}
\usepackage{mathrsfs}
\usepackage{xspace} 

\usepackage[ruled,linesnumbered,algo2e]{algorithm2e}

\usepackage{xparse}
\usepackage{refcount} 

\usepackage[shortlabels,inline]{enumitem}
\setlist[itemize]{nosep,leftmargin=1.5em}
\setlist[enumerate]{nosep,leftmargin=2.0em,font=\normalfont}
\setlist[description]{font=\normalfont,labelindent=0.5em,leftmargin=1.5em}

\usepackage{tikz}
\usetikzlibrary{
    arrows.meta,
    calc,
    positioning,
    fit,
    decorations.pathreplacing,
    shapes.geometric
}

\usepackage{hyperref}
\hypersetup{%
    pdfborder={0 0 0},
    colorlinks=true,
    linkcolor={Red},
    urlcolor={Black},
    citecolor={Blue},
    linktoc=all,
}
\usepackage[noabbrev,capitalize]{cleveref} 

\theoremstyle{plain}
\newtheorem{theorem}{Theorem} 
\newtheorem{lemma}[theorem]{Lemma} %
\theoremstyle{definition} %
\newtheorem{definition}{Definition} 
\newtheorem{example}{Example} 
\newtheorem{setup}{Setup} 
\newtheorem{remark}{Remark} 
\theoremstyle{remark} %
\renewcommand*{\proofname}{\normalfont\bfseries Proof}%

\crefname{equation}{Eq.}{Eqs.}
\crefname{assumption}{Assumption}{Assumptions}
\crefname{claim}{Claim}{Claims}
\crefname{algocf}{Algorithm}{Algorithms}
\newcommand{\crefrangeconjunction}{--}

\makeatletter
\renewenvironment{proof}[1][\proofname]{\par
    \pushQED{\qed}%
    \normalfont \topsep6\p@\@plus6\p@\relax
    \trivlist
    \item[\hskip\labelsep
        \normalfont\bfseries 
        #1\@addpunct{.}]\ignorespaces
}{
    \popQED\endtrivlist\@endpefalse
}
\makeatother

\crefalias{enumi}{pureitem} 
\crefalias{enumii}{pureitem}
\crefalias{enumiii}{pureitem}
\crefalias{enumiv}{pureitem}
\crefformat{pureitem}
    {#2\textcolor{black}{#1}#3}
\crefrangeformat{pureitem}
    {#3\textcolor{black}{#1}#4\crefrangeconjunction#5\textcolor{black}{#2}#6}
\crefmultiformat{pureitem}
    {#2\textcolor{black}{#1}#3}%
    { and #2\textcolor{black}{#1}#3}%
    {, #2\textcolor{black}{#1}#3}%
    {, and #2\textcolor{black}{#1}#3}
\crefrangemultiformat{pureitem}
    {#3\textcolor{black}{#1}#4\crefrangeconjunction#5\textcolor{black}{#2}#6}%
    { and #3\textcolor{black}{#1}#4\crefrangeconjunction#5\textcolor{black}{#2}#6}%
    {, #3\textcolor{black}{#1}#4\crefrangeconjunction#5\textcolor{black}{#2}#6}%
    {, and #3\textcolor{black}{#1}#4\crefrangeconjunction#5\textcolor{black}{#2}#6}

\usepackage[mathscr]{eucal} 
\hypersetup{pdfencoding=unicode} 
\usepackage{stackengine} 
\usepackage{cancel}
\usepackage{extarrows}

\newcommand{\vx}{\bm{x}}
\newcommand{\vy}{\bm{y}}
\newcommand{\vq}{\bm{q}}
\newcommand{\vk}{\bm{k}}
\newcommand{\vv}{\bm{v}}
\newcommand{\vo}{\bm{o}}
\newcommand{\vz}{\bm{z}}
\newcommand{\vt}{\bm{t}}
\newcommand{\vl}{\bm{l}}
\newcommand{\vw}{\bm{w}}
\newcommand{\vu}{\bm{u}}
\newcommand{\vp}{\bm{p}}

\newcommand{\vb}{\bm{b}}
\newcommand{\vc}{\bm{c}}
\newcommand{\vg}{\bm{g}}
\newcommand{\vh}{\bm{h}}

\newcommand{\ve}{\bm{e}}
\newcommand{\vd}{\bm{d}}
\newcommand{\vxi}{\bm{\xi}}
\newcommand{\vtau}{\bm{\tau}}
\newcommand{\vmu}{\bm{\mu}}

\newcommand{\vpi}{\bm{\pi}}
\newcommand{\vbeta}{\bm{\beta}}

\newcommand{\vzeta}{\bm{\zeta}}
\newcommand{\vvartheta}{\bm{\vartheta}}
\newcommand{\vtheta}{\bm{\theta}}

\newcommand{\vzero}{\bm{0}}

\newcommand{\mX}{\bm{X}}
\newcommand{\mW}{\bm{W}}
\newcommand{\mQ}{\bm{Q}}
\newcommand{\mK}{\bm{K}}
\newcommand{\mV}{\bm{V}}
\newcommand{\mO}{\bm{O}}
\newcommand{\mR}{\bm{R}}
\newcommand{\mM}{\bm{M}}
\newcommand{\mI}{\bm{I}}
\newcommand{\mG}{\bm{G}}
\newcommand{\mSigma}{\bm{\Sigma}}
\newcommand{\mP}{\bm{P}}
\newcommand{\mPi}{\bm{\Pi}}
\newcommand{\mH}{\bm{H}}
\newcommand{\mL}{\bm{L}}
\newcommand{\mJ}{\bm{J}}
\newcommand{\mC}{\bm{C}}
\newcommand{\mD}{\bm{D}}

\newcommand{\mU}{\bm{U}}

\newcommand{\mF}{\bm{F}}
\newcommand{\mA}{\bm{A}}
\newcommand{\mB}{\bm{B}}
\newcommand{\mY}{\bm{Y}}

\newcommand{\mGamma}{\bm{\Gamma}}
\newcommand{\mXi}{\bm{\Xi}}
\newcommand{\mzero}{\bm{0}}

\newcommand{\fC}{\mathcal{C}}
\newcommand{\fH}{\mathcal{H}}
\newcommand{\fJ}{\mathcal{J}}

\newcommand{\fF}{\mathcal{F}}

\newcommand{\fN}{\mathcal{N}}
\newcommand{\fK}{\mathcal{K}}

\newcommand{\fE}{\mathcal{E}}

\newcommand{\fW}{\mathcal{W}}
\newcommand{\fV}{\mathcal{V}}

\newcommand{\fG}{\mathcal{G}}
\newcommand{\fO}{\mathcal{O}}
\newcommand{\fQ}{\mathcal{Q}}
\newcommand{\fU}{\mathcal{U}}
\newcommand{\fZ}{\mathcal{Z}}

\newcommand{\RR}{\mathbb{R}}
\newcommand{\ZZ}{\mathbb{Z}}
\newcommand{\NN}{\mathbb{N}}

\newcommand{\ii}{\mathrm{i}}

\DeclareMathOperator{\PP}{\mathbb{P}}
\DeclareMathOperator{\EE}{\mathbb{E}}

\DeclareMathOperator{\Cov}{\mathrm{Cov}}

\DeclareMathOperator{\1}{\mathds{1}}

\DeclareMathOperator{\vectorize}{vec}
\DeclareMathOperator{\range}{range}
\DeclareMathOperator{\Lip}{Lip}

\newcommand{\set}[1]{\left\{#1\right\}}
\newcommand{\floor}[1]{\left\lfloor#1\right\rfloor}

\DeclarePairedDelimiter{\norm}{\lVert}{\rVert}
\DeclarePairedDelimiterXPP{\normop}[1]{}{\lVert}{\rVert}{_{\mathrm{op}}}{#1}
\DeclarePairedDelimiterXPP{\normfro}[1]{}{\lVert}{\rVert}{_{\mathrm{F}}}{#1}

\newcommand{\transpose}{{\mkern-1.0mu\mathsf{T}}}

\newcommand{\pinv}{{\dagger}}
\newcommand{\dif}{\mathop{}\!\mathrm{d}}
\newcommand{\bigO}{\fO}

\newcommand{\iid}{\mathrel{\overset{\mathrm{iid}}{\sim}}}

\newcommand{\given}{%
    \ifnum\currentgrouptype=16\relax
        \;\middle|\;%
    \else
        \mid
    \fi
}

\makeatletter
\newcommand*\convergeto@gap{0.1ex}
\newcommand*\convergeto@stack[2]{%
    \mathrel{%
        \begingroup
            \stackMath
            \stackon[\convergeto@gap]
                {\textstyle #1}
                {\scriptstyle #2}%
        \endgroup
    }%
}
\newcommand*\xtocommand[3][\longrightarrow]{%
    \newcommand*#2{%
        \convergeto@stack{#1}{#3}%
    }%
}
\makeatother

\xtocommand{\asto}{\mathrm{a.s.}}
\xtocommand{\pto}{\mathbb{P}}
\xtocommand{\dto}{\mathrm{d}}

\newcommand{\rowwise}{\fZ}

\newcommand{\DeclareSansMathOperator}[2]{\DeclareMathOperator{#1}{\mathsf{#2}}}
\DeclareSansMathOperator{\softmax}{Softmax}
\DeclareSansMathOperator{\Law}{Law}
\DeclareSansMathOperator{\Uniq}{Uniq}
\DeclareSansMathOperator{\Dup}{Dup}
\DeclareSansMathOperator{\Trunc}{Trunc}
\DeclareSansMathOperator{\ATTN}{Attn}
\DeclareSansMathOperator{\Norm}{Norm}
\DeclareSansMathOperator{\RMSNorm}{RMSNorm}
\DeclareSansMathOperator{\LayerNorm}{LayerNorm}

\ExplSyntaxOn
\prop_new:N \g__inf_base_prop
\NewDocumentCommand{\infcommand}{mm}{
    \newcommand{#1}{\mathring{#2}}
    \prop_gput:Nnn \g__inf_base_prop {#1}{#2}
}
\cs_new_protected:Npn \__inf_ring_accent:Nn #1#2 {
    \mathring{#1{#2}}
}
\cs_new_protected:Npn \__inf_apply_accent:Nn #1#2 {
    \prop_get:NnNTF \g__inf_base_prop {#2} \l_tmpa_tl
        {\exp_args:NNV \__inf_ring_accent:Nn #1 \l_tmpa_tl}
        {#1{#2}}
}
\NewDocumentCommand{\infaccentcommand}{m}{
    \cs_if_exist:cF {__inf_original_\cs_to_str:N #1}{
        \cs_new_eq:cN {__inf_original_\cs_to_str:N #1} #1
        \RenewDocumentCommand #1 {m}{
            \exp_args:Nc \__inf_apply_accent:Nn
                {__inf_original_\cs_to_str:N #1}{##1}
        }
    }
}
\ExplSyntaxOff

\makeatletter
\newcommand{\doubleoverline}[1]{\mathpalette\doubleoverline@{#1}}
\newcommand{\doubleoverline@}[2]{%
    \begingroup
        \setbox0=\hbox{$\m@th#1\overline{#2}$}%
        \ht0=\dimexpr\ht0-0.15ex\relax
        \overline{\box0}\endgroup}
\makeatother

\infaccentcommand{\widehat}
\infaccentcommand{\widetilde}
\infaccentcommand{\overline}
\infaccentcommand{\doubleoverline}

\infcommand{\infp}{p}
\infcommand{\infvp}{\vp}
\infcommand{\infvy}{\vy}
\infcommand{\infpi}{\pi}
\infcommand{\infvpi}{\vpi}
\infcommand{\inftheta}{\theta}
\infcommand{\infvtheta}{\vtheta}
\infcommand{\infvartheta}{\vartheta}
\infcommand{\infvvartheta}{\vvartheta}
\infcommand{\infvx}{\vx}
\infcommand{\infvz}{\vz}
\infcommand{\infvo}{\vo}
\infcommand{\infvg}{\vg}
\infcommand{\infvh}{\vh}
\infcommand{\infvv}{\vv}
\infcommand{\infvu}{\vu}
\infcommand{\infvt}{\vt}
\infcommand{\infvmu}{\vmu}
\infcommand{\infX}{X}
\infcommand{\infO}{O}
\infcommand{\infU}{U}
\infcommand{\infH}{H}
\infcommand{\infT}{T}
\infcommand{\infY}{Y}
\infcommand{\infV}{V}
\infcommand{\infG}{G}
\infcommand{\infZ}{Z}
\infcommand{\infGamma}{\Gamma}
\infcommand{\infR}{R}
\infcommand{\infF}{F}
\infcommand{\infP}{P}
\infcommand{\infA}{A}
\infcommand{\infB}{B}
\infcommand{\infmu}{\mu}
\infcommand{\infd}{d}
\infcommand{\infm}{m}
\infcommand{\infsigma}{\sigma}
\infcommand{\infmP}{\mP}
\infcommand{\infmA}{\mA}
\infcommand{\infmO}{\mO}
\infcommand{\infmSigma}{\mSigma}
\infcommand{\infSigma}{\Sigma}
\infcommand{\infvc}{\vc}
\infcommand{\inftau}{\tau}
\infcommand{\infmL}{\mL}
\infcommand{\infvl}{\vl}
\infcommand{\infmG}{\mG}
\infcommand{\infmGamma}{\mGamma}
\infcommand{\infmR}{\mR}
\infcommand{\infmF}{\mF}
\infcommand{\infmJ}{\mJ}

\newcommand{\rolecommand}[2]{\newcommand{#1}{\mathrm{#2}}}
\newcommand{\role}{\bullet}
\rolecommand{\Qrole}{Q}
\rolecommand{\Krole}{K}
\rolecommand{\Vrole}{V}
\rolecommand{\Orole}{O}
\rolecommand{\Frole}{F}
\rolecommand{\prole}{p}

\newcommand{\tpcommand}[2]{\newcommand{#1}{\text{#2}\xspace}}

\newcommand{\sufDot}{\texorpdfstring{%
    \textsubscript{\raisebox{-0.3ex}{\scalebox{1.5}{\textbullet}}}}{•}} 
\newcommand{\sufPlus}{\texorpdfstring{\textsuperscript{+}}{⁺}} 
\newcommand{\sufDotPlus}{\texorpdfstring{\sufDot\hspace{-0.3em}\sufPlus}{•⁺}}

\newcommand{\textsfsc}[1]{{\fontencoding{T1}\fontfamily{XCharter-TLF}\scshape #1}}
\newcommand{\NetsorCore}{\texorpdfstring{\textsfsc{Netsor}}{Netsor}}
\tpcommand{\Netsor}{\NetsorCore}
\tpcommand{\NetsorPlus}{\NetsorCore\sufPlus}
\tpcommand{\NetsorDot}{\NetsorCore\sufDot}
\tpcommand{\NetsorDotPlus}{\NetsorCore\sufDotPlus}

\newcommand{\MatMulCore}{\texorpdfstring{\texttt{MatMul}}{MatMul}}
\tpcommand{\MatMul}{\MatMulCore}

\newcommand{\NonlinCore}{\texorpdfstring{\texttt{Nonlin}}{Nonlin}}
\tpcommand{\Nonlin}{\NonlinCore}
\tpcommand{\NonlinPlus}{\NonlinCore\sufPlus}
\tpcommand{\NonlinDot}{\NonlinCore\sufDot}
\tpcommand{\NonlinDotPlus}{\NonlinCore\sufDotPlus}

\newcommand{\MomentCore}{\texorpdfstring{\texttt{Moment}}{Moment}}
\tpcommand{\Moment}{\MomentCore}
\tpcommand{\MomentDot}{\MomentCore\sufDot}

\newcommand{\DotScoreCore}{\texorpdfstring{\texttt{DotScore}}{DotScore}}
\tpcommand{\DotScore}{\DotScoreCore}

\newcommand{\ZInitCore}{\texorpdfstring{\texttt{ZInit}}{ZInit}}
\tpcommand{\ZInit}{\ZInitCore}

\newcommand{\ZMatMulCore}{\texorpdfstring{\texttt{ZMatMul}}{ZMatMul}}
\tpcommand{\ZMatMul}{\ZMatMulCore}

\newcommand{\ZNonlinCore}{\texorpdfstring{\texttt{ZNonlin}}{ZNonlin}}
\tpcommand{\ZNonlin}{\ZNonlinCore}
\tpcommand{\ZNonlinPlus}{\ZNonlinCore\sufPlus}
\tpcommand{\ZNonlinDot}{\ZNonlinCore\sufDot}
\tpcommand{\ZNonlinDotPlus}{\ZNonlinCore\sufDotPlus}

\newcommand{\ZMomentCore}{\texorpdfstring{\texttt{ZMoment}}{ZMoment}}
\tpcommand{\ZMoment}{\ZMomentCore}
\tpcommand{\ZMomentDot}{\ZMomentCore\sufDot}

\newcommand{\ZScoreCore}{\texorpdfstring{\texttt{ZScore}}{ZScore}}
\tpcommand{\ZScore}{\ZScoreCore}

\tpcommand{\Svar}{\textnormal{S-var}}
\tpcommand{\Xvar}{\textnormal{X-var}}
\tpcommand{\Gvar}{\textnormal{G-var}}

\NewDocumentCommand{\ihcommand}{m o m}{%
    \newcommand{#1}{%
        \texorpdfstring{%
            \IfNoValueTF{#2}
                {\textcolor{\colorEmph}{\textrm{#3}}}
                {\hyperref[#2]{\textcolor{\colorEmph}{\textrm{#3}}}}%
        }{#3}}%
}
\ihcommand{\ihMoments}[itm:ndp-proof-induction-empirical-moments]{Moments}
\ihcommand{\ihLaw}[itm:ndp-proof-induction-coordinate-laws]{Law}
\ihcommand{\ihScores}[itm:ndp-proof-induction-score-process]{Scores}
\ihcommand{\ihScalars}[itm:ndp-proof-induction-scalar-substitution]{Scalars}

\newcommand{\colorResNet}{MediumBlue}
\newcommand{\colorShared}{FireBrick}
\newcommand{\colorEmph}{MediumVioletRed}

\newcommand{\avg}{\mathrm{\scalebox{0.45}[0.55]{AVG}}}

\begin{document}

\twocolumn[
    \icmltitle{Infinite-Width Limit of Transformers via Tensor Programs}



  \icmlsetsymbol{correspond}{†}
    
  \begin{icmlauthorlist}
      \icmlauthor{Tansheng Zhu}{iiis}
      \icmlauthor{Jian Li}{iiis,correspond}
  \end{icmlauthorlist}

  \icmlaffiliation{iiis}{IIIS, Tsinghua University}

  \icmlcorrespondingauthor{Tansheng Zhu}{\mbox{zts25@mails.tsinghua.edu.cn}}
  \icmlcorrespondingauthor{Jian Li}{\mbox{lijian83@mail.tsinghua.edu.cn}}

  \icmlkeywords{Infinite-Width Limit, Attention, Transformer, Looped Transformer, Tensor Program}

  \vskip 0.3in
]



\printAffiliationsAndNotice{† Corresponding author.}  

\begin{abstract}
    Infinite-width limits provide tractable descriptions of neural network computations at random initialization.
Tensor Programs \citep{yang2019tensor1} provide a common framework for such analyses, but their original attention formulation uses $1/n$-scaled scalar dot-products with dimensionality $n$, which differs from the standard $1/\sqrt{n}$ scaling \citep{vaswani2017attention}.
In this paper, we introduce a tensor program language with $1/\sqrt{n}$-scaled scalar dot-products to preserve the randomness of attention scores throughout multi-layer Transformer computations.
We characterize the joint limiting distributions of attention scores, vector coordinates and empirical moments.
In contrast to the Tensor Program series, empirical moments can converge in distribution to nondeterministic random variables, because attention scores remain random and are shared across output coordinates.
We derive limiting distributions and provide sampling recipes for residual Transformers with feed-forward networks, multi-head and grouped-query attention, Pre-Norm, and looped Transformers.

\end{abstract}

\etocdepthtag.toc{mainmatter}

\section{Introduction}\label{sec:introduction}

Infinite-width analysis enables explicit calculations of neural network Gaussian process (NNGP) kernels \citep{neal1996bayesian,williams1996computing} and neural tangent kernels (NTKs) \citep{jacot2018neural}, and clarifies how parameter scaling affects training and feature learning.
The Tensor Programs series provides a common framework for these calculations across architectures by expressing network computations through matrix multiplication and coordinatewise operations \citep{yang2019tensor1,yang2020tensor2,yang2020tensor3,yang2021tensor2b}.
The framework also compares standard and NTK parametrizations with the maximal update parametrization ($\mu$P), which supports feature learning at infinite width \citep{yang2021tensor4}.

Computing infinite-width limiting distributions can help construct attention kernels for prediction \citep{hron2020infinite} and study signal propagation and trainability in Transformers \citep{dinan2023effective,cowsik2025geometric}.
However, a gap remains for standard attention with $1/\sqrt{n}$-scaled dot-products.
Earlier Tensor Program analyses use $n^{-1}\vq^\transpose\vk$, where $n$ is the query and key dimension, treating the score as an empirical average with a deterministic law-of-large-numbers limit \citep{yang2019tensor1}.
When query and key projections are independent and centered, this limit is zero, whereas the standard $n^{-1/2}\vq^\transpose\vk$ scaling \citep{vaswani2017attention} preserves fluctuations at the central-limit scale.
For a single attention layer with finitely many heads, \citet{sakai2025infinite} show that these random scores yield a Gaussian-mixture output distribution.
However, extending this analysis to Transformers requires tracking how randomness propagates through layers and carefully accounting for dependencies among vectors.

We introduce \NetsorDot, a tensor program language that extends \Netsor \citep{yang2019tensor1} with a \DotScore operation for $1/\sqrt{n}$-scaled scalar dot-products.
Under Gaussian initialization, we prove that the score history, finitely many coordinate slices and empirical moments converge jointly in distribution as $n\to\infty$, even when the program reuses matrices (\cref{thm:nd-master}).
The proof proceeds by induction over the program operations (\cref{app:ndp-proof}).

To let empirical statistics enter subsequent computations, we add the scalar operations of \NetsorPlus \citep{yang2019tensor1} to obtain \NetsorDotPlus.
These scalar outputs may retain randomness in the limit, whereas \NetsorPlus yields deterministic moment limits (\cref{thm:ndp-master}).
We apply both programs to compute infinite-width limiting distributions and give sampling recipes for Transformer architectures, including feed-forward networks, multi-head and grouped-query attention, looped Transformer and Pre-Norm with \mbox{LayerNorm} or \mbox{RMSNorm} (\cref{app:nd-examples,app:ndp-examples}).

The paper is structured as follows.
We begin with one- and two-layer attention in \cref{sec:attention-warmup}, introduce the tensor program framework and its Master Theorem in \cref{sec:nd-program}, and apply it to a residual Transformer in \cref{sec:transformer-limits}.
We present numerical comparisons in \cref{sec:experiments}.

\subsection{Related work}\label{sec:related-work}

\paragraph{Infinite-width analysis.}
At random initialization, early work established Gaussian-process descriptions of shallow networks \citep{neal1996bayesian,williams1996computing}; subsequent studies extended this correspondence to deep fully connected \citep{lee2018deep,matthews2018gaussian} and convolutional architectures \citep{novak2019bayesian}.
Related signal-propagation analyses study how correlations and gradients evolve with depth, connecting initialization scales to trainability \citep{poole2016exponential,schoenholz2017deep}.
Beyond initialization, the NTK regime \citep{jacot2018neural} and network linearization \citep{lee2019wide} describe kernel training dynamics, while mean-field limits track evolving parameter distributions in two-layer networks \citep{mei2018mean,sirignano2020mean}.
Tensor Programs unify Gaussian-process and NTK calculations across feed-forward and recurrent architectures \citep{yang2019tensor1,yang2020tensor2}, with extensions to neural matrix laws \citep{yang2020tensor3} and kernel training dynamics \citep{yang2021tensor2b}.

\paragraph{Limiting distribution of attention.}
For attention, the limiting distribution depends on score scaling and the number of heads.
Earlier program analyses use $1/n$ scaling and obtain deterministic limiting scores \citep{yang2019tensor1,yang2020tensor2,yang2021tensor2b}; \citet{hron2020infinite} derive Gaussian-process limits as the number of heads tends to infinity.
For $1/\sqrt{n}$ scaling with finitely many heads, \citet{sakai2025infinite} derive joint limits of scores and output coordinates at fixed indices and provide a sampling recipe for one attention layer, allowing projection reuse across scores.
Alongside these distributional results, other work studies signal propagation and trainability \citep{dinan2023effective,cowsik2025geometric}.
In a joint depth--width limit, \citet{noci2023shaped} derive stochastic differential equations for representation covariances under modified attention.
For training dynamics, \citet{bordelon2024infinite} study feature learning under different limits of width, head count and depth.
We extend the single-layer analysis to Transformers with finitely many layers and heads, accounting for recursive score dependence and matrix reuse across layers or loops.

\section{Warmup: Infinite-Width Attention}\label{sec:attention-warmup}

We begin with a two-layer, single-head attention network to illustrate how random scores propagate through successive layers.
We first reproduce the single-layer limiting law of \citet{sakai2025infinite}, then use the resulting output moments to analyze the second layer.

\paragraph{Setup and notation.}
We fix a single attention head and a sequence length $s$, and take the hidden dimension $n\to\infty$.
For each $\alpha\in[n]\coloneqq\set{1,\dots,n}$, we independently draw $(x_{1,\alpha}^0,\dots,x_{s,\alpha}^0)^\transpose\sim\fN(\vzero,\infmG^0)$, where $\infmG^0\succeq0$.
For all layers $\ell$ and $\role\in\set{\Qrole,\Krole,\Vrole}$, we draw mutually independent matrices $\mW_{\role}^\ell\in\RR^{n\times n}$ with i.i.d.\ $\fN(0,\sigma_{\role}^2/n)$ entries, independently of $\mX^0$.
We use the same variance parameters $\sigma^2_{\role}$ for all widths and layers.
Define $\vq_i^\ell=\mW_{\Qrole}^\ell\vx_i^{\ell-1}$, $\vk_i^\ell=\mW_{\Krole}^\ell\vx_i^{\ell-1}$, and $\vv_i^\ell=\mW_{\Vrole}^\ell\vx_i^{\ell-1}$.
We stack the input, query, key, value, and output vectors as columns of $\mX^{\ell-1},\mQ^\ell,\mK^\ell,\mV^\ell,\mO^\ell\in\RR^{n\times s}$, and write $\mG^{\ell-1}\coloneqq n^{-1}(\mX^{\ell-1})^\transpose\mX^{\ell-1}$ for the empirical uncentered second-moment matrix.
We fix nonempty masks $I_i\subseteq[s]$; full attention uses $I_i=[s]$, and causal attention uses $I_i=[i]$.
The scores, masked weights and attention map are
\[
    \begin{aligned}
        &\mP^\ell=(p_{i,j}^\ell)_{i,j}\coloneqq n^{-1/2}(\mQ^\ell)^\transpose\mK^\ell,\\
        &A_{i,j}^\ell\coloneqq\frac{\1_{\set{j\in I_i}}e^{p_{i,j}^\ell}}
            {\sum_{l\in I_i}e^{p_{i,l}^\ell}},
        \qquad \mA^\ell=(A_{i,j}^\ell)_{i,j},\\
        &\ATTN(\mQ^\ell,\mK^\ell,\mV^\ell)\coloneqq\mV^\ell(\mA^\ell)^\transpose.
    \end{aligned}
\]
In both calculations below, we use full attention with rowwise Softmax, $\mA^\ell=\softmax(\mP^\ell)$.

We use $\vectorize(\cdot)$ to stack the columns of a matrix into a single column vector.
At coordinate $\alpha\in[n]$, the transposed row of $\mO^\ell$ is $(\mO^\ell_{\alpha,:})^\transpose=(o_{1,\alpha}^\ell,\dots,o_{s,\alpha}^\ell)^\transpose$, and similarly for $\mQ^\ell$, $\mK^\ell$ and $\mV^\ell$.
We use $\mathring{\bullet}$ to denote the infinite-width limit of a variable.
For illustration, in this section we set $\mO^\ell=\ATTN(\mQ^\ell,\mK^\ell,\mV^\ell)$ and pass $\vx_i^\ell=\vo_i^\ell$ to the next layer, without output projection, residual connection, normalization, or feed-forward network.

\subsection{The first attention layer}\label{sec:attention-first-layer}

\begin{figure}[!htbp]
    \centering
    \includegraphics[width=1.0\linewidth]{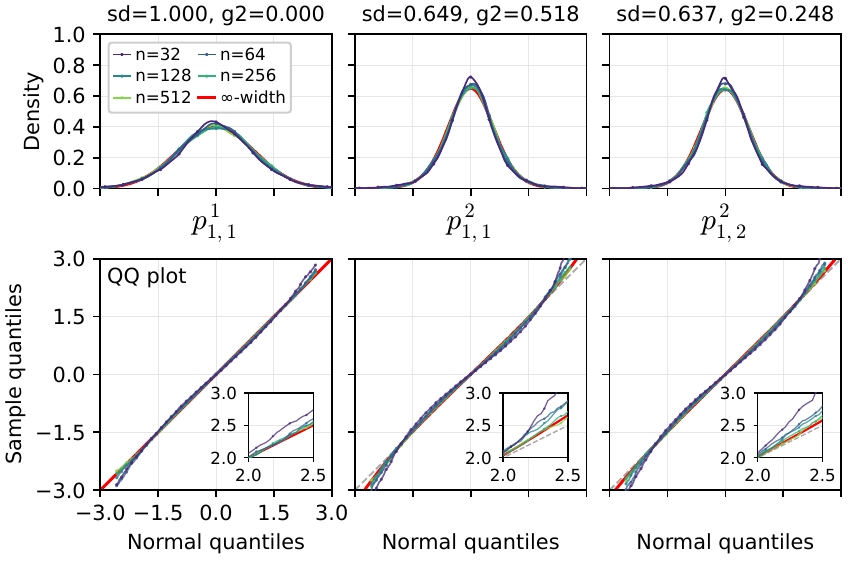}
    \caption{
        \textbf{Attention-score distributions in the first two layers.}
        We use full attention with two independent standard Gaussian inputs and i.i.d.\ $\fN(0,1/n)$ weight entries.
        Separate columns show first-layer scores and second-layer diagonal and off-diagonal scores.
        The top row shows densities, and the bottom row shows standardized Gaussian quantile--quantile (Q--Q) plots.
        For each finite width $n=32,64,128,256,512$, we use $10{,}000$ independent draws; \textcolor{red}{red} curves show the limiting distributions.
        Panel titles report the estimated limiting standard deviation $\mathrm{sd}$ and excess kurtosis $g_2$ (zero for a Gaussian).
        See \cref{fig:attention-two-layer-causal-scores} for an illustration of attention with a causal mask.
    }
    \label{fig:attention-two-layer-full-scores}
\end{figure}

The law of large numbers (LLN) gives $\mG^0\pto\infmG^0$.
Conditional on $\mX^0$, the Q/K/V rows are i.i.d.\ $\fN(\vzero,\sigma_{\role}^2\mG^0)$ across coordinates.
Thus $\mP^1=n^{-1/2}\sum_{\alpha=1}^{n}(\mQ^1_{\alpha,:})^\transpose\mK^1_{\alpha,:}$ is a sum of conditionally independent centered Gaussian products with exact conditional covariance $\Cov(\vectorize(\mP^1)\mid\mX^0)=\fK(\mG^0)$, where
\begin{equation}\label{eqn:attention-score-covariance-map}
    \fK(\mG)\coloneqq\sigma_{\Qrole}^2\sigma_{\Krole}^2(\mG\otimes\mG).
\end{equation}
The multivariate central limit theorem (CLT), together with $\mG^0\pto\infmG^0$, gives $\mP^1\dto\infmP^1$, with its Gaussian score marginals illustrated in \cref{fig:attention-two-layer-full-scores}.

Conditional on $(\mX^0,\mP^1)$, the output rows $((\mO^1_{\alpha,:})^\transpose)_{\alpha\in[n]}$ are i.i.d.\ $\fN(\vzero,\sigma_{\Vrole}^2\mA^1\mG^0(\mA^1)^\transpose)$ by independence of the value projection.
Write $\infmA^1=(\infA_{i,j}^1)_{i,j}\coloneqq\softmax(\infmP^1)$.
For any coordinate index $\alpha\ge1$, the limiting conditional uncentered second-moment matrix is
\[
    \infmG^1
    \coloneqq
    \EE\left[
        (\infmO^1_{\alpha,:})^\transpose
        \infmO^1_{\alpha,:}
        \given\infmP^1
    \right]
    =\sigma_{\Vrole}^2
    \infmA^1\infmG^0(\infmA^1)^\transpose.
\]
Since $\mG^0\pto\infmG^0$ with deterministic $\infmG^0$, Slutsky's theorem \citep[Lemma~2.8]{vandervaart1998} gives $(\mG^0,\mP^1)\dto(\infmG^0,\infmP^1)$.
For any distinct indices $\alpha_1,\dots,\alpha_b\ge1$ and vectors $\vu_1,\dots,\vu_b\in\RR^s$, we have
\begin{equation}\label{eqn:attention-first-layer-output-characteristic-function}
    \begin{aligned}
        &\EE\left[
            \exp\left(
                \ii\sum_{c=1}^b
                \vu_c^\transpose
                (\mO^1_{\alpha_c,:})^\transpose
            \right)
            \given\mX^0,\mP^1
        \right]\\
        &\quad=
        \exp\left(
            -\frac{\sigma_{\Vrole}^2}{2}
            \sum_{c=1}^b
            \vu_c^\transpose
            \mA^1\mG^0(\mA^1)^\transpose
            \vu_c
        \right).
    \end{aligned}
\end{equation}
Since the right-hand side is a bounded continuous function of $(\mG^0,\mP^1)$, taking expectations and applying L\'evy's continuity theorem gives $((\mO^1_{\alpha_c,:})^\transpose)_{c\in[b]}\dto((\infmO^1_{\alpha_c,:})^\transpose)_{c\in[b]}$.
The limiting law of the first layer is
\[
    \begin{aligned}
        \vectorize(\infmP^1)&\sim\fN(\vzero,\fK(\infmG^0)),\\
        (\infmO^1_{\alpha_c,:})^\transpose\mid\infmP^1
        &\iid\fN(\vzero,\infmG^1),
        \qquad c\in[b].
    \end{aligned}
\]
Averaging over $\infmP^1$ yields a Gaussian mixture distribution for $(\infmO^1_{\alpha_c,:})^\transpose$, $c\in[b]$, which are generally dependent.

\subsection{The second attention layer}\label{sec:attention-second-layer}

Using the first-layer results in \cref{sec:attention-first-layer}, we now analyze the second attention layer, whose input is $\mX^1=\mO^1$.
Thus, $\mG^1=n^{-1}\sum_{\alpha=1}^n(\mO^1_{\alpha,:})^\transpose\mO^1_{\alpha,:}$.
Conditional on $(\mX^0,\mP^1)$, the LLN for these outer products gives $\norm{\mG^1-\sigma_{\Vrole}^2\mA^1\mG^0(\mA^1)^\transpose}_{\mathrm{F}}\pto0$, where $\norm{\cdot}_{\mathrm{F}}$ denotes the Frobenius norm.
The continuous mapping theorem \citep[Theorem~2.3]{vandervaart1998} gives convergence of $\sigma_{\Vrole}^2\mA^1\mG^0(\mA^1)^\transpose$ to $\infmG^1$ jointly with $\mP^1$.
Slutsky's theorem then accounts for the vanishing LLN error, yielding $(\mP^1,\mG^1)\dto(\infmP^1,\infmG^1)$.

Given $\fF^1\coloneqq\sigma(\mX^0,\mQ^1,\mK^1,\mV^1)$, the second-layer Q/K/V rows are centered Gaussian and independent across coordinates, with covariances $\sigma_{\role}^2\mG^1$.
For every $\vu\in\RR^{s^2}$, the conditional CLT with covariance $\fK(\mG^1)$ from \cref{eqn:attention-score-covariance-map} gives
\[
    \resizebox{\linewidth}{!}{\ensuremath{\textstyle
        \EE\left[
            \exp\!\left(
                \ii\vu^\transpose\vectorize(\mP^2)
            \right)
            \given\fF^1
        \right]
        -
        \exp\!\left(
            -\frac{1}{2}
            \vu^\transpose\fK(\mG^1)\vu
        \right)
        \pto0.
    }}
\]
Together with the preceding limit, L\'evy's continuity theorem gives $(\mP^1,\mG^1,\mP^2)\dto(\infmP^1,\infmG^1,\infmP^2)$.
Since $\infmG^1$ depends on $\infmP^1$, averaging over the first-layer scores gives a Gaussian mixture, as illustrated by the non-Gaussian second-layer score distributions in \cref{fig:attention-two-layer-full-scores}.

Given $(\fF^1,\mP^2)$, the output rows $((\mO^2_{\alpha,:})^\transpose)_{\alpha\in[n]}$ are i.i.d.\ $\fN(\vzero,\sigma_{\Vrole}^2\mA^2\mG^1(\mA^2)^\transpose)$ since $\mW_{\Vrole}^2$ is independent of these data.
Write $\infmA^2=(\infA_{i,j}^2)_{i,j}\coloneqq\softmax(\infmP^2)$.
For any coordinate index $\alpha\ge1$, the limiting conditional uncentered second-moment matrix is
\[
    \infmG^2
    \coloneqq
    \EE\left[
        (\infmO^2_{\alpha,:})^\transpose
        \infmO^2_{\alpha,:}
        \given(\infmP^1,\infmP^2)
    \right]
    =\sigma_{\Vrole}^2
    \infmA^2\infmG^1(\infmA^2)^\transpose.
\]
For the same indices $\alpha_1,\dots,\alpha_b$, applying the argument of \cref{eqn:attention-first-layer-output-characteristic-function} conditional on $(\fF^1,\mP^2)$ gives $((\mO^2_{\alpha_c,:})^\transpose)_{c\in[b]}\dto((\infmO^2_{\alpha_c,:})^\transpose)_{c\in[b]}$.
The second-layer limiting law is specified by
\[
    \begin{aligned}
        \vectorize(\infmP^2)\mid\infmP^1
        &\sim\fN(\vzero,\fK(\infmG^1)),\\
        (\infmO^2_{\alpha_c,:})^\transpose \mid (\infmP^1,\infmP^2)
        &\iid\fN(\vzero,\infmG^2),
        \qquad c\in[b].
    \end{aligned}
\]

\paragraph{Summary.}
We have derived the two-attention-layer limit by conditioning on the scores and propagating the resulting moments.
As architectures become more complex, the program framework in \cref{sec:nd-program} provides general rules for carrying out these calculations.

\begin{figure*}[!t]
    \centering
    \includegraphics[width=1.0\linewidth]{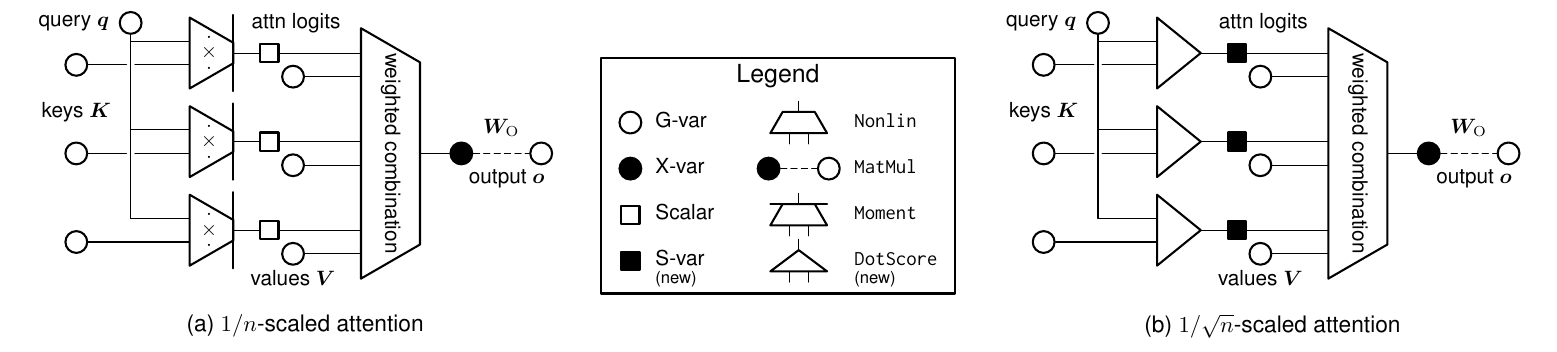}
    \caption{
        \textbf{Attention under $1/n$- and $1/\sqrt{n}$-scalings.}
        Here, $\vq$, the columns of $\mK$ and $\mV$, and the projected output $\vo$ are \Gvar{}s (empty circles); the $\softmax$-weighted value sum is an \Xvar (filled circle).
        The logits in (a) are $n^{-1}\vq^\transpose\vk$, computed by \Moment; those in (b) are \Svar{}s $n^{-1/2}\vq^\transpose\vk$, computed by \DotScore.
        Dashed edges apply the labeled matrix; solid edges feed the gates.
        We extend the graphical conventions of \citet{yang2021tensor2b} and refer to \cref{def:nd-program,def:ndp-program} for the tensor program rules.
    }
    \label{fig:attention-scaling-comparison}
\end{figure*}

\section{\NetsorDot: Language for Transformer-Style Neural Network Computation}\label{sec:nd-program}

To formalize the derivation in \cref{sec:attention-warmup}, we introduce the \emph{\NetsorDot program}, which extends the language of \Netsor programs \citep{yang2019tensor1} with a new \DotScore operation that computes the scalar dot-product (a.k.a.\ \emph{score}) $n^{-1/2}\vq^\transpose\vk$.

We collect the scalar scores into vectors, which we call \emph{completed} score vectors $\vp^1,\dots,\vp^\Lambda$, where $\Lambda\ge0$.
For $\lambda\in[\Lambda]$, we write $\vp^{<\lambda}=(\vp^1,\dots,\vp^{\lambda-1})$ and $\vp^{\le\lambda}=(\vp^1,\dots,\vp^\lambda)$, with $\vp^{<1}=\vp^{\le0}=\varnothing$.
Unless otherwise specified, we consider the computation in the $\lambda$-th stage, i.e., after the $(\lambda-1)$-th score computation and until the end of the $\lambda$-th score computation.\footnote{ 
    The stage index $\lambda$ counts score computations and need not coincide with the layer index of a neural network. 
}
In this stage, every vector operation reads $\vp^{<\lambda}$.
We set $\vp^{<\Lambda+1}\coloneqq\vp^{\le\Lambda}$ for the terminal stage after all score computations.

\begin{definition}[\NetsorDot program]\label{def:nd-program}
    A \NetsorDot Program is a finite sequence of $\RR^n$ vectors and scalars in $\RR$ inductively generated via one of the following ways from an initial set $\fV$ of random $\RR^n$ vectors and a set $\fW$ of random $\RR^{n\times n}$ matrices:
    \begin{description}
        \item[\MatMul] Given $\mW\in\fW$ and a previous vector $\vx$, we can generate a new vector $\mW\vx\in\RR^n$.
        
        \item[\phantomsection\label{itm:nd-program-nonlin-dot}\NonlinDot] Given $\phi:\RR^k\times\RR^l\to\RR$,\footnote{
            The program, including $\phi$, $k$ and $l$, does not depend on $n$.
        } previous vectors $\vx^{(1)},\dots,\vx^{(k)}\in\RR^n$ and completed history $\vp^{<\lambda}\in\RR^l$, we can generate a new vector
        \[
            \phi\left(
                \vx^{(1)},\dots,\vx^{(k)};\textcolor{\colorEmph}{\vp^{<\lambda}}
            \right) \in \RR^n,
        \]
        where $\phi(-;\vp^{<\lambda})$ applies coordinatewise to each $\alpha$-slice $(x^{(1)}_\alpha,\dots,x^{(k)}_\alpha)$, $\alpha \in [n]$.

        \item[\textcolor{\colorEmph}{\textbf{\DotScore}}] Given $\vg_{\Qrole}$ and $\vg_{\Krole}$ created by \MatMul using matrices from two disjoint subsets $\fW_{\Qrole},\fW_{\Krole}\subseteq\fW$, respectively,\footnote{
            In a Transformer, the matrices in $\fW\setminus(\fW_{\Qrole}\sqcup\fW_{\Krole})$ include the value projection $\mW_{\Vrole}$, the output projection $\mW_{\Orole}$ and the FFN projection matrices.
        } we generate a new scalar
        \[
            n^{-1/2}(\vg_{\Qrole})^\transpose\vg_{\Krole}\in\RR.
        \]
        We define the entries of $\vp^\lambda$ to be all scores generated by pairs $(\vg_{\Qrole},\vg_{\Krole})$ such that at least one of the two vectors was computed after the $(\lambda-1)$-th score computation.
    \end{description}
\end{definition}

In a \NetsorDot program, a \Gvar is an initial vector or a vector created by \MatMul, an \Xvar is a vector created by \NonlinDot, and an \Svar is a scalar created by \DotScore.

We typically sample the initial matrices and vectors of the program at random as follows.

\begin{setup}\label{stp:nd-initialization}
    (i) For each $\mW\in\fW$, we sample i.i.d.\ entries $(\mW)_{\alpha,\beta}\sim\fN(0,\sigma_W^2/n)$ for some $\sigma_W>0$, independently across matrices;
    (ii) For some multivariate Gaussian $Z^{\fV}\coloneq(Z^{\vh}:\vh\in\fV)\in\RR^{|\fV|}$, we sample the initial set of vectors $\fV$ like $(h_\alpha:\vh\in\fV)\sim Z^{\fV}$ i.i.d.\ across $\alpha\in[n]$, independently of initial matrices.
\end{setup}

In attention, \MatMul generates the Q/K/V projections $\vq$, $\vk$, and $\vv$; \DotScore computes attention scores $n^{-1/2}\vq^\transpose\vk$; and \NonlinDot computes softmax-weighted outputs.

\begin{example}[Attention]\label{exm:nd-attention}
    We consider the full-attention layer from \cref{sec:attention-first-layer}, with initial token embeddings $\vx_1,\dots,\vx_s\in\fV$ and matrices $\mW_{\Qrole},\mW_{\Krole},\mW_{\Vrole}\in\fW$ sampled independently as in \cref{stp:nd-initialization}.
    Define the \MatMul outputs $\vq_i=\mW_{\Qrole}\vx_i$, $\vk_i=\mW_{\Krole}\vx_i$, and $\vv_i=\mW_{\Vrole}\vx_i$ for each $i\in[s]$.
    In the $1/\sqrt{n}$-scaled case, given the \Svar{}s $p_{i,l}=n^{-1/2}\vq_i^\transpose\vk_l$ produced by \DotScore, the softmax attention mechanism can be expressed via \NonlinDot as a weighted linear combination of $(\vv_1,\dots,\vv_s)$:
    \[
        \NonlinDot:
        \sum_{j=1}^{s}
            \softmax\!\left(
                \left(
                    \smash[b]{\underbrace{
                        n^{-1/2} \vq_i^\transpose\vk_l
                    }_{\DotScore}}
                \right)_{l\in[s]}
            \right)_j\vv_j.
    \]
    In the $1/n$-scaled attention of \citet{yang2019tensor1}, the softmax inputs $n^{-1}\vq_i^\transpose\vk_l$, $l\in[s]$, are empirical moments in a \NetsorPlus program, written here using the \Moment rule of \citet{yang2020tensor3}:
    \[
        \footnote{
            The scalar inputs to \NonlinPlus here have deterministic limits.
            This operation is a special case of \hyperref[itm:ndp-program-nonlin-dot-plus]{\NonlinDotPlus} in \cref{def:ndp-program}.
        }\NonlinPlus:
        \sum_{j=1}^{s}
            \softmax\!\left(
                \left(
                    \smash[b]{\underbrace{
                        n^{-1} \vq_i^\transpose\vk_l
                    }_{\Moment}}
                \right)_{l\in[s]}
            \right)_j\vv_j.
    \]
    The difference can be understood as follows: as $n\to\infty$, \DotScore yields random variables (the CLT limit), whereas \Moment yields deterministic constants (the LLN limit).
    See also \cref{fig:attention-scaling-comparison} for a graphical illustration.
\end{example}

\subsection{Variables in the infinite-width limit}\label{sec:nd-limiting-variables}

We now define the limiting distributions of vectors and scores in a \NetsorDot program.
Specifically, for every vector $\vh$ we construct a random variable $Z^{\vh}$, and for every score $p$ we construct a limiting random scalar $\infp$.
Intuitively, as $n\to\infty$, the coordinates of $\vh$ become conditionally i.i.d.\ with law given by $Z^{\vh}$, and $p$ converges in distribution to $\infp$.

\begin{definition}[Limiting laws]\label{def:nd-limiting-laws}
    Given a \NetsorDot Program initialized as in \cref{stp:nd-initialization}, we recursively define $Z^{\vh}$ for each vector $\vh$ and $\infp$ for each score $p$ as follows.
    \begin{description}
        \item[\phantomsection\label{itm:nd-limiting-laws-zinit}\ZInit] If $\vh\in\fV$, then $Z^{\vh}$ is the corresponding component of $Z^{\fV}$ in \cref{stp:nd-initialization}.

        \item[\phantomsection\label{itm:nd-limiting-laws-zmatmul}\ZMatMul] For every matrix $\mW\in\fW$, let $\fV^{\le\lambda}_{\mW}$ denote the set of all vectors of the form $\mW \vx$ generated at stages $1,\dots,\lambda$.
        Then, conditional on $\infvp^{<\lambda}$, $Z^{\fV^{\le\lambda}_{\mW}}\coloneqq(Z^{\mW\vx}:\mW\vx\in\fV^{\le\lambda}_{\mW})$ is jointly Gaussian with zero mean and covariance\footnote{
            Generally, $Z^{\vh}$ can be regarded as a random function $Z^{\vh}(\vp)$ of score history $\vp$.
            For deterministic histories $\vp,\vp'$, we have $\Cov(Z^{\mW\vx}(\vp),Z^{\mW\vy}(\vp'))=\sigma_W^2\EE[Z^{\vx}(\vp)Z^{\vy}(\vp')]$.
            Evaluated at $\vp=\vp'=\infvp^{<\lambda}$, this recovers the displayed conditional covariance.
            See \cref{def:ndp-limiting-laws} for the general construction.
        }
        \[
            \resizebox{\linewidth}{!}{\ensuremath{\displaystyle
                \Cov\left(
                    Z^{\mW\vx},Z^{\mW\vy}
                    \given\infvp^{<\lambda}
                \right)
                =
                \sigma_W^2\EE\left[
                    Z^{\vx}Z^{\vy}
                    \given\infvp^{<\lambda}
                \right].
            }}
        \]
        Under this conditioning, the Gaussian families for distinct matrices are mutually independent and independent of $Z^{\fV}$.
        
        \item[\phantomsection\label{itm:nd-limiting-laws-znonlin-dot}\ZNonlinDot] Given $\phi:\RR^k\times\RR^l\to\RR$, previous vectors $\vx^{(1)},\dots,\vx^{(k)}\in\RR^n$ and completed history $\vp^{<\lambda}\in\RR^l$, we have
        \[
            Z^{\phi\left(\vx^{(1)},\dots,\vx^{(k)};\vp^{<\lambda}\right)}
            =
            \phi\left(
                Z^{\vx^{(1)}},\dots,Z^{\vx^{(k)}};\infvp^{<\lambda}
            \right).
        \]

        \item[\phantomsection\label{itm:nd-limiting-laws-zscore}\textcolor{\colorEmph}{\textbf{\ZScore}}] For scalar score entries $p^{(a)}=n^{-1/2}(\vq^{(a)})^\transpose\vk^{(a)}$ and $p^{(b)}=n^{-1/2}(\vq^{(b)})^\transpose\vk^{(b)}$ in $\vp^{\le\lambda}$, define
        \[
            \left(
                \infmSigma_{\prole}^{\le\lambda,\le\lambda}
            \right)_{a,b}
            \coloneqq
            \EE\left[
                Z^{\vq^{(a)}}Z^{\vk^{(a)}}
                Z^{\vq^{(b)}}Z^{\vk^{(b)}}
                \given\infvp^{<\lambda}
            \right].
        \]
        Partition this matrix into blocks $\infmSigma_{\prole}^{u,v}$, $u,v\in\set{<\lambda,\lambda}$, according to the dimensions of $\infvp^{<\lambda}$ and $\infvp^\lambda$.
        Given $\infvp^{<\lambda}$, the new scores $\infvp^\lambda$ are independent of the limiting coordinates of all vectors computed so far and satisfy
        \[
            \infvp^\lambda\given\infvp^{<\lambda}
            \sim
            \fN\left(
                \infvmu_{\prole}^\lambda,
                \infmSigma_{\prole}^\lambda
            \right),
        \]
        where
        \[
            \begin{aligned}
                \infvmu_{\prole}^\lambda
                &\coloneqq
                \infmSigma_{\prole}^{\lambda,<\lambda}
                \left(
                    \infmSigma_{\prole}^{<\lambda,<\lambda}
                \right)^\pinv
                \infvp^{<\lambda},\\
                \infmSigma_{\prole}^\lambda
                &\coloneqq
                \infmSigma_{\prole}^{\lambda,\lambda}
                -\infmSigma_{\prole}^{\lambda,<\lambda}
                \left(
                    \infmSigma_{\prole}^{<\lambda,<\lambda}
                \right)^\pinv
                \infmSigma_{\prole}^{<\lambda,\lambda}.
            \end{aligned}
        \]
        Here $\pinv$ denotes the Moore--Penrose pseudoinverse.
    \end{description}
\end{definition}

The recursion in \cref{def:nd-limiting-laws} proceeds \emph{stage by stage}, starting with $\infvp^{<1}=\varnothing$.
At each stage $\lambda\in[\Lambda]$, we use $\infvp^{<\lambda}$ in \ZMatMul and \ZNonlinDot to define the new coordinates, then apply \ZScore to obtain $\infvp^\lambda$.

\begin{remark}[Non-Gaussianity of \ZMatMul]
    For $\lambda\ge2$, $Z^{\fV^{\le\lambda}_{\mW}}$ is jointly Gaussian conditional on $\infvp^{<\lambda}$; in particular,
    \[
        Z^{\mW\vx}\given\infvp^{<\lambda}
        \sim
        \fN\left(
            0,
            \sigma_W^2\EE\left[
                (Z^{\vx})^2\given\infvp^{<\lambda}
            \right]
        \right).
    \]
    The conditional covariance can depend on $\infvp^{<\lambda}$, so the unconditional distribution of $Z^{\fV^{\le\lambda}_{\mW}}$ is a \emph{Gaussian mixture} and need not be Gaussian.
    Without \DotScore, the variables $Z^{\mW\vx}$ in the program are jointly Gaussian \citep{yang2019tensor1}.
\end{remark}

\begin{remark}[\ZScore]
    For a single attention layer, $\infvmu_{\prole}^1=\vzero$ and $(\infmSigma_{\prole}^1)_{a,b}=\EE[Z^{\vq^{(a)}}Z^{\vk^{(a)}}Z^{\vq^{(b)}}Z^{\vk^{(b)}}]$.
    Thus, $\infvp^1$ is a centered Gaussian vector, consistent with \citet[Definition~3.1(B)]{sakai2025infinite}.
    If $\mW_{\Qrole}$ and $\mW_{\Krole}$ are reused across layers, the cross-covariance $\infmSigma_{\prole}^{\lambda,<\lambda}$ can be nonzero, and so can $\infvmu_{\prole}^\lambda$ (see \cref{app:looped-transformer-limits}).
\end{remark}

\subsection{\NetsorDot master theorem}\label{sec:nd-master-theorem}

The following \emph{\NetsorDot master theorem} relates the symbolically constructed variables $Z^{\vh}$ and $\infp$ in \cref{def:nd-limiting-laws} to analytical limits of vectors and scalars in a program.

\begin{theorem}[\NetsorDot master theorem]\label{thm:nd-master}
    Fix a \NetsorDot Program initialized as in \cref{stp:nd-initialization}.
    Assume all nonlinearities $\phi$ used in \NonlinDot are pseudo-Lipschitz.\footnote{ 
        Informally, pseudo-Lipschitz functions have polynomially bounded weak derivatives \citep[Appendix~E.1]{yang2020tensor3}; see \cref{def:pseudo-lipschitz} for the precise definition. 
    }
    Then, for every stage $\lambda\in[\Lambda+1]$, the following limits hold with the limiting variables defined in \cref{def:nd-limiting-laws}:
    \begin{enumerate}[label=(\alph*)]
        \item\label{it1:nd-master-joint-limit} For any distinct indices $\alpha_1,\dots,\alpha_b\ge1$, as $n\to\infty$,
        \[
            \begin{aligned}
                &\left(
                    \vp^{<\lambda},
                    \left(
                        (h_{\alpha_c}^{(1)},\dots,h_{\alpha_c}^{(k)})
                    \right)_{c=1}^{b}
                \right)\\
                &\quad\dto
                \left(
                    \infvp^{<\lambda},
                    \left(
                        (Z_c^{\vh^{(1)}},\dots,Z_c^{\vh^{(k)}})
                    \right)_{c=1}^{b}
                \right),
            \end{aligned}
        \]
        for any vectors $\vh^{(1)},\dots,\vh^{(k)}$ available at stage $\lambda$.
        Conditional on $\infvp^{<\lambda}$, $(Z_c^{\vh^{(1)}},\dots,Z_c^{\vh^{(k)}})$, $c\in[b]$, are independent copies of $(Z^{\vh^{(1)}},\dots,Z^{\vh^{(k)}})$.

        \item\label{it2:nd-master-empirical-moment-limit} For any fixed $k$ and any pseudo-Lipschitz $\psi:\RR^k\to\RR$, as $n\to\infty$,
        \begin{equation}\label{eqn:nd-master-empirical-moment-limit}
            \begin{aligned}
                &\frac{1}{n}\sum_{\alpha=1}^{n}
                \psi(h_\alpha^{(1)},\dots,h_\alpha^{(k)})\\
                &\quad\dto
                \EE\left[
                    \psi(Z^{\vh^{(1)}},\dots,Z^{\vh^{(k)}})
                    \given\infvp^{<\lambda}
                \right],
            \end{aligned}
        \end{equation}
        for any vectors $\vh^{(1)},\dots,\vh^{(k)}$ available at stage $\lambda$.
    \end{enumerate}
    Moreover, the convergence holds jointly for any finite collection of limits of the above forms.
\end{theorem}

This theorem formalizes and generalizes our analysis procedure for the two-attention-layer case in \cref{{sec:attention-warmup}} and provides the basis for the subsequent infinite-width analyses of Transformers in \cref{sec:transformer-limits,app:nd-examples}.
We provide the full proof of \cref{thm:nd-master} in \cref{app:ndp-proof}.

\begin{remark}[Non-deterministic limits]
    The empirical moments in \cref{eqn:nd-master-empirical-moment-limit} may converge in distribution to a non-deterministic random variable, since the conditional expectation depends on $\infvp^{<\lambda}$.
    In the \Netsor master theorem of \citet{yang2019tensor1}, the corresponding empirical moments converge almost surely to deterministic constants.
\end{remark}

\paragraph{\NetsorDotPlus programs.}
The \NetsorDot program allows us to express basic Transformer computations, but modules such as LayerNorm and PreNorm require an additional averaging operation.
Following the extension from \Netsor to \NetsorPlus \citep{yang2019tensor1}, we introduce \hyperref[def:ndp-program]{\NetsorDotPlus} in \cref{app:ndp-program}, which enables computing the ``empirical average'' $\frac{1}{n}\sum_{\alpha=1}^{n}x_{\alpha}$ for a vector $\vx\in\RR^n$ via \hyperref[itm:ndp-program-moment-dot]{\MomentDot}.

\section{Computing the Infinite-Width Limit of Transformers}\label{sec:transformer-limits}

In this section, we use the \NetsorDot master theorem (\cref{thm:nd-master}) to compute the infinite-width limiting distributions of the corresponding variables in a single-head residual Transformer with depth $L$ and sequence length $s$.

\begin{figure}[!htbp]
    \centering
    \includegraphics[width=\linewidth]{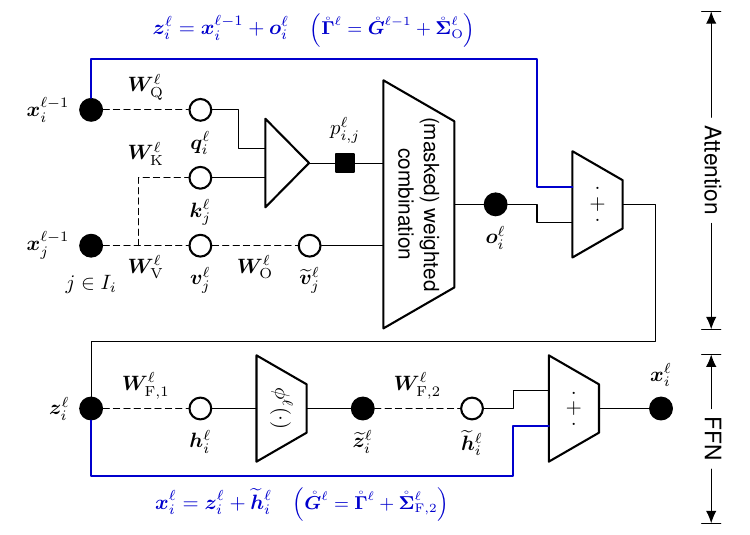}
    \caption{
        \textbf{One layer of a single-head residual Transformer.}
        We show the attention and FFN residual connections and their update formulas in \textcolor{\colorResNet}{blue}, following the graphical conventions in \cref{fig:attention-scaling-comparison}.
    }
    \label{fig:transformer-layer}
\end{figure}

\paragraph{Setup.}
We consider an $L$-layer Transformer without normalization, using the masks $I_i$ of \cref{sec:attention-warmup} and the initialization in \cref{stp:nd-initialization}.
The depth $L$, sequence length $s$ and masks do not depend on $n$.
The initial coordinates $(x_{i,\alpha}^0)_{i\in[s]}$ have mean $\vmu=(\mu_i)_{i\in[s]}$, uncentered second-moment matrix $\infmG^0$, and covariance $\infmG^0-\vmu\vmu^\transpose$.
Independently across matrices and layers $\ell\in[L]$, we draw $n\times n$ matrices $\mW_{\role}^\ell$ ($\role\in\set{\Qrole,\Krole,\Vrole,\Orole}$) and $\mW_{\Frole,t}^\ell$ ($t\in\set{1,2}$) with i.i.d.\ centered Gaussian entries of variances $(\sigma_{\role}^\ell)^2/n$ and $(\sigma_{\Frole,t}^\ell)^2/n$, respectively.
The positive parameters $\sigma_{\role}^\ell$ and $\sigma_{\Frole,t}^\ell$ may vary with $\ell$ but not with $n$.
We write $\vg_{\role,i}^\ell$ for the Q/K/V projections $\vq_i^\ell,\vk_i^\ell,\vv_i^\ell$ when $\role=\Qrole,\Krole,\Vrole$, respectively.
With output projection $\widetilde{\vv}_j^\ell=\mW_{\Orole}^\ell\vv_j^\ell$ and $\vo_i^\ell=\sum_{j\in I_i}A_{i,j}^\ell\widetilde{\vv}_j^\ell$, we have $\mO^\ell=\mW_{\Orole}^\ell\ATTN(\mQ^\ell,\mK^\ell,\mV^\ell)$.
The positionwise feed-forward network (FFN), with coordinatewise pseudo-Lipschitz activation $\phi^\ell$, gives the residual update
\[
    \begin{aligned}
        \vz_i^\ell&=\vx_i^{\ell-1}+\vo_i^\ell,
        &\vh_i^\ell&=\mW_{\Frole,1}^\ell\vz_i^\ell,\\
        \widetilde{\vz}_i^\ell&=\phi^\ell(\vh_i^\ell),
        &\widetilde{\vh}_i^\ell&=\mW_{\Frole,2}^\ell\widetilde{\vz}_i^\ell,\\
        \vx_i^\ell&=\vz_i^\ell+\widetilde{\vh}_i^\ell.
    \end{aligned}
\]
We pass $\vx_i^\ell$ to the next layer; $\vx_i^L$ is the terminal vector.
We illustrate one layer in \cref{fig:transformer-layer}.

\paragraph{Applying \cref{thm:nd-master}.}
We verify the regularity of \NonlinDot maps in the program: residual connection sums are linear, $\phi^\ell$ is pseudo-Lipschitz, and the masked Softmax value combination is pseudo-Lipschitz in scores and values (\cref{lem:masked-attention-pseudo-lipschitz}).
Each attention map depends only on the score coordinates $(p_{i,j}^\ell)_{j\in[s]}$ of $\vp^{\le\ell}$, so its pseudo-Lipschitzness extends to the full history argument by linear coordinate projection (\cref{lem:pseudo-lipschitz-calculus}).
Thus, \cref{thm:nd-master} applies.

Taking $\psi(u_1, u_2) = u_1 u_2$ in \cref{eqn:nd-master-empirical-moment-limit} gives the conditional uncentered second moments of vector components at the same coordinate index.
We recursively update these moments and sample the shared scores, then sample coordinate trajectories conditional on the completed history.

\begin{figure*}[!t]
    \centering
    \includegraphics[width=1.0\linewidth]{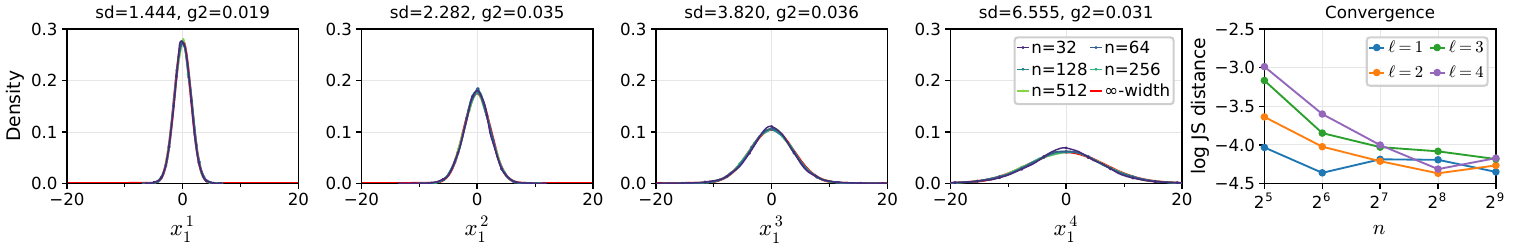}
    \caption{
        \textbf{Full-attention Transformers.}
        For the setup in \cref{sec:experiments}, the first four panels show densities of $x_{1,1}^{\ell}=(\vx_1^\ell)_1$ for $\ell=1,\dots,4$.
        Finite-width density curves correspond to $n=32,64,128,256,512$; \textcolor{red}{red} curves show the limiting densities.
        Panel titles report the estimated limiting standard deviation $\mathrm{sd}$ and excess kurtosis $g_2$.
        The last panel shows the natural logarithm of the Jensen--Shannon (JS) distance against $n$ for each layer.
        See \cref{fig:transformer-causal-attention-coordinates} for the causal comparison and \cref{app:experiments} for numerical details.
    }
    \label{fig:transformer-full-attention-coordinates}
\end{figure*}

\paragraph{Attention block.}
We compute scores once per layer.
At the start of layer $\ell$, we set $\infG_{i,j}^{\ell-1}\coloneqq\EE[Z^{\vx_i^{\ell-1}}Z^{\vx_j^{\ell-1}}\given\infvp^{<\ell}]$.
By \ZMatMul in \cref{def:nd-limiting-laws}, for $\role\in\set{\Qrole,\Krole,\Vrole}$,
\[
    \begin{aligned}
        (Z^{\vg_{\role,i}^{\ell}})_{i\in[s]}\mid\infvp^{<\ell}
        &\sim\fN(\vzero,(\sigma_{\role}^{\ell})^2\infmG^{\ell-1}),\\
        (Z^{\widetilde{\vv}_i^{\ell}})_{i\in[s]}\mid\infvp^{<\ell}
        &\sim\fN(\vzero,(\sigma_{\Orole}^{\ell}\sigma_{\Vrole}^{\ell})^2\infmG^{\ell-1}).
    \end{aligned}
\]
Under this conditioning, the row families for different matrices are mutually independent and independent of preceding rows and the current centered Gaussian scores.
All standard Gaussian matrices and vectors used below are mutually independent and independent of the initial coordinates.
The scores are shared across coordinates, and the Gaussian vectors for coordinate sampling are independent across layers and coordinate indices.
We collect the attention-score components of $\infvp^\ell$ in $\infmP^\ell=(\infp_{i,j}^\ell)_{i,j\in[s]}$.
By \ZScore in \cref{def:nd-limiting-laws} and independence of the Q/K matrices across layers,
\[
    \vectorize(\infmP^\ell)\mid\infvp^{<\ell}
    \sim\fN\left(
        \vzero,
        (\sigma_{\Qrole}^\ell\sigma_{\Krole}^\ell)^2
        (\infmG^{\ell-1}\otimes\infmG^{\ell-1})
    \right).
\]
Scores associated with different pairs of Q/K matrices are conditionally independent.

To implement these target coordinates, we choose any $s\times s$ factor $\infmR^{\ell-1}$, measurable in $\infvp^{<\ell}$, with $\infmR^{\ell-1}(\infmR^{\ell-1})^\transpose=\infmG^{\ell-1}$.\footnote{
    For example, one may use the symmetric positive semidefinite square root of $\infmG^{\ell-1}$, or a Cholesky factor when the matrix is positive definite.
    This avoids directly storing and factorizing a dense $s^2\times s^2$ covariance matrix.
}
For symmetric positive semidefinite matrices, we use $1/2$ powers to denote their symmetric positive semidefinite square roots.
We sample $\infmP^\ell$ using an $s\times s$ matrix $\mXi^\ell$ with i.i.d.\ standard Gaussian entries:
\[
    \infmP^\ell=\sigma_{\Qrole}^\ell\sigma_{\Krole}^\ell
    \infmR^{\ell-1}\mXi^\ell(\infmR^{\ell-1})^\transpose.
\]
Conditional on the preceding history, this is a Gaussian linear image, since
\[
    \vectorize(\infmP^\ell)
    =\sigma_{\Qrole}^\ell\sigma_{\Krole}^\ell
    (\infmR^{\ell-1}\otimes\infmR^{\ell-1})
    \vectorize(\mXi^\ell).
\]
The factor identity therefore gives the stated conditional Gaussian distribution.
We use this representation for the attention coordinates of $\infvp^\ell$, retaining every other endpoint coordinate at its own preceding-history restriction.
All coordinate copies share this history.

Using $\infvp^\ell$, we set $\infA_{i,j}^{\ell} \coloneqq \1_{\set{j\in I_i}}e^{\infp_{i,j}^{\ell}} / \sum_{l\in I_i}e^{\infp_{i,l}^{\ell}}$.
Conditional on $\infvp^{\le\ell}$, we can form the attention coordinates as
\[
    Z^{\vo_i^\ell}
    =\sum_{j=1}^s \infA_{i,j}^{\ell}Z^{\widetilde{\vv}_j^{\ell}}.
\]
With $\infmA^{\ell}=(\infA_{i,j}^{\ell})_{i,j\in[s]}$, $(Z^{\vo_i^\ell})_{i\in[s]}$ is centered Gaussian, independent of the preceding input row, and has covariance
\[
    \resizebox{\linewidth}{!}{\ensuremath{\displaystyle
        \infmSigma^\ell_{\Orole}
        \coloneqq
        \Cov\left(
            (Z^{\vo_i^\ell})_{i\in[s]}
            \given\infvp^{\le\ell}
        \right)
        =(\sigma_{\Orole}^{\ell}\sigma_{\Vrole}^{\ell})^2
        \infmA^\ell \infmG^{\ell-1}(\infmA^\ell)^\transpose.
    }}
\]
If we only need the residual trajectory, we may draw $(Z^{\vo_i^\ell})_{i\in[s]}=(\infmSigma^\ell_{\Orole})^{1/2}\vxi_o$ directly, with $\vxi_o\sim\fN(\vzero,\mI_s)$.
We form the residual row $Z^{\vz_i^\ell}=Z^{\vx_i^{\ell-1}}+Z^{\vo_i^\ell}$, with conditional uncentered second moments
\[
    \infGamma_{i,j}^\ell
    \coloneqq
    \EE\left[
        Z^{\vz_i^\ell}Z^{\vz_j^\ell}
        \given\infvp^{\le\ell}
    \right]
    =\infG_{i,j}^{\ell-1}+(\infmSigma^\ell_{\Orole})_{i,j}.
\]

\paragraph{FFN block.}
Conditional on $\infvp^{\le\ell}$, the first FFN projection row $(Z^{\vh_i^\ell})_{i\in[s]}$ is independent of the residual row and has distribution
\[
    (Z^{\vh_i^\ell})_{i\in[s]}\mid\infvp^{\le\ell}
    \sim
    \fN\left(
        \vzero,(\sigma_{\Frole,1}^\ell)^2\infmGamma^\ell
    \right).
\]
We form $Z^{\widetilde{\vz}_i^\ell}=\phi^\ell(Z^{\vh_i^\ell})$.
Under the same conditioning, the FFN output projection $(Z^{\widetilde{\vh}_i^\ell})_{i\in[s]}$ is centered Gaussian, independent of all preceding coordinate rows, with covariance
\[
    \left(\infmSigma_{\Frole,2}^\ell\right)_{i,j}
    \coloneqq(\sigma_{\Frole,2}^\ell)^2
    \EE\left[
        \phi^\ell(Z^{\vh_i^\ell})\phi^\ell(Z^{\vh_j^\ell})
        \given\infvp^{\le\ell}
    \right].
\]
We evaluate this activation-product expectation under the displayed conditional Gaussian distribution by quadrature or Monte Carlo.
Using $\vxi_h,\vxi_{\widetilde{h}}\sim\fN(\vzero,\mI_s)$, we sample the two FFN projections and form the residual:
\[
    \begin{aligned}
        (Z^{\vh_i^\ell})_{i\in[s]}&=\sigma_{\Frole,1}^\ell(\infmGamma^\ell)^{1/2}\vxi_h,\\
        (Z^{\widetilde{\vh}_i^\ell})_{i\in[s]}&=(\infmSigma^\ell_{\Frole,2})^{1/2}\vxi_{\widetilde{h}},\\
        Z^{\vx_i^\ell}&=Z^{\vx_i^{\ell-1}}+Z^{\vo_i^\ell}+Z^{\widetilde{\vh}_i^\ell}.
    \end{aligned}
\]
The conditional uncentered second moments of the vectors satisfy
\begin{equation}\label{eqn:transformer-gram-recursion}
    \infG_{i,j}^\ell
    \coloneqq
    \EE\left[
        Z^{\vx_i^\ell}Z^{\vx_j^\ell}
        \given\infvp^{\le\ell}
    \right]
    =\infGamma_{i,j}^\ell+(\infmSigma^\ell_{\Frole,2})_{i,j}.
\end{equation}
The attention and FFN output coordinates are centered under this conditioning, so the attention residuals and updated vectors retain the initial mean.

\paragraph{Limiting distribution of $\vx^L$.}
Iterating the residual updates gives the terminal conditional distribution
\[
    (Z^{\vx_i^L})_{i\in[s]}\mid\infvp^{\le L}
    \sim
    \fN\left(
        \vmu,\infmG^L-\vmu\vmu^\transpose
    \right).
\]
Averaging over $\infvp^{\le L}$ yields a Gaussian mixture distribution.

\begin{figure}[!htbp]
    \centering
    \includegraphics[width=\linewidth]{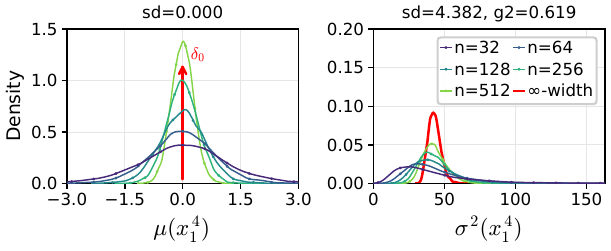}
    \caption{
        \textbf{Empirical moments at the final layer.}
        Distributions across initializations of $\mu(\vx_1^4)=n^{-1}\sum_{\alpha=1}^n x_{1,\alpha}^4$ (left) and $\sigma^2(\vx_1^4)=n^{-1}\sum_{\alpha=1}^n(x_{1,\alpha}^4-\mu(\vx_1^4))^2$ (right).
        The \textcolor{red}{red} arrow denotes the limiting point mass at zero.
    }
    \label{fig:transformer-final-layer-empirical-moments}
\end{figure}

\section{Experiments}\label{sec:experiments}

We simulate the full-attention Transformer of \cref{sec:transformer-limits} with $L=s=4$, ReLU FFNs, i.i.d.\ standard Gaussian inputs and $\fN(0,1/n)$ weight entries, using $10{,}000$ independent initializations for each finite width.
In \cref{fig:transformer-full-attention-coordinates}, the distributions of $x_{1,1}^{\ell}=(\vx_1^\ell)_1$, $\ell=1,\dots,4$, approach the predicted distributions of $Z^{\vx_1^\ell}$ as width increases.

\paragraph{Randomness of empirical moments.}
With the zero-mean inputs and initialization specified above, \cref{eqn:nd-master-empirical-moment-limit,eqn:transformer-gram-recursion} yield $\mu(\vx_1^4)\pto0$ and $\sigma^2(\vx_1^4)\dto\infG_{1,1}^4$.
In \cref{fig:transformer-final-layer-empirical-moments}, the empirical mean concentrates at zero, while the limiting variance distribution remains nondegenerate.

\begin{figure}[!htbp]
    \centering
    \includegraphics[width=\linewidth]{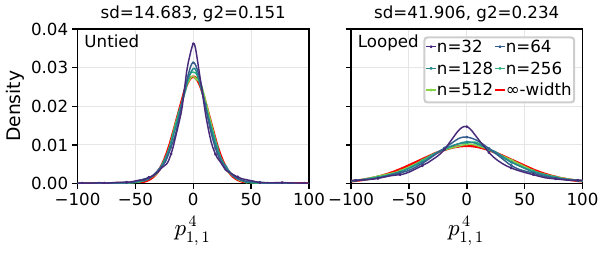}
    \caption{
        \textbf{Attention-score distributions with independent and shared weights.}
        We show the densities of score $p_{1,1}^4$ for four independent layers (left) and four looped layers (right).
        The finite-width curves correspond to $n=32,64,128,256,512$; the \textcolor{red}{red} curves show the limiting densities.
    }
    \label{fig:transformer-independent-and-looped-scores}
\end{figure}

\paragraph{Weight sharing.}
We repeat one Transformer block for four steps, reusing all six weight matrices.
For this finite \NetsorDot program, we use Gaussian conditioning to jointly sample the limiting \MatMul output coordinates and scores across loops (\cref{app:looped-transformer-limits}).
Compared with independent layers, weight sharing broadens the distribution of $p_{1,1}^4$ in \cref{fig:transformer-independent-and-looped-scores}, and this difference persists at infinite width.

\begin{figure}[!htbp]
    \centering
    \includegraphics[width=\linewidth]{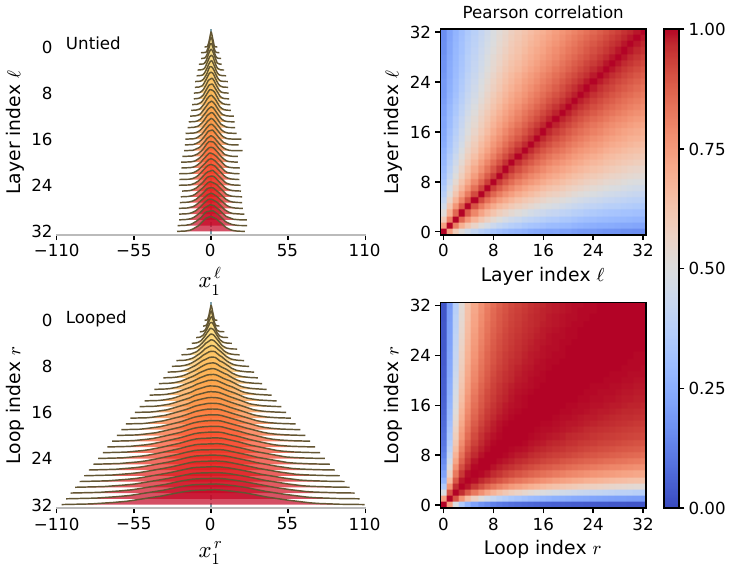}
    \caption{
        \textbf{Infinite-width Transformers with Pre-RMSNorm.}
        Rows show 32 independent layers (top) and 32 loops of one shared block (bottom).
        Left: Gaussian kernel density estimates for $Z^{\vx_1^\ell}$ or $Z^{\vx_1^r}$ at depths $0,\dots,32$, scaled to equal peak height.
        Right: Pearson correlations between steps for the same coordinate.
        Both are estimated from $10{,}000$ samples of the joint limiting trajectory.
    }
    \label{fig:rmsnorm-coordinates-and-depth-correlations}
\end{figure}

\paragraph{Signal propagation across depth.}
We sample the joint limiting laws of 32 independent layers and 32 loops of one shared block (\cref{app:prenorm-transformer-limits,app:looped-prenorm-transformer-limits}), using Pre-RMSNorm at both branch inputs with $\epsilon=10^{-6}$.
The sequence length, input distribution, activation and weight-variance parameters are those of the four-layer experiment above.
In \cref{fig:rmsnorm-coordinates-and-depth-correlations}, the looped model develops broader marginal distributions and stronger correlations between later steps than the untied model.

\paragraph{Additional experiments.}
Further comparisons cover causal masking (\cref{app:experiments-causal-masking}), looped Transformers (\cref{app:experiments-looped-transformers}), multi-head and grouped-query attention (\cref{app:experiments-mha-gqa}), and Pre-Norm Transformers (\cref{app:experiments-prenorm}).

\section{Conclusion}\label{sec:conclusion}

We extend Tensor Programs to $1/\sqrt{n}$-scaled attention and characterize the joint infinite-width limits of attention scores, vector coordinates and empirical moments at Gaussian initialization.
Nondegenerate random scores can produce nondeterministic empirical-moment limits, and the resulting framework provides limiting distributions and sampling recipes for the Transformer architectures studied here.

Following the treatment of matrix transposes in \citet{yang2020tensor3}, extending our framework to reuse weight matrices together with their transposes would enable joint analysis of forward and backward computations.
This would provide a basis for studying how parametrization affects training dynamics and feature learning in Transformers with $1/\sqrt{n}$-scaled attention \citep{yang2021tensor2b,yang2021tensor4}.

\FloatBarrier
\clearpage
\section*{Acknowledgements}
The authors acknowledge support from the National Natural Science Foundation of China Grant 04130200126. 
\section*{AI Use Statement}
We used generative AI tools to edit the paper for readability and to write and edit parts of the plotting and analysis code.
We also used these tools to help verify the mathematical proofs.
The authors reviewed all AI-edited text, tested the AI-assisted code, and checked every AI-assisted figure against the underlying experimental data.
We take responsibility for the final content of this work, including text, code, and figures produced with the aid of generative AI.

\section*{Impact Statement}
This work aims to advance the theoretical understanding of Transformers at random initialization.
We do not identify specific societal consequences that require discussion beyond those generally associated with advances in machine learning.

\bibliography{references}
\bibliographystyle{icml2027}

\clearpage
\appendix
\onecolumn

\etocdepthtag.toc{appendix}
\begingroup
    \hypersetup{linkcolor=black}
    \etocsettagdepth{mainmatter}{none}
    \etocsettagdepth{appendix}{subsection}
    \renewcommand{\contentsname}{Appendix Contents}
    \tableofcontents
\endgroup

\crefalias{section}{appendix}
\crefalias{subsection}{appendix}
\crefalias{subsubsection}{appendix}
\crefname{appendix}{Appendix}{Appendices}



\section{Additional Examples for \NetsorDot}\label{app:nd-examples}

We supplement \cref{sec:transformer-limits} with applications to weight sharing and multi-head attention.
We compute the joint limiting distribution of score histories and a finite collection of coordinate slices in each application using \cref{def:nd-limiting-laws,thm:nd-master}.
For the common random functions and score process, we use \cref{def:ndp-limiting-laws} with $\fC=\varnothing$ and no use of \MomentDot.

\subsection{Infinite-width limit of looped Transformers}\label{app:looped-transformer-limits}

Universal Transformers applied shared attention and transition weights recurrently over depth \citep{dehghani2019universal}.
Cross-layer sharing subsequently supported parameter reduction in ALBERT \citep{lan2020albert}, while later work trained looped Transformers for in-context data fitting \citep{yang2024looped}.
More recent language models include Huginn, which increases inference computation through recurrent latent updates \citep{geiping2025scaling}, and the Loopie mixture-of-experts series, which repeats each layer before advancing \citep{gao2026loopies}.
We derive the joint limit of the score history and finitely many coordinate slices at initialization when a residual Transformer block is applied repeatedly with shared weights.

\paragraph{Setup.}

We apply the single-head residual block of \cref{sec:transformer-limits} $N$ times to a sequence of length $s$ without normalization.
Neither $N$ nor $s$ varies with $n$.
We draw the initial token embeddings and the six matrices once as in \cref{stp:nd-initialization}.
We take $\mW_{\Qrole}\in\fW_{\Qrole}$ and $\mW_{\Krole}\in\fW_{\Krole}$, and use four distinct matrices in $\fW\setminus(\fW_{\Qrole}\sqcup\fW_{\Krole})$ for the V, O and FFN projections.
We reuse these matrices and the same coordinatewise pseudo-Lipschitz activation $\phi$ in every loop.
We therefore omit the loop index on the matrices and their parameters $\sigma_{\role}$ ($\role\in\set{\Qrole,\Krole,\Vrole,\Orole}$) and $\sigma_{\Frole,t}$ ($t\in\set{1,2}$).
We use the same nonempty masks $I_i\subseteq[s]$ in every loop, with $I_i=[s]$ for full attention and $I_i=[i]$ for causal attention.

At loop $r\in[N]$, we write $(\vq_i^r,\vk_i^r,\vv_i^r) = (\vg_{\Qrole,i}^r,\vg_{\Krole,i}^r,\vg_{\Vrole,i}^r)$ and form
\[
    \begin{aligned}
        \vg_{\role,i}^r&=\mW_{\role}\vx_i^{r-1}
        (\role\in\set{\Qrole,\Krole,\Vrole}),
        &\widetilde{\vv}_j^r&=\mW_{\Orole}\vv_j^r,\\
        p_{i,j}^r&=n^{-1/2}(\vq_i^r)^\transpose\vk_j^r,
        &A_{i,j}^r
        &=\frac{\1_{\set{j\in I_i}}e^{p_{i,j}^r}}
            {\sum_{l\in I_i}e^{p_{i,l}^r}}.
    \end{aligned}
\]
We collect the masked weights in $\mA^r=(A_{i,j}^r)_{i,j\in[s]}$.
The finite-width residual block is
\[
    \begin{aligned}
        \vo_i^r&=\sum_{j=1}^s A_{i,j}^r\widetilde{\vv}_j^r,
        &\vz_i^r&=\vx_i^{r-1}+\vo_i^r,\\
        \vh_i^r&=\mW_{\Frole,1}\vz_i^r,
        &\widetilde{\vz}_i^r&=\phi(\vh_i^r),\\
        \widetilde{\vh}_i^r&=\mW_{\Frole,2}\widetilde{\vz}_i^r,
        &\vx_i^r&=\vz_i^r+\widetilde{\vh}_i^r.
    \end{aligned}
\]

\begin{figure*}[!htbp]
    \centering
    \includegraphics[width=\linewidth]{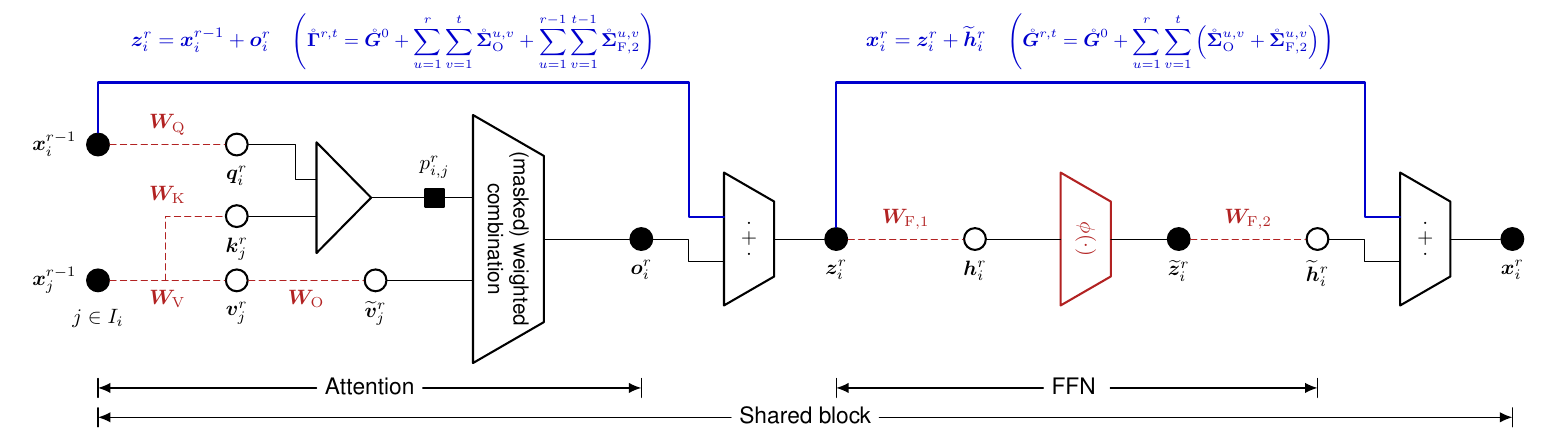}
    \caption{
        \textbf{One shared residual Transformer block.}
        We repeat this block for $r=1,\dots,N$, reusing all six matrices and $\phi$, highlighted in \textcolor{\colorShared}{red}.
        We show residual connections and their update formulas in \textcolor{\colorResNet}{blue}.
        The displayed cross-loop moments use the arguments $\vp,\vp'$, each restricted to the history of the corresponding vector.
        We use the graphical conventions of \cref{fig:attention-scaling-comparison}.
    }
    \label{fig:looped-transformer-block}
\end{figure*}

For column-stacked tokens, $\mO^r=\mW_{\Orole}\ATTN(\mQ^r,\mK^r,\mV^r)$ with these masks.
We illustrate one shared block in \cref{fig:looped-transformer-block}.
We apply \cref{thm:nd-master} to the program obtained by unrolling the block $N$ times, using the regularity verification in \cref{sec:transformer-limits} and the treatment of matrix reuse below.

\paragraph{Attention block.}

Since loops $r$ and $t$ use the same matrices, we need the cross moments of their inputs.
As in \cref{def:ndp-limiting-laws}, we evaluate the same random functions at deterministic histories $\vp,\vp'$, restricting each argument to the scores available to the corresponding vector.
Write $\vmu=(\EE Z^{\vx_i^0})_{i\in[s]}$ and $\infG_{i,j}^0=\EE[Z^{\vx_i^0}Z^{\vx_j^0}]$.
For the vectors and attention residuals, define
\[
    \begin{aligned}
        \infG_{i,j}^{r,t}(\vp,\vp')
        &\coloneqq
        \EE\left[Z^{\vx_i^r}(\vp)Z^{\vx_j^t}(\vp')\right],\\
        \infGamma_{i,j}^{r,t}(\vp,\vp')
        &\coloneqq
        \EE\left[Z^{\vz_i^r}(\vp)Z^{\vz_j^t}(\vp')\right].
    \end{aligned}
\]
By \ZMatMul in \cref{def:ndp-limiting-laws}, the coordinate functions of the attention and FFN output projections are centered and independent of the initial row.
Hence the vectors and attention residuals have mean $\vmu$, and $\infmG^{0,t}=\infmG^{t,0}=\infmG^0$.
For any finite collection of loops and histories, the resulting moment matrices are positive semidefinite, with $\infmG^{t,r}(\vp',\vp)=(\infmG^{r,t}(\vp,\vp'))^\transpose$ and likewise for $\infmGamma$.
We omit $(\vp,\vp')$ when clear.
For $\role\in\set{\Qrole,\Krole,\Vrole}$, \ZMatMul gives

\[
    \Cov\left(
        Z^{\vg_{\role,i}^{r}}(\vp),Z^{\vg_{\role,j}^{t}}(\vp')
    \right)
    =
    \sigma_{\role}^2
    \infG_{i,j}^{r-1,t-1}(\vp,\vp').
\]

For the projected-value coordinates $Z^{\widetilde{\vv}_j^{r}}$, we obtain

\[
    \Cov\left(
        Z^{\widetilde{\vv}_j^{r}}(\vp),Z^{\widetilde{\vv}_{j'}^{t}}(\vp')
    \right)
    =
    (\sigma_{\Orole}\sigma_{\Vrole})^2
    \infG_{j,j'}^{r-1,t-1}(\vp,\vp').
\]

For loops $u,v\in[N]$ and tokens $i,j\in[s]$, let $\infp_{i,j}^{u,v}(\vp)$ be the score function corresponding to $p_{i,j}^{u,v}=n^{-1/2}(\vq_i^u)^\transpose\vk_j^v$.
At loop $r$, we compute all scores with $\max(u,v)=r$, but only those with $u=v=r$ enter the attention matrix:
\[
    \infvp^r=\left(\infp_t^r(\infvp^{<r})\right)_{t=1}^{d_r},\qquad
    \infmP^r=(\infp_{i,j}^r)_{i,j\in[s]},\qquad
    \infp_{i,j}^r=\infp_{i,j}^{r,r}(\infvp^{<r}).
\]
By \ZScore in \cref{def:ndp-limiting-laws}, the score process is centered Gaussian and independent of the random row functions, with covariance
\[
    \Cov\left(
        \infp_{i,j}^{u,v}(\vp),\infp_{i',j'}^{u',v'}(\vp')
    \right)
    =
    \sigma_{\Qrole}^2\sigma_{\Krole}^2
    \infG_{i,i'}^{u-1,u'-1}(\vp,\vp')
    \infG_{j,j'}^{v-1,v'-1}(\vp,\vp').
\]
We keep all scores in the history in program order, including duplicates and scores not used by attention.

For $N=2$, we obtain
\[
    \infvp^1=\left(\infp_t^1(\varnothing)\right)_{t=1}^{d_1},\qquad
    \infvp^2=\left(\infp_t^2(\infvp^1)\right)_{t=1}^{d_2}.
\]
$\infvp^1$ supplies the entries of $\infmP^1$.
The coordinates of $\infvp^2$ correspond to $\infp_{i,j}^{1,2}(\infvp^1)$, $\infp_{i,j}^{2,1}(\infvp^1)$ and $\infp_{i,j}^{2,2}(\infvp^1)$, for $i,j\in[s]$.
We extract $\infmP^2$ from the last family.

Fix a history $\vy=(\vy^1,\dots,\vy^{r-1})$ and write $\Trunc_{<a}\vy=(\vy^1,\dots,\vy^{a-1})$ for the history before loop $a\le r$.
Evaluating the score functions of each loop $a\le r$ at $\Trunc_{<a}\vy$ gives a centered Gaussian vector with covariance blocks $\infmSigma_{\prole}^{u,v}(\vy)$, $u,v\in\set{<r,r}$.
By \cref{lem:tools-adaptive-gaussian-evaluation},
\[
    \infvp^r\given\infvp^{<r}=\vy
    \sim\fN\left(\infvmu_{\prole}^r(\vy),\infmSigma_{\prole}^r(\vy)\right),
\]
where
\[
    \begin{aligned}
        \infvmu_{\prole}^r(\vy)
        &=
        \infmSigma_{\prole}^{r,<r}(\vy) \left(\infmSigma_{\prole}^{<r,<r}(\vy)\right)^\pinv \vy,\\
        \infmSigma_{\prole}^r(\vy)
        &=
        \infmSigma_{\prole}^{r,r}(\vy) - \infmSigma_{\prole}^{r,<r}(\vy) \left(\infmSigma_{\prole}^{<r,<r}(\vy)\right)^\pinv \left(\infmSigma_{\prole}^{r,<r}(\vy)\right)^\transpose.
    \end{aligned}
\]
Here $\pinv$ denotes the Moore--Penrose pseudoinverse.
The first score vector is centered, but the conditional mean can be nonzero in later loops because the Q/K matrices are shared.
To sample $\infvp^r$, we use $\vy=\infvp^{<r}$ and a measurable factor $\mD_{\prole}^r(\vy)$ satisfying $\mD_{\prole}^r(\vy)(\mD_{\prole}^r(\vy))^\transpose=\infmSigma_{\prole}^r(\vy)$.
We use the same-loop scores $\infmP^r$ to compute $\infmA^r$ and update the moments before the next loop.

For a history $\vp$, let $p_{i,j}^r$ denote the score for tokens $i,j$ in loop $r$ and write $\infmA^r(\vp)=(\infA_{i,j}^r(\vp))_{i,j\in[s]}$.
Then
\[
    \infA_{i,j}^r(\vp)=\frac{\1_{\set{j\in I_i}}e^{p_{i,j}^r}}{\sum_{l\in I_i}e^{p_{i,l}^r}},
    \qquad
    Z^{\vo_i^r}(\vp)=\sum_{j=1}^s\infA_{i,j}^r(\vp)Z^{\widetilde{\vv}_j^r}(\vp).
\]
$(Z^{\vo_i^r}(\vp))_{i\in[s]}$ are centered jointly Gaussian across loops and history argument values, with covariance blocks
\[
    \infmSigma^{r,t}_{\Orole}(\vp,\vp')
    =
    (\sigma_{\Orole}\sigma_{\Vrole})^2
    \infmA^r(\vp)
    \infmG^{r-1,t-1}(\vp,\vp')
    (\infmA^t(\vp'))^\transpose.
\]

\paragraph{FFN block.}

The unnormalized residual is $Z^{\vz_i^r}=Z^{\vx_i^{r-1}}+Z^{\vo_i^r}$, with uncentered second moments
\[
    \infmGamma^{r,t}=\infmG^0+\sum_{u\le r,v\le t}\infmSigma^{u,v}_{\Orole}
    +\sum_{u<r,v<t}\infmSigma^{u,v}_{\Frole,2}.
\]
For the two Gaussian FFN projection families, we have
\[
    \begin{gathered}
        \Cov\left(
            Z^{\vh_i^r}(\vp),Z^{\vh_j^t}(\vp')
        \right)
        =\sigma_{\Frole,1}^2\infGamma_{i,j}^{r,t}(\vp,\vp'),\\
        \left(
            \infmSigma_{\Frole,2}^{r,t}(\vp,\vp')
        \right)_{i,j}
        \coloneqq\sigma_{\Frole,2}^2
        \EE\left[
            \phi\left(Z^{\vh_i^r}(\vp)\right)\phi\left(Z^{\vh_j^t}(\vp')\right)
        \right].
    \end{gathered}
\]
We take this expectation under the centered joint Gaussian law specified by the first-projection covariance above, with marginal variances $\sigma_{\Frole,1}^2\infGamma_{i,i}^{r,r}(\vp,\vp)$ and $\sigma_{\Frole,1}^2\infGamma_{j,j}^{t,t}(\vp',\vp')$.
The coordinate functions of the projected values and the two FFN projections are mutually independent and independent of $(Z^{\vx_i^0})_{i\in[s]}$, with $\Cov(Z^{\widetilde{\vh}_i^r}(\vp),Z^{\widetilde{\vh}_j^t}(\vp'))=\left(\infmSigma_{\Frole,2}^{r,t}(\vp,\vp')\right)_{i,j}$.
Consequently,
\[
    \begin{aligned}
        Z^{\vx_i^r}(\vp)
        &=
        Z^{\vx_i^0}
        +\sum_{u=1}^r
        \left(Z^{\vo_i^u}(\vp)+Z^{\widetilde{\vh}_i^u}(\vp)\right),\\
        \infmG^{r,t}
        &=\infmG^0
        +\sum_{u\le r,v\le t}
        \left(\infmSigma^{u,v}_{\Orole}+\infmSigma^{u,v}_{\Frole,2}\right).
    \end{aligned}
\]
We compute these moments in increasing order of $\max(r,t)$, starting with the attention outputs, then the residuals and FFN outputs, and finally the updated vectors.
We evaluate the activation-product expectation by quadrature or Monte Carlo.

\paragraph{Limiting distribution of $\vx^N$.}
The residual sums above give
\[
    (Z^{\vx_i^N})_{i\in[s]}\mid\infvp^{\le N}
    \sim
    \fN\left(
        \vmu,\infmG^{N,N}-\vmu\vmu^\transpose
    \right).
\]
Averaging over $\infvp^{\le N}$ gives a Gaussian mixture.

\paragraph{Sampling recipe.}
We sample the limiting V, O and FFN projection coordinates jointly across loops by Gaussian conditioning, accounting for the reuse of each matrix.
For each coordinate index, we jointly sample the initial coordinates and the limiting \MatMul output coordinates using the covariance blocks above, then form the attention sums, activations and residuals.
We sample any requested Q/K/V projections jointly with these variables.
Conditional on the shared score history, distinct coordinates use independent copies of this complete trajectory.
Fix one of these shared matrices $\mW$ and let $\mB^r$ denote the coefficient matrix in its loop-$r$ conditional mean.
We write its loop-$r$ inputs and outputs as $\vu_{W,i}^r$ and $\vy_{W,i}^r=\mW\vu_{W,i}^r$.
For $W=\Vrole,\Orole,(\Frole,1),(\Frole,2)$, the input--output pairs are respectively $(\vx_i^{r-1},\vv_i^r)$, $(\vv_i^r,\widetilde{\vv}_i^r)$, $(\vz_i^r,\vh_i^r)$ and $(\widetilde{\vz}_i^r,\widetilde{\vh}_i^r)$.
We define the uncentered input-moment blocks by
\[
    \left(
        \infmG_W^{a,b}(\vp,\vp')
    \right)_{i,j}
    \coloneqq
    \EE\left[
        Z^{\vu_{W,i}^a}(\vp)Z^{\vu_{W,j}^b}(\vp')
    \right],
\]
using each input vector's own completed-history restriction.
The input-moment blocks are
\[
    \begin{aligned}
        \infmG_{\Vrole}^{a,b}(\vp,\vp')
        &=\infmG^{a-1,b-1}(\vp,\vp'),\\
        \infmG_{\Orole}^{a,b}(\vp,\vp')
        &=\sigma_{\Vrole}^2 \infmG^{a-1,b-1}(\vp,\vp'),\\
        \infmG_{\Frole,1}^{a,b}(\vp,\vp')
        &=\infmGamma^{a,b}(\vp,\vp'),\\
        \left(\infmG_{\Frole,2}^{a,b}(\vp,\vp')\right)_{i,j}
        &=\EE\left[
            \phi\left(Z^{\vh_i^a}(\vp)\right)
            \phi\left(Z^{\vh_j^b}(\vp')\right)
        \right].
    \end{aligned}
\]
We stack the preceding outputs $(Z^{\vy_{W,i}^a})_{a<r,\,i\in[s]}$ chronologically.
For one history $\vp$, the update is
\[
    (Z^{\vy_{W,i}^r})_{i\in[s]}
    =(\mB^r)^\transpose(Z^{\vy_{W,i}^a})_{a<r,\,i\in[s]}
    +\mD_W^r\vxi_{y,W}^r,
    \qquad
    \mB^r=(\infmG_W^{<r,<r})^\pinv\infmG_W^{<r,r},
\]
\[
    \mD_W^r(\mD_W^r)^\transpose
    =\sigma_W^2\left(\infmG_W^{r,r}
    -\infmG_W^{r,<r}(\infmG_W^{<r,<r})^\pinv\infmG_W^{<r,r}\right).
\]
Here $\mB^r\in\RR^{s(r-1)\times s}$ and we may take $\mD_W^r\in\RR^{s\times s}$ even when the conditional covariance is singular.
At $r=1$ the conditional mean is zero; thereafter we condition on all earlier outputs of $\mW$.
The standard Gaussian vectors $\vxi_{y,W}^r$ are independent across matrices, loops and coordinate indices, and independent of the initial row and score process.
For several histories, we apply the same update jointly using the cross moments $\infmG_W^{a,b}(\vp,\vp')$.

For any finite collection of loops and histories, let $\vxi$ collect the independent standard Gaussian variables used to sample the initial row and the \MatMul outputs.
With $\vzeta=(1,\vxi^\transpose)^\transpose$, we can write
\[
    \begin{aligned}
        (Z^{\vx_i^r})_{i\in[s]}&=\mC_x^r\vzeta,
        &(Z^{\vz_i^r})_{i\in[s]}&=\mC_z^r\vzeta,\\
        (Z^{\vo_i^r})_{i\in[s]}&=\mC_o^r\vzeta,
        &(Z^{\widetilde{\vh}_i^r})_{i\in[s]}&=\mC_{\widetilde h}^r\vzeta.
    \end{aligned}
\]
We initialize $\mC_x^0=(\vmu,\mL_0)$ with $\mL_0\mL_0^\transpose=\infmG^0-\vmu\vmu^\transpose$.
We stack the coefficients from loops before $r$ vertically in $\mC_f^{<r}$ for each $f$.
Since the first column accounts for the mean, the same Gaussian variables at $\vp$ and $\vp'$ give
\[
    \infmG^{r,t}(\vp,\vp')=\mC_x^r(\vp)(\mC_x^t(\vp'))^\transpose,
    \qquad
    \infmGamma^{r,t}(\vp,\vp')=\mC_z^r(\vp)(\mC_z^t(\vp'))^\transpose.
\]
For additional histories, we condition on the coordinates already sampled, append any new independent standard Gaussian variables to $\vxi$ and pad the earlier coefficient matrices with zero columns.

\subsection{Infinite-width limit of Transformers with multi-head attention}\label{app:multi-head-attention-limits}

We compute the joint limiting distribution of a finite collection of coordinate slices and the complete score history of a residual Transformer with multi-head attention (MHA) \citep{vaswani2017attention} and a rectangular feed-forward network (FFN).

\paragraph{Setup.}
We use no normalization and take $n_H\to\infty$ with the positive integers $H,J,L,s$ held fixed.
The embedding and FFN widths are $n=Hn_H$ and $m=Jn_H$, respectively.
Thus $J=H$ gives $m=n$, and $J=4H$ gives $m=4n$.
We index attention heads by $\eta\in[H]$ and embedding blocks by $a,b\in[H]$.
For token $i\in[s]$ and layer $0\le\ell\le L$, we write
\[
    \vx_i^\ell=
    \left((\vx_i^{\ell,a})^\transpose\right)_{a\in[H]}^\transpose,
    \qquad \vx_i^{\ell,a}\in\RR^{n_H}.
\]
We initialize $(x_{i,\alpha}^{0,a})_{a\in[H],\,i\in[s]}$ i.i.d.\ across $\alpha\in[n_H]$, independently of all matrices, from a Gaussian law that does not depend on $n_H$.
We denote its block means and uncentered second moments by
\[
    \mu_i^a\coloneqq\EE[Z^{\vx_i^{0,a}}],
    \qquad
    \infG_{i,j}^{0;a,b}\coloneqq
    \EE[Z^{\vx_i^{0,a}}Z^{\vx_j^{0,b}}],
    \qquad
    \vmu^a=(\mu_i^a)_{i\in[s]}.
\]
This distribution allows nonzero means, correlations between tokens and embedding blocks, and a singular block-stacked covariance $(\infG_{i,j}^{0;a,b}-\mu_i^a\mu_j^b)_{(a,i),(b,j)}$.
We recover the original $n$-dimensional token initialization in \cref{stp:nd-initialization} by taking $H$ independent blocks with the same prescribed joint distribution across tokens.

We draw the attention and FFN matrices independently within and across layers.
Each head has column maps $\mW_{\role}^{\ell,\eta}\in\RR^{n_H\times n}$, $\role\in\set{\Qrole,\Krole,\Vrole}$, $\eta\in[H]$, and the whole output projection is $\mW_{\Orole}^{\ell}\in\RR^{n\times n}$.
We use i.i.d.\ centered Gaussian entries with variances $(\sigma_{\role}^\ell)^2/n$ and $(\sigma_{\Orole}^\ell)^2/n$, respectively.
The positive parameters $\sigma_{\role}^\ell$ and $\sigma_{\Orole}^\ell$ do not depend on $n_H$.
We fix nonempty mask sets $I_i\subseteq[s]$: full and causal attention use $I_i=[s]$ and $I_i=[i]$, while a backward window of prescribed size changes only these sets.
The finite-width attention block is
\[
    \begin{aligned}
        \overline{\vq}_i^{\ell,\eta}&=\mW_{\Qrole}^{\ell,\eta}\vx_i^{\ell-1},
        &\overline{\vk}_i^{\ell,\eta}&=\mW_{\Krole}^{\ell,\eta}\vx_i^{\ell-1},
        &\overline{\vv}_i^{\ell,\eta}&=\mW_{\Vrole}^{\ell,\eta}\vx_i^{\ell-1},\\
        p_{i,j}^{\ell,\eta}&=\frac{(\overline{\vq}_i^{\ell,\eta})^\transpose\overline{\vk}_j^{\ell,\eta}}{\sqrt{n_H}},
        &A_{i,j}^{\ell,\eta}&=\frac{\1_{\set{j\in I_i}}e^{p_{i,j}^{\ell,\eta}}}
            {\sum_{l\in I_i}e^{p_{i,l}^{\ell,\eta}}},
        &\doubleoverline{\vv}_i^{\ell,\eta}&=\sum_{j=1}^s A_{i,j}^{\ell,\eta}\overline{\vv}_j^{\ell,\eta}.
    \end{aligned}
\]

We collect the head weights in $\mA^{\ell,\eta}=(A_{i,j}^{\ell,\eta})_{i,j\in[s]}$.
Concatenating the mixed head values gives
\[
    \overline{\vo}_i^\ell=\mW_{\Orole}^\ell
    \left((\doubleoverline{\vv}_i^{\ell,\eta})^\transpose\right)_{\eta\in[H]}^\transpose,
    \qquad \vz_i^\ell=\vx_i^{\ell-1}+\overline{\vo}_i^\ell.
\]
This whole-output projection convention absorbs the head aggregation scaling.
Equivalently, separate per-head output maps with entry variance $(\sigma_{\Orole}^\ell)^2/n_H$ would contribute full $n$-dimensional outputs that are summed with a factor $1/\sqrt{H}$.

We pass the unnormalized attention residual $\vz_i^\ell$ to the FFN.
Its original rectangular maps are
\[
    \mW_{\Frole,1}^{\ell}\in\RR^{m\times n},
    \qquad
    \mW_{\Frole,2}^{\ell}\in\RR^{n\times m},
\]
and the tokenwise update is
\[
    \vx_i^{\ell}
    =\vz_i^{\ell}
    +\mW_{\Frole,2}^{\ell}
    \phi^{\ell}\!\left(
    \mW_{\Frole,1}^{\ell}\vz_i^{\ell}
    \right).
\]
We write $\overline{\vh}_i^\ell=\mW_{\Frole,1}^\ell\vz_i^\ell$, $\widetilde{\vz}_i^\ell=\phi^\ell(\overline{\vh}_i^\ell)$ and $\overline{\widetilde{\vh}}_i^\ell=\mW_{\Frole,2}^\ell\widetilde{\vz}_i^\ell$ for its intermediate vectors.
We use a coordinatewise pseudo-Lipschitz activation $\phi^\ell$ whose order and constant do not depend on $n_H$.
The two matrices are independent and have i.i.d.\ centered Gaussian entries with variances $(\sigma_{\Frole,1}^{\ell})^2/n$ and $(\sigma_{\Frole,2}^{\ell})^2/m$, respectively, where the parameters $\sigma_{\Frole,t}^\ell>0$ do not depend on $n_H$.
We pass $\vx_i^\ell$ to the next layer and take $\vx_i^L$ as the terminal vector.
The same FFN follows the unnormalized residual of the grouped-query attention extension below.

The full-rank multi-head model in \citet{sakai2025infinite} gives each head $n$ coordinates, uses square $n\times n$ Q/K/V/O matrices and combines the $H$ head outputs with a factor $1/\sqrt{H}$.
We can use the attention calculation in \cref{sec:transformer-limits} for that model by using different matrices for different heads, retaining scores for all available ordered Q/K endpoint pairs and combining the head outputs coordinatewise.
The rectangular $n_H$-dimensional heads considered here match the usual Transformer dimensions and are also discussed as low-rank attention in the experiments of \citet[Appendix~B.2]{sakai2025infinite}.

We take $n_H$ as the program width, representing each embedding by $H$ program vectors and each FFN hidden vector by $J$ program vectors.
Partitioning the projections into $n_H\times n_H$ matrices preserves the finite-width computation and gives a finite \NetsorDot Program.
We derive its limiting laws and then give a sampling recipe in the original embedding and head coordinates.

We use the joint limiting functions and score recursion of \cref{def:ndp-limiting-laws}, retaining all auxiliary scores and duplicate entries.
Each vector or score uses its own completed history: the layer-$\ell$ inputs and Q/K projections use preceding histories, while the attention weights and FFN use the completed current history.

Each embedding block is a separate program vector.
Its coordinate $\alpha\in[n_H]$ corresponds to the original embedding coordinate
\[
    \gamma=(a-1)n_H+\alpha,\qquad
    x_{i,\gamma}^\ell=x_{i,\alpha}^{\ell,a}.
\]
At a given $\alpha$, we sample the coordinates $(x_{i,\alpha}^{0,a})_{a\in[H],\,i\in[s]}$ jointly and use the same random row function across layers and histories.
Conditional on the score history, different $\alpha$ give independent copies of this trajectory, but blocks at the same $\alpha$ may be dependent.

To compute the moments in the original embedding coordinates, fix two histories $\vp,\vp'$.
For $t\in\set{0,\dots,L}$, the finite-width block Grams and original-coordinate Gram satisfy
\[
    \begin{aligned}
        \mG^{t;a,b}(\vp,\vp')
        &\coloneqq\left(\frac{(\vx_i^{t,a}(\vp))^\transpose
            \vx_j^{t,b}(\vp')}{n_H}\right)_{i,j\in[s]},\\
        \overline{\mG}^{t}(\vp,\vp')
        &\coloneqq\left(\frac{(\vx_i^t(\vp))^\transpose
            \vx_j^t(\vp')}{n}\right)_{i,j\in[s]}
        =\frac{1}{H}\sum_{a=1}^H
        \mG^{t;a,a}(\vp,\vp').
    \end{aligned}
\]
The last equality follows by summing the inner products over embedding blocks and does not require independence between blocks.
The corresponding limiting uncentered second-moment blocks are
\[
    \begin{aligned}
        \infmG^{t;a,b}(\vp,\vp')
        &\coloneqq\left(\EE[Z^{\vx_i^{t,a}}(\vp)Z^{\vx_j^{t,b}}(\vp')]\right)_{i,j\in[s]},\\
        \overline{\infmG}^{t}(\vp,\vp')
        &\coloneqq\frac{1}{H}\sum_{a=1}^H\infmG^{t;a,a}(\vp,\vp').
    \end{aligned}
\]
By \cref{lem:ndp-proof-deterministic-argument-empirical-limits}, the block Grams converge in probability to the corresponding cross moments.
At the actual histories, they converge in distribution jointly with the scores and vector coordinates by \cref{thm:nd-master}.
The Q/K/V projections of the full embedding use only the average of the diagonal blocks, whereas the joint vector-coordinate distribution uses every block.
Since the centered output projections preserve the means $\vmu^a$, the covariance between blocks $a$ and $b$ is $\infmG^{t;a,b}-\vmu^a(\vmu^b)^\transpose$.
For the attention residuals we similarly write $\overline{\infmGamma}^{\ell}=H^{-1}\sum_a\infmGamma^{\ell;a,a}$.
We omit history arguments when clear.

\subsubsection{MHA block}\label{app:mha-block}

\begin{figure*}[!htbp]
    \centering
    \includegraphics[width=\linewidth]{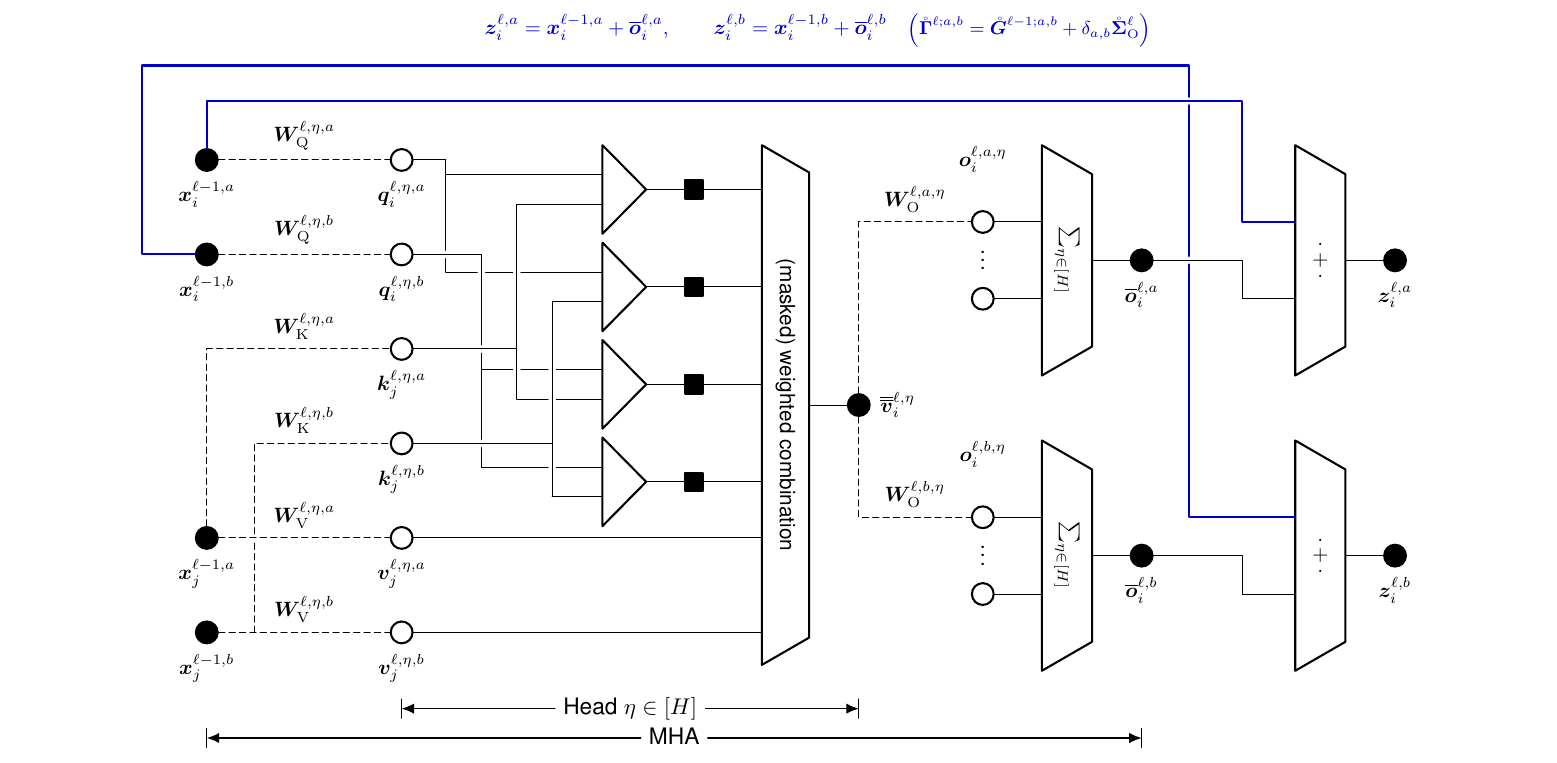}
    \caption{
        \textbf{Square-block computation of multi-head attention.}
        We show head $\eta$ with representative token indices $i,j$ and block indices $a,b$.
        We project $\doubleoverline{\vv}_i^{\ell,\eta}$ into each output block and sum over heads to obtain $\overline{\vo}_i^{\ell,a}$.
        Residual streams and updates are \textcolor{\colorResNet}{blue}.
        We use the graphical conventions of \cref{fig:attention-scaling-comparison}.
    }
    \label{fig:mha-block-computation}
\end{figure*}

\paragraph{Program representation.}
We illustrate the square-block attention computation in \cref{fig:mha-block-computation}.
We take program width $n_H$ and partition the maps as
\[
    \begin{aligned}
        \mW_{\role}^{\ell,\eta}
        &=
        \left[\,\mW_{\role}^{\ell,\eta,1}\ \cdots\ \mW_{\role}^{\ell,\eta,H}\,\right],
        \qquad \role\in\set{\Qrole,\Krole,\Vrole},\\
        \mW_{\Orole}^{\ell}
        &=
        \left(\mW_{\Orole}^{\ell,a,\eta}\right)_{a,\eta\in[H]}.
    \end{aligned}
\]
Every block is $n_H\times n_H$, with entry variance
\[
    \frac{(\sigma_{\role}^\ell)^2}{Hn_H}
    =\frac{(\sigma_{\role}^\ell/\sqrt{H})^2}{n_H},
    \qquad \role\in\set{\Qrole,\Krole,\Vrole,\Orole}.
\]
Its standard-deviation parameter in \cref{stp:nd-initialization} is therefore $\sigma_{\role}^\ell/\sqrt{H}$.
The $4H^2$ blocks in each attention layer consist of disjoint sets of entries of the original Gaussian matrices and are therefore independent.
Block multiplication gives the same outputs as the original multiplication for every choice of matrices and inputs.

We form the direct \MatMul outputs
\[
    \vq_i^{\ell,\eta,a}=\mW_{\Qrole}^{\ell,\eta,a}\vx_i^{\ell-1,a},
    \qquad
    \vk_i^{\ell,\eta,a}=\mW_{\Krole}^{\ell,\eta,a}\vx_i^{\ell-1,a},
    \qquad
    \vv_i^{\ell,\eta,a}=\mW_{\Vrole}^{\ell,\eta,a}\vx_i^{\ell-1,a}.
\]
The Q and K blocks belong to $\fW_{\Qrole}$ and $\fW_{\Krole}$, respectively, and the V and O blocks belong to $\fW\setminus(\fW_{\Qrole}\sqcup\fW_{\Krole})$.
The complete head projections are
\[
    \overline{\vq}_i^{\ell,\eta}=\sum_{a=1}^H\vq_i^{\ell,\eta,a},
    \qquad
    \overline{\vk}_i^{\ell,\eta}=\sum_{a=1}^H\vk_i^{\ell,\eta,a},
    \qquad
    \overline{\vv}_i^{\ell,\eta}=\sum_{a=1}^H\vv_i^{\ell,\eta,a}.
\]
We use a single overline on Q/K/V for the unscaled input-block sum within a head, and a double overline on V for the subsequent masked token mixture with that head's weights.
Both are $n_H$-dimensional \Xvar{}s; the direct projections are \Gvar{}s, so the individual block-pair scores use only direct Q/K \MatMul outputs.
With $\eta_1,\eta_2\in[H]$ indexing heads, we write the Q and K indices in that order in the superscript as (layer, head, embedding block):
\[
    \begin{aligned}
        p_{i,j}^{(u,\eta_1,a),(v,\eta_2,b)}
        &=n_H^{-1/2}(\vq_i^{u,\eta_1,a})^\transpose
        \vk_j^{v,\eta_2,b},\\
        p_{i,j}^{\ell,\eta}
        &=\sum_{a=1}^H\sum_{b=1}^H
        p_{i,j}^{(\ell,\eta,a),(\ell,\eta,b)}.
    \end{aligned}
\]

The first quantities are direct Q/K block-pair \Svar{}s; the attention logit is their numerical sum, retaining every $a,b$ term.
We collect these logits in $\mP^{\ell,\eta}=(p_{i,j}^{\ell,\eta})_{i,j\in[s]}$.
$\vp^\ell$ contains scores for every endpoint pair with $\max(u,v)=\ell$, including cross-head pairs $\eta_1\neq\eta_2$ and all token positions.
We retain all earlier endpoint coordinates, duplicates and scores unused by the mask in the complete history.

After computing $\vp^\ell$ in full, we form
\[
    \begin{aligned}
        \doubleoverline{v}_{i,\alpha}^{\ell,\eta}
        &=\sum_{j=1}^s
        \frac{\1_{\set{j\in I_i}}\exp\left(\sum_{a,b=1}^H p_{i,j}^{(\ell,\eta,a),(\ell,\eta,b)}\right)}
            {\sum_{l\in I_i}\exp\left(\sum_{a,b=1}^H p_{i,l}^{(\ell,\eta,a),(\ell,\eta,b)}\right)}
        \sum_{a=1}^H v_{j,\alpha}^{\ell,\eta,a},\\
        \vo_i^{\ell,a,\eta}
        &=\mW_{\Orole}^{\ell,a,\eta}\doubleoverline{\vv}_i^{\ell,\eta},\qquad
        \overline{o}_{i,\alpha}^{\ell,a}
        =\sum_{\eta=1}^H o_{i,\alpha}^{\ell,a,\eta},\\
        z_{i,\alpha}^{\ell,a}&=x_{i,\alpha}^{\ell-1,a}+\overline{o}_{i,\alpha}^{\ell,a}.
    \end{aligned}
\]

In block $a$, we write $\vo_i^{\ell,a,\eta}$ for the direct \Gvar{} output and $\overline{\vo}_i^{\ell,a}$ for the \Xvar{} obtained by summing over heads.
Both block outputs have $n_H$ coordinates; $\overline{\vo}_i^\ell$ concatenates the $H$ blocks.
The weighted sum, output sum and residual are \NonlinDot operations; the output projection is \MatMul.
The displayed logit sums and masked weights are expressions inside the weighted-sum constructor.
Endpoints read only their own completed lower histories, and each weight reads its own completed history $\vp^{\le\ell}$.
Each head reads all input blocks, each output block receives all heads, and each matrix is reused over all tokens at its layer.
The block sums and masked attention maps are pseudo-Lipschitz by closure under finite sums and composition (\cref{lem:masked-attention-pseudo-lipschitz,lem:pseudo-lipschitz-calculus}).

\paragraph{Limiting distribution.}
We characterize the joint limiting distribution of the complete score history and finitely many projection and residual coordinates at program width $n_H$, using the block moments above.
We fix the history arguments at $\vp,\vp'$, with each vector using its own completed-history restriction; we omit these arguments from the notation when unambiguous.
By \ZMatMul, the direct projections satisfy
\[
    \begin{aligned}
        \Cov(Z^{\vq_i^{\ell,\eta,a}}(\vp),Z^{\vq_j^{\ell,\eta,a}}(\vp'))
        &=\frac{(\sigma_{\Qrole}^\ell)^2}{H}\infG_{i,j}^{\ell-1;a,a}(\vp,\vp'),\\
        \Cov(Z^{\vk_i^{\ell,\eta,a}}(\vp),Z^{\vk_j^{\ell,\eta,a}}(\vp'))
        &=\frac{(\sigma_{\Krole}^\ell)^2}{H}\infG_{i,j}^{\ell-1;a,a}(\vp,\vp'),\\
        \Cov(Z^{\vv_i^{\ell,\eta,a}}(\vp),Z^{\vv_j^{\ell,\eta,a}}(\vp'))
        &=\frac{(\sigma_{\Vrole}^\ell)^2}{H}\infG_{i,j}^{\ell-1;a,a}(\vp,\vp').
    \end{aligned}
\]
Different matrices give independent centered Gaussian processes, independent of preceding coordinate rows.
For a history $\vp$ and one coordinate index, we can sample the direct projection coordinates as follows:
\[
    \begin{aligned}
        \left(Z^{\vq_i^{\ell,\eta,a}}(\vp)\right)_{i\in[s]}
        &=\frac{\sigma_{\Qrole}^\ell}{\sqrt{H}}
        \left(\infmG^{\ell-1;a,a}(\vp,\vp)\right)^{1/2}
        \vxi_q^{\eta,a},\\
        \left(Z^{\vk_i^{\ell,\eta,a}}(\vp)\right)_{i\in[s]}
        &=\frac{\sigma_{\Krole}^\ell}{\sqrt{H}}
        \left(\infmG^{\ell-1;a,a}(\vp,\vp)\right)^{1/2}
        \vxi_k^{\eta,a},\\
        \left(Z^{\vv_i^{\ell,\eta,a}}(\vp)\right)_{i\in[s]}
        &=\frac{\sigma_{\Vrole}^\ell}{\sqrt{H}}
        \left(\infmG^{\ell-1;a,a}(\vp,\vp)\right)^{1/2}
        \vxi_v^{\eta,a}.
    \end{aligned}
\]
Here $\vxi_q^{\eta,a},\vxi_k^{\eta,a},\vxi_v^{\eta,a}\sim\fN(\vzero,\mI_s)$ are independent standard Gaussian vectors for different matrices.
Summing over the input blocks $a$ gives $(Z^{\overline{\vq}_i^{\ell,\eta}})_{i\in[s]}$, $(Z^{\overline{\vk}_i^{\ell,\eta}})_{i\in[s]}$ and $(Z^{\overline{\vv}_i^{\ell,\eta}})_{i\in[s]}$, with covariances $(\sigma_{\Qrole}^\ell)^2\overline{\infmG}^{\ell-1}$, $(\sigma_{\Krole}^\ell)^2\overline{\infmG}^{\ell-1}$ and $(\sigma_{\Vrole}^\ell)^2\overline{\infmG}^{\ell-1}$, respectively.
The query, key and value coordinate functions are mutually independent across heads and Q/K/V projections.

Conditional on the complete preceding history, \ZScore and the sum of independent direct block-pair scores give the following distribution of the limiting head scores:
\[
    \vectorize(\infmP^{\ell,\eta})\mid\infvp^{<\ell}
    \sim\fN\left(\vzero,(\sigma_{\Qrole}^\ell\sigma_{\Krole}^\ell)^2
    (\overline{\infmG}^{\ell-1}\otimes\overline{\infmG}^{\ell-1})\right).
\]
Here $\infmP^{\ell,\eta}=(\infp_{i,j}^{\ell,\eta})_{i,j\in[s]}$ uses $\infp_{i,j}^{\ell,\eta}=\sum_{a,b=1}^H\infp_{i,j}^{(\ell,\eta,a),(\ell,\eta,b)}(\infvp^{<\ell})$, evaluated as in \cref{def:ndp-limiting-laws}.
The score matrices are conditionally independent across heads.
Substituting the block covariances above into \ZScore in \cref{def:ndp-limiting-laws} gives the covariance of the full score process, including pairs from different layers.
Every auxiliary coordinate and exact duplicate remains in the complete history, and each endpoint retains its own preceding-history restriction.

We write $p_{i,j}^{\ell,\eta}=\sum_{a,b=1}^H p_{i,j}^{(\ell,\eta,a),(\ell,\eta,b)}$ for the attention logit in a deterministic history argument $\vp$, where the summands are its corresponding Q/K block-pair score components, and set $\infmA^{\ell,\eta}(\vp)=(\infA_{i,j}^{\ell,\eta}(\vp))_{i,j\in[s]}$, using the completed-history restriction of each attention weight.
The weights use the masked attention formula above, and the summed values satisfy
\[
    Z^{\overline{\vv}_j^{\ell,\eta}}=\sum_{a=1}^H Z^{\vv_j^{\ell,\eta,a}},\qquad
    Z^{\doubleoverline{\vv}_i^{\ell,\eta}}(\vp)
    =\sum_j\infA_{i,j}^{\ell,\eta}(\vp)Z^{\overline{\vv}_j^{\ell,\eta}}(\vp).
\]

The covariance is
\[
    \infmSigma^{\ell,\eta}_{\doubleoverline{v}}(\vp,\vp')=(\sigma_{\Vrole}^\ell)^2
    \infmA^{\ell,\eta}(\vp)\overline{\infmG}^{\ell-1}(\vp,\vp')
    (\infmA^{\ell,\eta}(\vp'))^\transpose.
\]
For each deterministic $\vp$, $(Z^{\doubleoverline{\vv}_i^{\ell,\eta}})_{i\in[s]}$ are centered Gaussian and independent across heads.
Each $(Z^{\vo_i^{\ell,a,\eta}})_{i\in[s]}$ is centered Gaussian with covariance $(\sigma_{\Orole}^\ell)^2\infmSigma^{\ell,\eta}_{\doubleoverline{v}}/H$, independently across $(a,\eta)$ and of preceding coordinate rows.
For a history $\vp$ and one coordinate index, we sample the output projection coordinates by
\[
    \left(Z^{\vo_i^{\ell,a,\eta}}(\vp)\right)_{i\in[s]}
    =\frac{\sigma_{\Orole}^\ell}{\sqrt{H}}
    \left(\infmSigma^{\ell,\eta}_{\doubleoverline{v}}(\vp,\vp)\right)^{1/2}
    \vxi_o^{a,\eta},
    \qquad
    \vxi_o^{a,\eta}\sim\fN(\vzero,\mI_s).
\]
These vectors are independent across $(a,\eta)$, of the prescribed initial row and previously sampled standard Gaussian vectors and of the score process.
Consequently,
\[
    \begin{aligned}
        \infmSigma^\ell_{\Orole}(\vp,\vp')
        &\coloneqq\frac{(\sigma_{\Orole}^\ell)^2}{H}\sum_{\eta=1}^H\infmSigma^{\ell,\eta}_{\doubleoverline{v}}(\vp,\vp'),\\
        \Cov(Z^{\overline{\vo}_i^{\ell,a}}(\vp),Z^{\overline{\vo}_j^{\ell,b}}(\vp'))
        &=\delta_{a,b}\left(\infmSigma^\ell_{\Orole}(\vp,\vp')\right)_{i,j},\\
        \infmGamma^{\ell;a,b}(\vp,\vp')
        &=\infmG^{\ell-1;a,b}(\vp,\vp')+\delta_{a,b}\infmSigma^\ell_{\Orole}(\vp,\vp'),
    \end{aligned}
\]
where $Z^{\overline{\vo}_i^{\ell,a}}=\sum_{\eta=1}^H Z^{\vo_i^{\ell,a,\eta}}$ and $Z^{\vz_i^{\ell,a}}=Z^{\vx_i^{\ell-1,a}}+Z^{\overline{\vo}_i^{\ell,a}}$.
Since the attention and FFN output projections are centered, we retain the Setup mean $\mu_i^a$ in block $a$.
Conditional on $\infvp^{\le\ell}$, the residual covariance is
\[
    \begin{aligned}
        \Cov\left(Z^{\vz_i^{\ell,a}},Z^{\vz_j^{\ell,b}}\given\infvp^{\le\ell}\right)
        &=\infGamma_{i,j}^{\ell;a,b}-\mu_i^a\mu_j^b.
    \end{aligned}
\]
We substitute the completed history chronologically, setting $\infmA^{\ell,\eta}=\infmA^{\ell,\eta}(\infvp^{\le\ell})$, to obtain the conditional distributions of the projection and residual coordinates given that history; input vectors retain their preceding-history restrictions.

For requested internal block projections, we jointly sample the limiting \MatMul output coordinates for each matrix with the block covariances above and form the program's sums and residuals.
For finitely many histories, we factor the full covariance of the requested limiting coordinates, including the cross-history blocks; the displayed single-history factors give its marginals.
Conditional on the completed score history, the residual coordinates are jointly Gaussian with the prescribed block means; averaging over the history gives their Gaussian-mixture law.

These block computations satisfy \cref{thm:nd-master}; their joint limits include the complete score history and any finite family of internal projection or residual coordinates.

\paragraph{Sampling recipe.}
We combine the square-block contributions into a sampling recipe for the limiting head scores and residuals at the original embedding coordinates.
Choose an $s\times s$ factor $\infmR^{\ell-1}$ measurable in $\infvp^{<\ell}$ such that
\[
    \infmR^{\ell-1}(\infmR^{\ell-1})^\transpose
    =\overline{\infmG}^{\ell-1}.
\]
Conditional on the complete preceding history, we sample the limiting head-score matrices as
\[
    \infmP^{\ell,\eta}
    =\sigma_{\Qrole}^\ell\sigma_{\Krole}^\ell
    \infmR^{\ell-1}\mXi^{\ell,\eta}
    (\infmR^{\ell-1})^\transpose,
    \qquad \eta\in[H],
\]
where the $\mXi^{\ell,\eta}$ have independent standard Gaussian entries, independently across heads and of preceding score draws, the prescribed initial row and previously sampled standard Gaussian vectors.
These are the physical-score marginals of the common score process; if we sample the complete history, we obtain the same $\infmP^{\ell,\eta}$ by summing the direct Q/K block-pair scores above.
Their masked weights $\infmA^{\ell,\eta}$ are shared by all coordinate indices.

For fixed $a$ and $\alpha$, the original embedding coordinate is $\gamma=(a-1)n_H+\alpha$; we read component $a$ of the program-row copy at $\alpha$ and suppress the block index $a$ in the original-coordinate notation $Z^{\vx_i^{\ell-1}},Z^{\overline{\vo}_i^\ell},Z^{\vz_i^\ell}$.
Combining the value and output projections gives the equivalent draw
\[
    \begin{aligned}
        \left(Z^{\overline{\vo}_i^\ell}\right)_{i\in[s]}
        &=\frac{\sigma_{\Orole}^\ell\sigma_{\Vrole}^\ell}{\sqrt{H}}
        \sum_{\eta=1}^H\infmA^{\ell,\eta}\infmR^{\ell-1}\vxi_o^\eta,\\
        Z^{\vz_i^\ell}&=Z^{\vx_i^{\ell-1}}+Z^{\overline{\vo}_i^\ell}.
    \end{aligned}
\]
We draw $\vxi_o^\eta\sim\fN(\vzero,\mI_s)$ independently across heads, layers and embedding coordinates, independently of the score draws, the initial row and preceding Gaussian draws.
The output covariance is exactly $\infmSigma^\ell_{\Orole}$ above, and the original-coordinate residual Gram satisfies
\[
    \overline{\infmGamma}^\ell
    =\overline{\infmG}^{\ell-1}+\infmSigma^\ell_{\Orole}.
\]
We retain the sampled input coordinate in the residual and use the conditional moments for subsequent Gaussian draws, continuing through the FFN as in \cref{sec:transformer-limits,app:rectangular-ffn-block}.

Under the homogeneous independent-block initialization, the limiting vector coordinates in distinct embedding blocks are conditionally independent and identically distributed, so we may suppress the block label in the original-coordinate sampling recipe.
The numerical widths determine the coordinate correspondence, while $H$, variance factors and masks remain in the sampled distributions.

\begin{figure*}[!htbp]
    \centering
    \includegraphics[width=\linewidth]{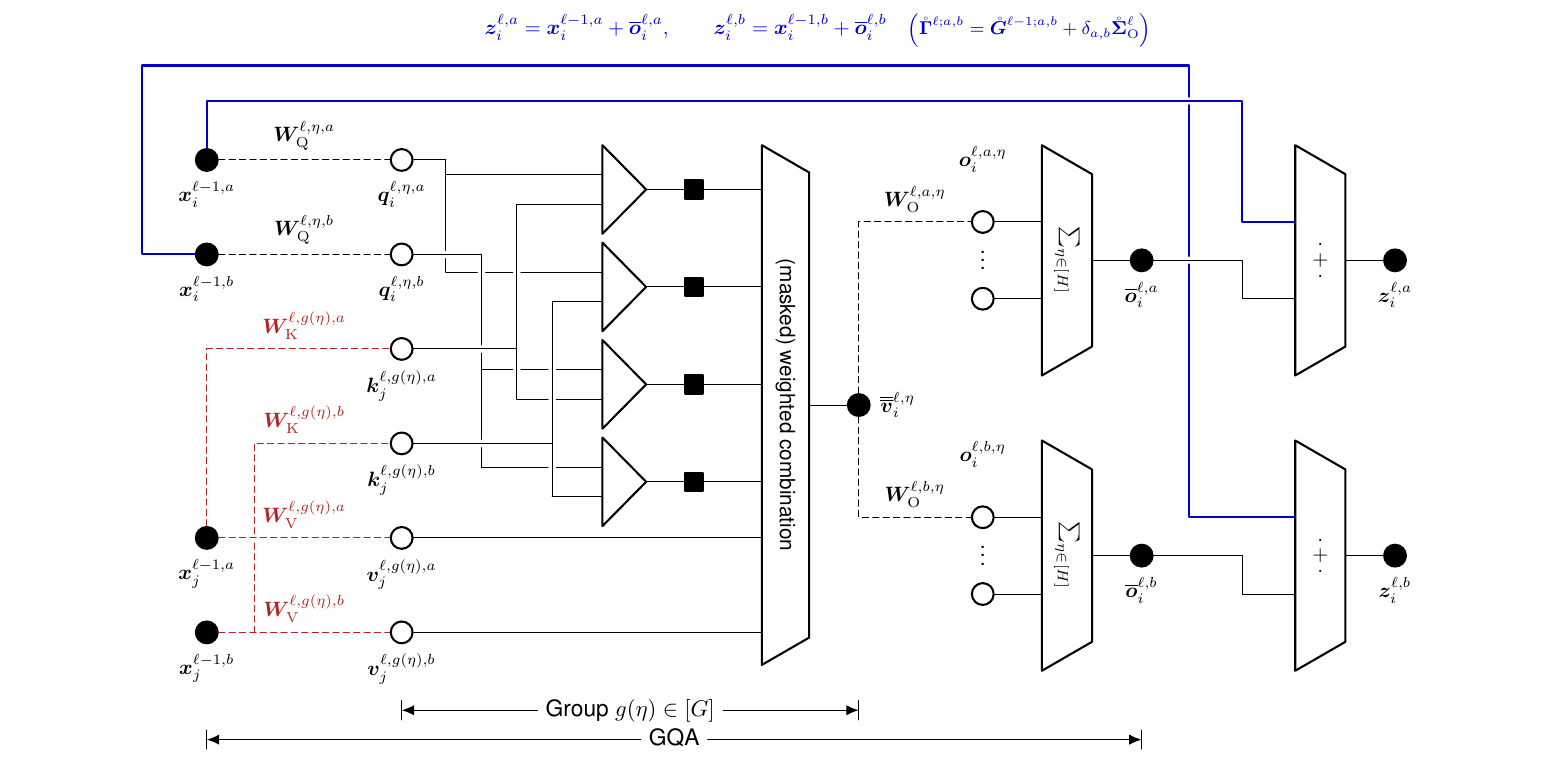}
    \caption{
        \textbf{Grouped-query attention with shared K/V projections.}
        Head $\eta$ reads the key/value group $g(\eta)$.
        The \textcolor{\colorShared}{red} edges and matrix labels mark K/V maps shared within a group; Q and O maps retain their head indices.
        Other notation and \textcolor{\colorResNet}{blue} residual streams follow \cref{fig:mha-block-computation}.
    }
    \label{fig:gqa-block-computation}
\end{figure*}

\paragraph{Extension to grouped-query attention.}
In grouped-query attention (GQA) \citep{ainslie2023gqa}, query head $\eta$ uses the key and value projections of group $g(\eta)$ (\cref{fig:gqa-block-computation}).
Here $g:[H]\to[G]$ is any surjection, so the groups need not have equal sizes and the head width remains $n_H=n/H$.
We recover MHA for $g(\eta)=\eta$ and multi-query attention (MQA) \citep{shazeer2019fast} for $g(\eta)=1$.
We draw one pair $\mW_{\Krole}^{\ell,\eta'},\mW_{\Vrole}^{\ell,\eta'}\in\RR^{n_H\times n}$ per group $\eta'\in[G]$ with the same initialization as in MHA, keeping the query and output projections unchanged.
Writing $\overline{\vk}_i^{\ell,\eta'}=\mW_{\Krole}^{\ell,\eta'}\vx_i^{\ell-1}$ and $\overline{\vv}_i^{\ell,\eta'}=\mW_{\Vrole}^{\ell,\eta'}\vx_i^{\ell-1}$, we obtain
\[
    p_{i,j}^{\ell,\eta}
    =\frac{(\overline{\vq}_i^{\ell,\eta})^\transpose\overline{\vk}_j^{\ell,g(\eta)}}{\sqrt{n_H}},
    \qquad
    \doubleoverline{\vv}_i^{\ell,\eta}
    =\sum_{j=1}^s A_{i,j}^{\ell,\eta}\overline{\vv}_j^{\ell,g(\eta)}.
\]
The masks, head-indexed weights, output projection and residual are those of MHA.
In the square-block encoding, $\overline{\vk}_i^{\ell,\eta'}=\sum_{a=1}^H\vk_i^{\ell,\eta',a}$ and $\overline{\vv}_i^{\ell,\eta'}=\sum_{a=1}^H\vv_i^{\ell,\eta',a}$, where $\vk_i^{\ell,\eta',a}=\mW_{\Krole}^{\ell,\eta',a}\vx_i^{\ell-1,a}$ and $\vv_i^{\ell,\eta',a}=\mW_{\Vrole}^{\ell,\eta',a}\vx_i^{\ell-1,a}$.
We apply the MHA block representation with K/V matrices indexed by groups and the same fan-in variances.
Heads in the same group use the same K/V coordinates; their Q and O matrices remain distinct.
Thus \cref{thm:nd-master} also applies to GQA.

\subsubsection{FFN block}\label{app:rectangular-ffn-block}

\begin{figure*}[!htbp]
    \centering
    \includegraphics[width=\linewidth]{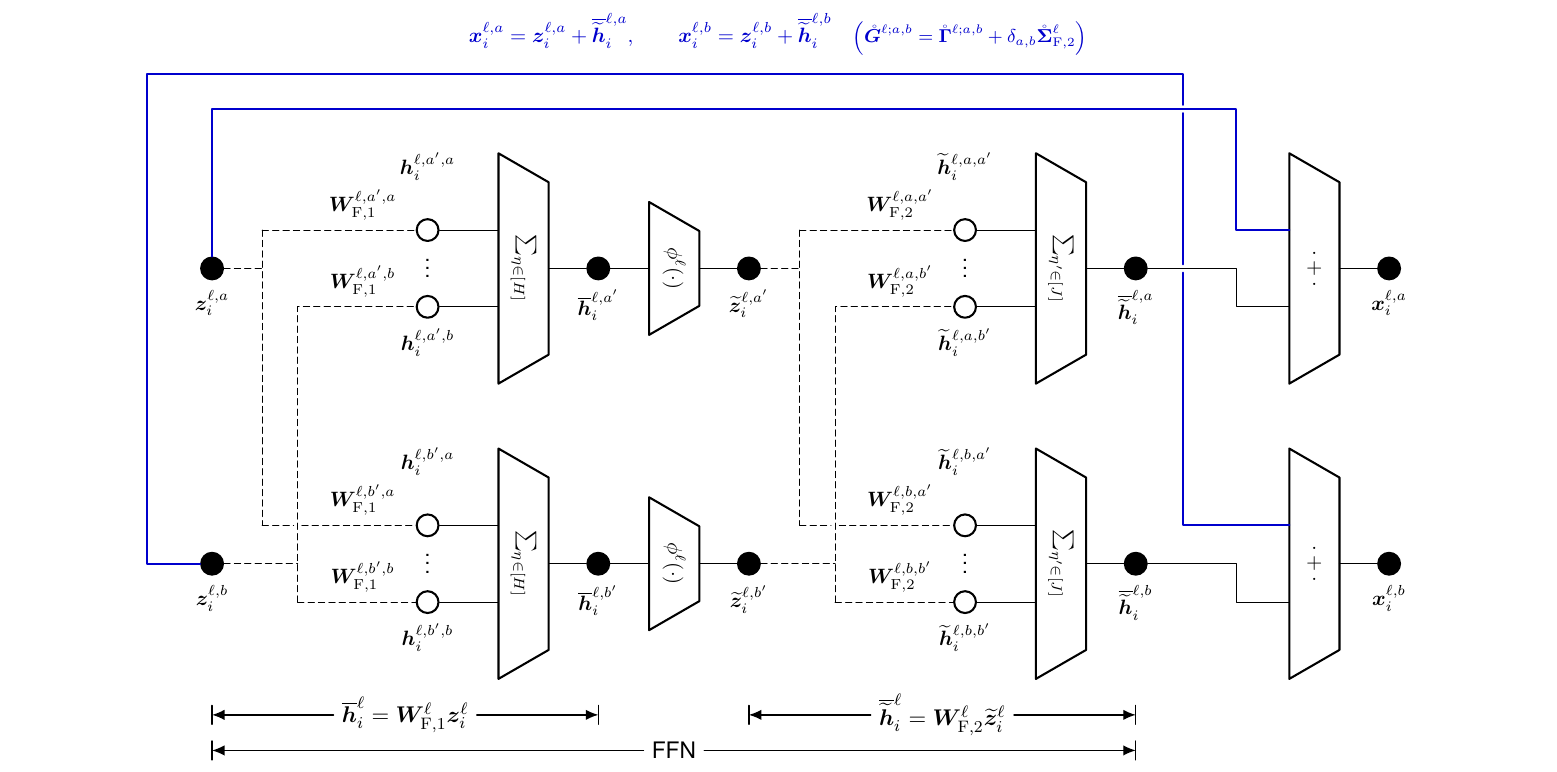}
    \caption{
        \textbf{Square-block computation of the rectangular FFN.}
        Unprimed and primed block indices range over $[H]$ and $[J]$, respectively.
        We sum the first projections before applying $\phi^\ell$ and the second before adding the unnormalized residual.
        The lower brackets identify the original rectangular matrix multiplications.
        Residual streams and updates are \textcolor{\colorResNet}{blue}.
    }
    \label{fig:rectangular-ffn-block-computation}
\end{figure*}

\paragraph{Program representation.}
We illustrate the two projections and their block sums in \cref{fig:rectangular-ffn-block-computation}.
We split the input, hidden and output vectors into $H$, $J$ and $H$ blocks of width $n_H$, respectively:
\[
    \vz_i^{\ell}
    =\left((\vz_i^{\ell,a})^\transpose\right)_{a\in[H]}^\transpose,
    \qquad
    \overline{\vh}_i^{\ell}
    =\left((\overline{\vh}_i^{\ell,a'})^\transpose\right)_{a'\in[J]}^\transpose,
    \qquad
    \vx_i^{\ell}
    =\left((\vx_i^{\ell,a})^\transpose\right)_{a\in[H]}^\transpose.
\]
We use $a,b\in[H]$ for embedding blocks and $a',b'\in[J]$ for hidden blocks, with summation indices $\eta\in[H]$ and $\eta'\in[J]$, respectively.
We partition the complete rectangular maps as
\[
    \mW_{\Frole,1}^{\ell}
    =\left(\mW_{\Frole,1}^{\ell,a',a}\right)_{a'\in[J],\,a\in[H]},
    \qquad
    \mW_{\Frole,2}^{\ell}
    =\left(\mW_{\Frole,2}^{\ell,a,a'}\right)_{a\in[H],\,a'\in[J]},
\]
where every block is $n_H\times n_H$.
We retain all $HJ$ blocks in each map, recovering the original rectangular computation exactly at every finite width.
The block entries satisfy
\[
    \left(\mW_{\Frole,1}^{\ell,a',a}\right)_{\alpha,\beta}
    \sim\fN\!\left(0,\frac{(\sigma_{\Frole,1}^{\ell})^2}{Hn_H}\right),
    \qquad
    \left(\mW_{\Frole,2}^{\ell,a,a'}\right)_{\alpha,\beta}
    \sim\fN\!\left(0,\frac{(\sigma_{\Frole,2}^{\ell})^2}{Jn_H}\right).
\]
At program width $n_H$, we use standard-deviation parameters $\sigma_{\Frole,1}^{\ell}/\sqrt{H}$ and $\sigma_{\Frole,2}^{\ell}/\sqrt{J}$ in \cref{stp:nd-initialization}, matching the original fan-ins $n=Hn_H$ and $m=Jn_H$.
All FFN block matrices lie in $\fW\setminus(\fW_{\Qrole}\sqcup\fW_{\Krole})$, and we use the same blocks for all tokens.
We form
\[
    \begin{aligned}
        \vh_i^{\ell,a',a}
        &=\mW_{\Frole,1}^{\ell,a',a}\vz_i^{\ell,a},
        &\overline{\vh}_i^{\ell,a'}
        &=\sum_{\eta\in[H]}\vh_i^{\ell,a',\eta},\\
        \widetilde{\vz}_i^{\ell,a'}
        &=\phi^{\ell}(\overline{\vh}_i^{\ell,a'}),
        &\widetilde{\vh}_i^{\ell,a,a'}
        &=\mW_{\Frole,2}^{\ell,a,a'}\widetilde{\vz}_i^{\ell,a'},\\
        \overline{\widetilde{\vh}}_i^{\ell,a}
        &=\sum_{\eta'\in[J]}\widetilde{\vh}_i^{\ell,a,\eta'},
        &\vx_i^{\ell,a}
        &=\vz_i^{\ell,a}+\overline{\widetilde{\vh}}_i^{\ell,a}.
    \end{aligned}
\]
We use $\vh_i^{\ell,a',a}$ and $\widetilde{\vh}_i^{\ell,a,a'}$ for the direct \Gvar{} outputs of \MatMul and overlines for their \Xvar{} sums; all block vectors have $n_H$ coordinates.
The sums, activation and residual addition are \NonlinDot operations.
This block makes no \DotScore call; its inputs read the completed attention history, and its vector outputs pass the same history to the next attention layer.

\paragraph{Limiting distribution.}
For the FFN coordinates, we first fix the history arguments at $\vp,\vp'$, with the history restrictions from the common Setup.
$(Z^{\vh_i^{\ell,a',a}})_{i\in[s]}$ are centered jointly Gaussian and independent across distinct first-projection blocks, with covariance $(\sigma_{\Frole,1}^{\ell})^2\infmGamma^{\ell;a,a}/H$.
Summing over $\eta\in[H]$ therefore gives
\[
    \Cov\left(Z^{\overline{\vh}_i^{\ell,a'}}(\vp),
    Z^{\overline{\vh}_j^{\ell,b'}}(\vp')\right)
    =\delta_{a',b'}\frac{(\sigma_{\Frole,1}^{\ell})^2}{H}
    \sum_{\eta\in[H]}\infGamma_{i,j}^{\ell;\eta,\eta}(\vp,\vp')
    =\delta_{a',b'}(\sigma_{\Frole,1}^{\ell})^2
    \overline{\infGamma}_{i,j}^{\ell}(\vp,\vp').
\]
The summed first-projection coordinates are jointly Gaussian with zero mean and the same distribution across hidden blocks; they are independent across $a'$ and of preceding coordinate rows.
We apply $\phi^\ell$ to this summed first projection, obtaining generally non-Gaussian activation coordinates.
We define the second-projection covariance by its activation-product expectation:
\[
    \left(\infmSigma_{\Frole,2}^{\ell}(\vp,\vp')\right)_{i,j}
    \coloneqq(\sigma_{\Frole,2}^{\ell})^2
    \EE\left[\phi^\ell\!\left(Z^{\overline{\vh}_i^{\ell,a'}}(\vp)\right)
    \phi^\ell\!\left(Z^{\overline{\vh}_j^{\ell,a'}}(\vp')\right)\right].
\]
The expectation is the same for every $a'$ since the first projections have the same joint law at $\vp,\vp'$ in every hidden block.
We take the expectation of the product without centering the activations, which need not have zero mean.
By \ZMatMul, the second projections are centered Gaussian with covariance $\infmSigma_{\Frole,2}^\ell/J$, independent across $(a,a')$ and of the preceding rows at these arguments.
Summing over the $J$ hidden blocks gives
\[
    \Cov\left(Z^{\overline{\widetilde{\vh}}_i^{\ell,a}}(\vp),
    Z^{\overline{\widetilde{\vh}}_j^{\ell,b}}(\vp')\right)
    =\delta_{a,b}\sum_{\eta'\in[J]}
    \frac{\left(\infmSigma_{\Frole,2}^{\ell}(\vp,\vp')\right)_{i,j}}{J}
    =\delta_{a,b}\left(\infmSigma_{\Frole,2}^{\ell}(\vp,\vp')\right)_{i,j}.
\]
Thus the sum over $J$ hidden blocks cancels the factor $1/J$.
The residual addition gives
\[
    \begin{aligned}
        \infmG^{\ell;a,b}(\vp,\vp')
        &=\infmGamma^{\ell;a,b}(\vp,\vp')
        +\delta_{a,b}\infmSigma_{\Frole,2}^{\ell}(\vp,\vp'),\\
        \overline{\infmG}^{\ell}(\vp,\vp')
        &=\overline{\infmGamma}^{\ell}(\vp,\vp')
        +\infmSigma_{\Frole,2}^{\ell}(\vp,\vp').
    \end{aligned}
\]
The first projection uses only the diagonal-block average, but the residual connection preserves the incoming cross moments between different blocks.

Both centered output projections preserve the block means $\vmu^a$ defined in the common Setup.
We evaluate these moments chronologically at the completed attention history $\infvp^{\le\ell}$; each earlier vector retains its own preceding-history restriction.
Conditional on this history, the vector coordinates across all embedding blocks are jointly Gaussian, with block covariance
\[
    \Cov\left((Z^{\vx_i^{\ell,a}})_{i\in[s]},
    (Z^{\vx_i^{\ell,b}})_{i\in[s]}
    \given\infvp^{\le\ell}\right)
    =\infmG^{\ell;a,b}-\vmu^a(\vmu^b)^\transpose.
\]
For the limiting coordinates of the terminal vectors $\vx_i^{L,a}$ in block $a$, we obtain
\[
    (Z^{\vx_i^{L,a}})_{i\in[s]}\mid\infvp^{\le L}
    \sim\fN\!\left(\vmu^a,
    \infmG^{L;a,a}-\vmu^a(\vmu^a)^\transpose\right).
\]
Under identical independent-block initialization, the vector coordinates in distinct embedding blocks are conditionally independent and identically distributed given the shared score history, with common diagonal uncentered second moment $\overline{\infmG}^{\ell}$.
We may then suppress $a$ in these coordinate distributions.
Averaging this conditional Gaussian distribution over the score history gives a Gaussian mixture.

\paragraph{Sampling recipe.}
We combine the block contributions to sample the FFN projections in the original hidden and embedding coordinates, retaining the sampled attention residual in the layer update.
At the completed history, the FFN output covariance is
\[
    \left(\infmSigma_{\Frole,2}^{\ell}\right)_{i,j}
    =
    (\sigma_{\Frole,2}^{\ell})^2
    \EE\left[
        \phi^\ell\left(Z^{\overline{\vh}_i^{\ell,a'}}\right)
        \phi^\ell\left(Z^{\overline{\vh}_j^{\ell,a'}}\right)
        \given\infvp^{\le\ell}
    \right].
\]
We evaluate this population moment by quadrature or Monte Carlo for the second projection.
At hidden coordinate $(a'-1)n_H+\alpha$, we sample the preactivation and apply $\phi^\ell$ as follows:
\[
    \begin{aligned}
        \left(Z^{\overline{\vh}_i^{\ell,a'}}\right)_{i\in[s]}
        &=\sigma_{\Frole,1}^{\ell}
        \left(\overline{\infmGamma}^{\ell}\right)^{1/2}\vxi_h^{a'},\\
        Z^{\widetilde{\vz}_i^{\ell,a'}}
        &=\phi^\ell\!\left(Z^{\overline{\vh}_i^{\ell,a'}}\right).
    \end{aligned}
\]
For the original embedding coordinate $\gamma=(a-1)n_H+\alpha$, with $a$ and $\alpha$ fixed, we retain its block label $a$ and its already sampled residual row.
The FFN output and complete layer update are
\[
    \begin{aligned}
        \left(Z^{\overline{\widetilde{\vh}}_i^{\ell,a}}\right)_{i\in[s]}
        &=\left(\infmSigma_{\Frole,2}^{\ell}\right)^{1/2}\vxi_{\widetilde{h}}^a,\\
        Z^{\vx_i^{\ell,a}}
        &=Z^{\vz_i^{\ell,a}}+Z^{\overline{\widetilde{\vh}}_i^{\ell,a}}
        =Z^{\vx_i^{\ell-1,a}}+Z^{\overline{\vo}_i^{\ell,a}}+Z^{\overline{\widetilde{\vh}}_i^{\ell,a}}.
    \end{aligned}
\]
We draw $\vxi_h^{a'},\vxi_{\widetilde{h}}^a\sim\fN(\vzero,\mI_s)$ independently for each block, layer and coordinate $\alpha$, independently of the initial row, score process and previous draws.
To sample individual block outputs at several histories, we use their joint covariance across histories before forming the sums.
For tied layers or loops, we reuse the same block matrices and apply Gaussian conditioning as in \cref{app:looped-transformer-limits} to both the scores and the \MatMul coordinates.

The attention and FFN blocks form a finite \NetsorDot Program satisfying the pseudo-Lipschitz assumptions.
As $n_H\to\infty$, \cref{thm:nd-master} gives joint convergence in distribution of the complete scores, any finite family of coordinate slices across computation stages, and empirical moments of pseudo-Lipschitz tests, with empirical limits given by \cref{eqn:nd-master-empirical-moment-limit}.
The numerical widths enter only the original-coordinate correspondence, while the limiting distributions depend on $H$, the variance factors, masks and matrix sharing.

\section{\NetsorDotPlus: Adding Scalars to \NetsorDot}\label{app:ndp-program}
Following \NetsorPlus and its extensions \citep{yang2019tensor1,yang2020tensor2,yang2020tensor3}, we add initial scalars and \MomentDot to \NetsorDot.
\MomentDot averages a function of the vector coordinates and scalar inputs over $\alpha\in[n]$.
We can use the resulting scalar in subsequent operations, as in LayerNorm, or as a readout.
As in \cref{sec:nd-program}, write $\vp^1,\dots,\vp^\Lambda$ for the score vectors, where $\Lambda\ge0$.
At stage $\lambda$, vector operations and \MomentDot use the completed history $\vp^{<\lambda}$.
For $\lambda\in[\Lambda]$, the stage ends with the computation of $\vp^\lambda$.

\begin{definition}[\NetsorDotPlus program]\label{def:ndp-program}
    A \NetsorDotPlus Program starts with finite sets $\fC$ of random scalars, $\fV$ of random vectors in $\RR^n$ and $\fW$ of random matrices in $\RR^{n\times n}$, with $\fV\neq\varnothing$.
    It generates a finite sequence of vectors and scalars by the following rules:
    \begin{description}
        \item[\MatMul] Given $\mW\in\fW$ and a previous vector $\vx$, we can generate a new vector $\mW\vx\in\RR^n$.

        \item[\phantomsection\label{itm:ndp-program-nonlin-dot-plus}\NonlinDotPlus] Given $\phi:\RR^k\times\RR^l\to\RR$, previous vectors $\vx^{(1)},\dots,\vx^{(k)}\in\RR^n$, and scalar arguments $(\vvartheta,\vtheta_j^{<},\vp^{\le\lambda_j})\in\RR^l$, we can generate a new vector
        \[
            \phi\left(
                \vx^{(1)},\dots,\vx^{(k)};
                \textcolor{\colorEmph}{\vvartheta,\vtheta_j^{<},\vp^{\le\lambda_j}}
            \right)\in\RR^n,
        \]
        where $\phi(-;\vvartheta,\vtheta_j^{<},\vp^{\le\lambda_j})$ applies coordinatewise to each $\alpha$-slice $(x_\alpha^{(1)},\dots,x_\alpha^{(k)})$, $\alpha\in[n]$.

        \item[\DotScore] Given $\vg_{\Qrole}$ and $\vg_{\Krole}$ created by \MatMul using matrices from two disjoint subsets $\fW_{\Qrole},\fW_{\Krole}\subseteq\fW$, respectively, we can generate a new scalar
        \[
            n^{-1/2}(\vg_{\Qrole})^\transpose\vg_{\Krole}\in\RR.
        \]
        We define the entries of $\vp^\lambda$ to be the scores for all pairs of available outputs $(\vg_{\Qrole},\vg_{\Krole})$ such that at least one of the two vectors was computed after the $(\lambda-1)$-th score computation.
        We retain all entries, including those not read later and equal values at distinct program positions.

        \item[\phantomsection\label{itm:ndp-program-moment-dot}\MomentDot] Given the same inputs as in \NonlinDotPlus, we can also generate a new scalar
        \[
            \frac{1}{n}\sum_{\alpha=1}^{n}
            \phi\left(
                x_\alpha^{(1)},\dots,x_\alpha^{(k)};
                \textcolor{\colorEmph}{\vvartheta,\vtheta_j^{<},\vp^{\le\lambda_j}}
            \right)\in\RR.
        \]
    \end{description}
    Write $\vvartheta$ for the initial scalars in program order and $\theta^{(j)}$ for the output of \MomentDot at position $j$.
    For \NonlinDotPlus or \MomentDot at $j$, let $\vtheta_j^{<}$ list the earlier \MomentDot outputs used as scalar inputs.
    The program specifies the inputs of each operation and their order.
    Let $\lambda_j$ be the largest index of a score vector on which the variable at $j$ depends, directly or through earlier computations, or $0$ if there is none.
    Thus a vector or \MomentDot output computed at stage $\lambda$ uses only $\vp^{\le\lambda_j}$, where $\lambda_j<\lambda$.
\end{definition}

Initial vectors and \MatMul outputs are \Gvar{}s, \NonlinDotPlus outputs are \Xvar{}s, and \DotScore outputs are \Svar{}s.
We use $[d]=\set{1,\dots,d}$ and column vectors.
The program operations, functions, argument dimensions and pattern of matrix reuse do not depend on $n$.
Every occurrence of $\mW\in\fW$ uses the same matrix.

We typically sample the initial scalars, matrices and vectors of the program as follows.

\begin{setup}[\NetsorDotPlus]\label{stp:ndp-initialization}
    \quad
    \begin{enumerate}[label=(\roman*)]
        \item For each $\vartheta\in\fC$, assume $\vartheta(n)\asto\infvartheta$ for some deterministic $\infvartheta\in\RR$.
        Equivalently, $\vvartheta(n)\asto\infvvartheta$.
        The initial scalars may depend on the initial vectors and matrices.

        \item For each $\mW\in\fW$, we sample i.i.d.\ entries $(\mW)_{\alpha,\beta}\sim\fN(0,\sigma_W^2/n)$ for some $\sigma_W>0$, independently across matrices.

        \item For a multivariate Gaussian vector $Z^{\fV}\coloneqq(Z^{\vh}:\vh\in\fV)$, we sample $(h_\alpha:\vh\in\fV)$ as i.i.d.\ copies of $Z^{\fV}$ across $\alpha\in[n]$, independently of the matrices.
        The mean may be nonzero and the covariance matrix may be singular.
        The law of $Z^{\fV}$ and the parameters $\sigma_W$ do not depend on $n$.
    \end{enumerate}
\end{setup}

\subsection{Variables in the infinite-width limit}\label{app:ndp-limiting-variables}

To extend \cref{def:nd-limiting-laws} to \MomentDot, we first recall the pseudo-Lipschitz condition.
We use the Euclidean vector norm $\norm{\cdot}=\norm{\cdot}_2$ and write $\norm{\cdot}_{\mathrm{op}}$ for its induced operator norm on matrices.

\begin{definition}[Pseudo-Lipschitz functions \citep{bayati2011dynamics}]\label{def:pseudo-lipschitz}
    We call $f:\RR^k\to\RR$ pseudo-Lipschitz of order $d\ge2$ if, for some $C<\infty$ and all $\vu,\vv\in\RR^k$,
    \[
        |f(\vu)-f(\vv)|
        \le C\norm*{\vu-\vv}
        \left(1+\norm*{\vu}^{d-1}+\norm*{\vv}^{d-1}\right).
    \]
    A finite-dimensional vector-valued map is pseudo-Lipschitz when its coordinates satisfy a common finite-order bound.
    For maps with row, scalar and completed-history arguments, this definition applies to all inputs together.
    All pseudo-Lipschitz orders and constants in the Master Theorems do not depend on $n$.
\end{definition}

We follow the order convention of \citet{sakai2025infinite}.
Polynomial growth and closure under composition are discussed in \citet[Appendix~E.1]{yang2020tensor3}.
Pseudo-Lipschitz regularity in inputs and parameters also appears in \citet[Example~C.2, footnote~11]{yang2019tensor1}.

In \cref{def:nd-limiting-laws}, we describe the limiting coordinates conditional on the preceding scores.
To compare two histories, as in \cref{app:looped-transformer-limits}, we use the same initial vectors and matrices and vary the scores supplied to subsequent operations.
We regard the limiting coordinates $Z^{\vh}(\vtau)$, scores $\infp(\vtau)$ and \MomentDot outputs $\inftheta^{(j)}(\vtau)$ as functions of the initial scalars and score history $\vtau=(\vvartheta,\vp)$.
We write $\vtau'=(\vvartheta',\vp')$ for a second choice of arguments and omit $\vvartheta$ when $\fC=\varnothing$.

For example, suppose $\vu\in\fV$ with $Z^{\vu}\sim\fN(0,1)$ and the first score vector consists of a single score $p$.
After computing $p$, let $h_\alpha=p u_\alpha$ and $\theta=n^{-1}\sum_{\alpha=1}^n h_\alpha^2$.
For two inputs $p,p'$, we use the same $Z^{\vu}$, so
\[
    Z^{\vh}(p)=p Z^{\vu},
    \qquad
    \EE[Z^{\vh}(p)Z^{\vh}(p')]=pp',
    \qquad
    \inftheta(p)=\EE[(Z^{\vh}(p))^2]=p^2.
\]
At the limiting score $\infp$, we obtain $Z^{\vh}(\infp)=\infp Z^{\vu}$ and $\inftheta(\infp)=\infp^2$.
Since $Z^{\vu}$ is independent of $\infp$, we recover $Z^{\vh}\given\infp\sim\fN(0,\infp^2)$ in the notation of \cref{def:nd-limiting-laws}.

We write $i\prec j$ if the computation at position $j$ depends on $\theta^{(i)}$, directly or through earlier vectors, scalars or scores.
For a score history $\vp$, write
\[
    \Trunc_{\le r}\vp\coloneqq\vp^{\le r}=(\vp^1,\dots,\vp^r),
    \qquad \Trunc_{<r}\vp=\vp^{<r},\qquad \vp^{\le0}=\varnothing.
\]
In a function of $\vtau$, the vector or \MomentDot output at $j$ uses only $(\vvartheta,\vp^{\le\lambda_j})$.
For $i\prec j$, we have $\lambda_i\le\lambda_j$ and $\vp^{\le\lambda_i}=\Trunc_{\le\lambda_i}\vp^{\le\lambda_j}$.
We obtain $\infvtheta_j^{<}(\vvartheta,\vp^{\le\lambda_j})$ from $\vtheta_j^{<}$ by the componentwise substitution
\[
    \theta^{(i)}\longmapsto\inftheta^{(i)}(\vvartheta,\vp^{\le\lambda_i}).
\]

We assume the maps in \NonlinDotPlus and \MomentDot are pseudo-Lipschitz as in \cref{def:pseudo-lipschitz}.
We use jointly measurable random functions with continuous sample paths.
In the covariance and moment formulas, expectations are over the limiting coordinates for the indicated arguments.

\begin{definition}[Limiting laws]\label{def:ndp-limiting-laws}
    Given a \NetsorDotPlus Program initialized as in \cref{stp:ndp-initialization}, we recursively define the limiting functions and scores as follows.
    \begin{description}
        \item[\ZInit] If $\vh\in\fV$, then $Z^{\vh}(\vtau)=Z^{\vh}$ is the corresponding component of $Z^{\fV}$ in \cref{stp:ndp-initialization}.
        Each initial scalar $\vartheta\in\fC$ has limit $\infvartheta$ as in \cref{stp:ndp-initialization}.

        \item[\ZMatMul] For every $\mW\in\fW$, let $\fV_{\mW}^{\le\lambda}$ denote the set of vectors of the form $\mW\vx$ generated at stages $1,\dots,\lambda$.
        The variables $Z^{\mW\vx}(\vtau)$ are jointly centered Gaussian over $\mW\vx\in\fV_{\mW}^{\le\lambda}$ and all arguments $\vtau$, with covariance
        \[
            \Cov\left(
                Z^{\mW\vx}(\vtau),Z^{\mW\vy}(\vtau')
            \right)
            =
            \sigma_W^2\EE\left[
                Z^{\vx}(\vtau)Z^{\vy}(\vtau')
            \right].
        \]
        These Gaussian families are mutually independent for distinct $\mW$ and independent of $Z^{\fV}$.

        \item[\ZNonlinDotPlus] For \NonlinDotPlus at position $j$, with $\vtau=(\vvartheta,\vp^{\le\lambda_j})$, we have
        \[
            Z^{\phi(\vx^{(1)},\dots,\vx^{(k)};\vvartheta,\vtheta_j^{<},\vp^{\le\lambda_j})}(\vtau)
            =
            \phi\left(
                Z^{\vx^{(1)}}(\vtau),\dots,Z^{\vx^{(k)}}(\vtau);
                \vvartheta,
                \infvtheta_j^{<}(\vvartheta,\vp^{\le\lambda_j}),
                \vp^{\le\lambda_j}
            \right).
        \]

        \item[\ZMomentDot] For a scalar $\theta^{(j)}$ generated by \MomentDot, set $\vtau=(\vvartheta,\vp^{\le\lambda_j})$ and define
        \[
            \inftheta^{(j)}(\vvartheta,\vp^{\le\lambda_j})
            \coloneqq
            \EE\left[
                \phi\left(
                    Z^{\vx^{(1)}}(\vtau),\dots,Z^{\vx^{(k)}}(\vtau);
                    \vvartheta,
                    \infvtheta_j^{<}(\vvartheta,\vp^{\le\lambda_j}),
                    \vp^{\le\lambda_j}
                \right)
            \right].
        \]
        Thus $\inftheta^{(j)}$ is a deterministic function of $\vvartheta$ and $\vp^{\le\lambda_j}$.

        \item[\ZScore] The variables $\infp(\vtau)$ form a centered Gaussian process indexed by the score $p$ and the argument $\vtau$, independent of the random coordinate functions.
        For scores $p^{(a)}=n^{-1/2}(\vq^{(a)})^\transpose\vk^{(a)}$ and $p^{(b)}=n^{-1/2}(\vq^{(b)})^\transpose\vk^{(b)}$, we have
        \[
            \Cov\left(
                \infp^{(a)}(\vtau),\infp^{(b)}(\vtau')
            \right)
            =
            \EE\left[
                Z^{\vq^{(a)}}(\vtau)
                Z^{\vk^{(a)}}(\vtau)
                Z^{\vq^{(b)}}(\vtau')
                Z^{\vk^{(b)}}(\vtau')
            \right].
        \]
        Write $\vp^\lambda=(p_t^\lambda)_{t=1}^{d_\lambda}$.
        Starting with $\infvp^{<1}=\varnothing$, we recursively define
        \[
            \infvp^\lambda
            =\left(\infp_t^\lambda(\infvvartheta,\infvp^{<\lambda})\right)_{t=1}^{d_\lambda},
            \qquad \lambda\in[\Lambda].
        \]
        For a score history $\vy=(\vy^1,\dots,\vy^{\lambda-1})$, define
        \[
            \infmSigma_{\prole}^{\le\lambda,\le\lambda}(\vy)
            \coloneqq\Cov\left(
                \left(\infp_t^r(\infvvartheta,\Trunc_{<r}\vy)\right)_{r\in[\lambda],\,t\in[d_r]}
            \right).
        \]
        Partition this matrix into blocks $\infmSigma_{\prole}^{u,v}(\vy)$, $u,v\in\set{<\lambda,\lambda}$, according to the dimensions of $\infvp^{<\lambda}$ and $\infvp^\lambda$.
        Then
        \[
            \infvp^\lambda\given{\infvp^{<\lambda}=\vy}
            \sim\fN\left(\infvmu_{\prole}^\lambda(\vy),\infmSigma_{\prole}^\lambda(\vy)\right),
        \]
        where
        \[
            \begin{aligned}
                \infvmu_{\prole}^\lambda(\vy)
                &\coloneqq
                \infmSigma_{\prole}^{\lambda,<\lambda}(\vy)
                \left(\infmSigma_{\prole}^{<\lambda,<\lambda}(\vy)\right)^\pinv
                \vy,\\
                \infmSigma_{\prole}^\lambda(\vy)
                &\coloneqq
                \infmSigma_{\prole}^{\lambda,\lambda}(\vy)
                -\infmSigma_{\prole}^{\lambda,<\lambda}(\vy)
                \left(\infmSigma_{\prole}^{<\lambda,<\lambda}(\vy)\right)^\pinv
                \infmSigma_{\prole}^{<\lambda,\lambda}(\vy).
            \end{aligned}
        \]
        Here $\pinv$ denotes the Moore--Penrose pseudoinverse.
    \end{description}
    At stage $\lambda$, we evaluate the coordinate and scalar functions in program order at $(\infvvartheta,\infvp^{<\lambda})$, using only $\infvp^{\le\lambda_j}$ at position $j$.
    For each coordinate index we use one copy of the coordinate functions across arguments, executions and stages.
    These copies are independent across coordinate indices and independent of the common score process.
\end{definition}

Although $\inftheta^{(j)}$ is a deterministic function, its value $\inftheta^{(j)}(\infvvartheta,\infvp^{\le\lambda_j})$ can be random, as in the example above.

\subsection{\NetsorDotPlus master theorem}\label{app:ndp-master-theorem}

The following master theorem extends \cref{thm:nd-master} to programs with initial scalars and \MomentDot.
At stage $\lambda$, write $\vtau=(\infvvartheta,\infvp^{<\lambda})$ with the history convention of \cref{def:ndp-limiting-laws}.

\begin{theorem}[\NetsorDotPlus master theorem]\label{thm:ndp-master}
    Fix a \NetsorDotPlus Program initialized as in \cref{stp:ndp-initialization}.
    Assume the functions in \NonlinDotPlus and \MomentDot are pseudo-Lipschitz.
    For each $\lambda\in[\Lambda+1]$ and any fixed $k$, let $\vh^{(1)},\dots,\vh^{(k)}$ be vectors available at stage $\lambda$.
    \begin{enumerate}[label=(\alph*)]
        \item\label{it1:ndp-master-joint-limit} For any distinct indices $\alpha_1,\dots,\alpha_b\ge1$ and any finite set $\fJ$ indexing \MomentDot outputs computed at this stage, as $n\to\infty$,
        \[
            \left(
                \vp^{<\lambda},(\theta^{(j)})_{j\in\fJ},
                \left((h_{\alpha_c}^{(1)},\dots,h_{\alpha_c}^{(k)})\right)_{c=1}^b
            \right)
            \dto
            \left(
                \infvp^{<\lambda},(\inftheta^{(j)}(\vtau))_{j\in\fJ},
                \left((Z_c^{\vh^{(1)}}(\vtau),\dots,Z_c^{\vh^{(k)}}(\vtau))\right)_{c=1}^b
            \right).
        \]
        Conditional on $\infvp^{<\lambda}$, the $b$ limiting coordinate vectors are independent copies of $(Z^{\vh^{(1)}}(\vtau),\dots,Z^{\vh^{(k)}}(\vtau))$.

        \item\label{it2:ndp-master-empirical-moment-limit} For any pseudo-Lipschitz $\psi:\RR^k\to\RR$, as $n\to\infty$,
        \[
            \frac{1}{n}\sum_{\alpha=1}^{n}
            \psi(h_\alpha^{(1)},\dots,h_\alpha^{(k)})
            \dto
            \EE\left[
                \psi(Z^{\vh^{(1)}}(\vtau),\dots,Z^{\vh^{(k)}}(\vtau))
                \given\infvp^{<\lambda}
            \right].
        \]
    \end{enumerate}
    Moreover, the convergence holds jointly for any finite collection of limits of the above forms.
\end{theorem}

Taking $\fC=\varnothing$ and omitting \MomentDot reduces \NonlinDotPlus to \NonlinDot and recovers \cref{thm:nd-master}.
We apply \cref{thm:ndp-master} to Pre-Norm Transformers in \cref{app:ndp-examples} and prove it in \cref{app:ndp-proof}.

\subsection{Examples of pseudo-Lipschitz functions}\label{app:ndp-pseudo-lipschitz-examples}

We use closure properties of pseudo-Lipschitz functions to verify the regularity assumptions of \cref{thm:ndp-master} for attention and normalization.
For a scalar-valued function $f$ on a Euclidean domain, we write $\norm{f}_\infty=\sup_{\vu}|f(\vu)|$ and
\[
    \Lip(f)\coloneqq
    \sup_{\vu\neq\vv}
    \frac{|f(\vu)-f(\vv)|}{\norm*{\vu-\vv}}.
\]

\begin{lemma}\label{lem:pseudo-lipschitz-calculus}
    A pseudo-Lipschitz map $f$ of order $d$ satisfies $\norm{f(\vu)}\le C_f(1+\norm{\vu}^d)$.
    Finite sums, products of scalar-valued functions and compositions of pseudo-Lipschitz maps of compatible dimensions are pseudo-Lipschitz of finite order.
    So is $(f_1,\dots,f_k)$ whenever each $f_i$ is pseudo-Lipschitz.
    If the maps and dimensions do not vary with $n$, neither do the resulting orders and constants.
\end{lemma}

\begin{proof}
    We set one argument to zero in \cref{def:pseudo-lipschitz} for polynomial growth and apply \citet[Proposition~C.3 and Lemma~C.4]{sakai2025infinite} to scalar coordinates for composition and multiplication.
    We extend all maps to the full argument space by coordinate projection, then form finite sums by linear composition and assemble scalar coordinates into vector-valued maps.
    The bounds involve only the orders and constants of the constituent maps and the dimensions of their domains and ranges.
\end{proof}

\citet[Example~3.1, footnote~4]{sakai2025infinite} use the pseudo-Lipschitz property of Softmax-weighted sums.
We give quantitative bounds uniform over all nonempty masks, covering full, causal and sparse attention \citep{jiang2023mistral,liu2021swin,beltagy2020longformer}.

\begin{lemma}[Masked attention]\label{lem:masked-attention-pseudo-lipschitz}
    We fix $s\ge1$ and a nonempty active set $I\subseteq[s]$.
    For $\vp,\vv\in\RR^s$, define
    \[
        w_j^I(\vp)\coloneqq\frac{\1_{\set{j\in I}}e^{p_j}}{\sum_{l\in I}e^{p_l}},
        \qquad o_I(\vp,\vv)\coloneqq\sum_{j=1}^s w_j^I(\vp)v_j.
    \]
    The weight vector $\vw^I=(w_j^I)_{j=1}^s$ satisfies $\norm{\vw^I(\vp)-\vw^I(\vp')}\le\frac{1}{2}\norm{\vp-\vp'}$.
    Moreover, writing $\vtau=(\vp,\vv)$ and $\vtau'=(\vp',\vv')$, we have
    \[
        |o_I(\vp,\vv)-o_I(\vp',\vv')|
        \le\norm*{\vtau-\vtau'}\left(1+\norm*{\vtau}+\norm*{\vtau'}\right).
    \]
    Thus $o_I$ is pseudo-Lipschitz of order two with constant one, and both bounds are uniform in $s$ and $I$.
\end{lemma}

\begin{proof}
    We differentiate the weights to obtain
    \[
        \partial_{p_l}w_j^I=w_j^I\left(\1_{\set{j=l}}-w_l^I\right),
        \qquad
        \sum_{l=1}^s \left|\partial_{p_l}w_j^I\right| = 2w_j^I(1-w_j^I)\le\frac{1}{2}.
    \]
    By symmetry, the Jacobian's Euclidean operator norm is at most its maximum absolute row sum, hence at most $\frac{1}{2}$.
    We obtain the weight-vector bound by the mean-value theorem, then use $\norm{\vw^I}\le1$ and Cauchy--Schwarz to obtain
    \[
        \begin{aligned}
            \left|o_I(\vp,\vv)-o_I(\vp',\vv')\right|
            &\le\norm*{\vv-\vv'}+\frac{1}{2}\norm*{\vv'}\norm*{\vp-\vp'}\\
            &\le\norm*{\vtau-\vtau'}\left(1+\frac{1}{2}\norm*{\vtau'}\right).
        \end{aligned}
    \]
    This implies the stated pseudo-Lipschitz bound.
\end{proof}

For normalization through scalar moments \citep{yang2019tensor1}, we use a truncated reciprocal on the full scalar argument space and apply \cref{lem:pseudo-lipschitz-calculus}.

\begin{lemma}[Normalization]\label{lem:normalization-pseudo-lipschitz}
    For every fixed $\epsilon>0$, the truncated reciprocal
    \begin{equation}\label{eqn:normalization-truncated-inverse-square-root}
        r_\epsilon(t,e)=\left(\max\set{t+e,\frac{\epsilon}{2}}\right)^{-1/2}
    \end{equation}
    is bounded and globally Lipschitz in $(t,e)\in\RR^2$.
    The product $r_\epsilon(t,e)x$ is pseudo-Lipschitz of order two in $(t,e,x)\in\RR^3$, and the centered product $r_\epsilon(t,e)(u-a)$ is pseudo-Lipschitz in $(t,e,u,a)\in\RR^4$.
    For $t\ge0$, we have $r_\epsilon(t,\epsilon)=(t+\epsilon)^{-1/2}$.
\end{lemma}

\begin{proof}
    With $\vtau=(t,e)$, composing the Lipschitz map $\vtau\mapsto\max\set{t+e,\frac{\epsilon}{2}}$ with $u\mapsto u^{-1/2}$ on $[\frac{\epsilon}{2},\infty)$ makes $r_\epsilon$ bounded and globally Lipschitz.
    We obtain the order-two product bound from
    \[
        |r_\epsilon(\vtau)x-r_\epsilon(\vtau')x'|
        \le \norm*{r_\epsilon}_\infty|x-x'|
        +\Lip(r_\epsilon)\norm*{\vtau-\vtau'}\,|x'|.
    \]
    The linear substitution $(t,e,u,a)\mapsto(t,e,u-a)$ gives the centered product bound by \cref{lem:pseudo-lipschitz-calculus}.
    Finally, $t\ge0$ implies $t+\epsilon\ge\epsilon>\epsilon/2$, so the truncation is inactive at $e=\epsilon$.
\end{proof}

\section{Examples for \NetsorDotPlus}\label{app:ndp-examples}

We apply \cref{thm:ndp-master} to single-head Transformers with LayerNorm or RMSNorm, whose coordinatewise maps read empirical scalar moments.

\paragraph{LayerNorm and RMSNorm.}\phantomsection\label{app:layernorm-rmsnorm}

\begin{figure*}[!htbp]
    \centering
    \includegraphics[width=1.0\linewidth]{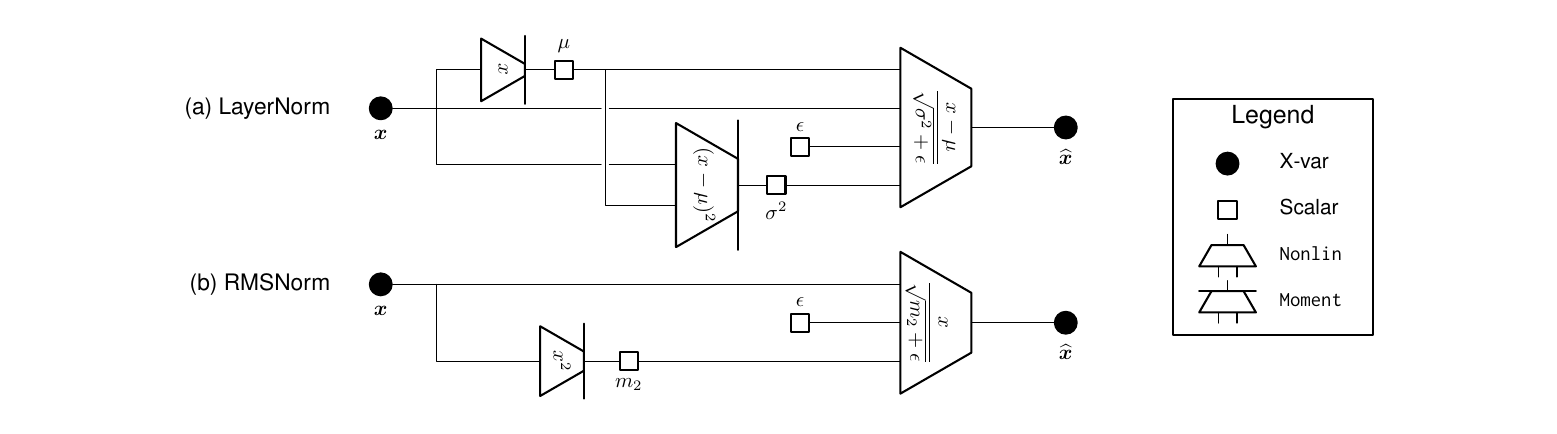}
    \caption{
        \textbf{LayerNorm and RMSNorm.}
        We compute $\LayerNorm(\vx)$ from the mean $\mu$ and centered second moment $\sigma^2$ in panel (a), and $\RMSNorm(\vx)$ from the uncentered second moment $m_2$ in panel (b), with $\epsilon>0$ independent of width and no affine parameters.
        We use the graphical conventions of \cref{fig:attention-scaling-comparison}.
        The computations use \MomentDot and \NonlinDotPlus (\cref{def:ndp-program}), with limiting forms given in \cref{eqn:layernorm-rmsnorm-coordinate-limits}.
    }
    \label{fig:layernorm-rmsnorm}
\end{figure*}

We use LayerNorm \citep{ba2016layer} or RMSNorm \citep{zhang2019root}, in both cases without affine parameters and with $\epsilon>0$ independent of width.\footnote{
    We take $\epsilon>0$ for simplicity, so that normalization fits within our pseudo-Lipschitz framework.
    We believe that extending \NetsorDotPlus to parameter-controlled functions could accommodate $\epsilon=0$ when the limiting normalization denominators are positive \citep[Appendix~E.2]{yang2020tensor3}; we leave this extension to future work.
}
We illustrate both operations in \cref{fig:layernorm-rmsnorm}.

For a vector $\vx$, we compute the completed \MomentDot statistics
\[
    m_2(\vx)=n^{-1}\sum_{\alpha=1}^n x_\alpha^2,
    \qquad
    \mu(\vx)=n^{-1}\sum_{\alpha=1}^n x_\alpha,
    \qquad
    \sigma^2(\vx)=n^{-1}\sum_{\alpha=1}^n(x_\alpha-\mu(\vx))^2.
\]
RMSNorm divides $x_\alpha$ by $\sqrt{m_2(\vx)+\epsilon}$; LayerNorm divides $x_\alpha-\mu(\vx)$ by $\sqrt{\sigma^2(\vx)+\epsilon}$.
Let $\infvp^{\le\lambda}$ be the completed score history of $\vx$.
By \cref{thm:ndp-master},
\[
    (\mu(\vx),m_2(\vx),\sigma^2(\vx))\dto(\infmu,\infm_2,\infsigma^2),
    \qquad \infsigma^2=\infm_2-\infmu^2,
\]
where $\infmu=\EE[Z^{\vx}\given\infvp^{\le\lambda}]$ and $\infm_2=\EE[(Z^{\vx})^2\given\infvp^{\le\lambda}]$.
Thus
\begin{equation}\label{eqn:layernorm-rmsnorm-coordinate-limits}
    Z^{\RMSNorm(\vx)}=\frac{Z^{\vx}}{\sqrt{\infm_2+\epsilon}},
    \qquad
    Z^{\LayerNorm(\vx)}=\frac{Z^{\vx}-\infmu}{\sqrt{\infsigma^2+\epsilon}}.
\end{equation}
For each model, we fix $\chi\in\set{0,1}$ across its layers or loops and let $\Norm$ denote $\LayerNorm$ when $\chi=1$ and $\RMSNorm$ when $\chi=0$.
We omit the initial scalar argument $\infvvartheta$ throughout this appendix.
For a finite family of input vectors $\vx_i$, we use the joint limiting distribution from \cref{def:ndp-limiting-laws} at a deterministic completed-history argument $\vp$, with each vector or scalar using its own completed-history restriction.
We set
\[
    \infmu_i(\vp)=\EE\left[Z^{\vx_i}(\vp)\right],\qquad
    \infG_{i,j}(\vp,\vp)
    =\EE\left[Z^{\vx_i}(\vp)Z^{\vx_j}(\vp)\right].
\]
Writing $\widehat{\vx}_i=\Norm(\vx_i)$, the scalar and coordinatewise limiting rules give
\[
    \begin{aligned}
        \infd_{G,i}(\vp)
        &=\sqrt{\infG_{i,i}(\vp,\vp)-\chi\infmu_i(\vp)^2+\epsilon},\\
        Z^{\widehat{\vx}_i}(\vp)
        &=\frac{Z^{\vx_i}(\vp)-\chi\infmu_i(\vp)}{\infd_{G,i}(\vp)}.
    \end{aligned}
\]
Taking means and products, and using $\chi^2=\chi$, we obtain
\[
    \begin{aligned}
        \EE\left[Z^{\widehat{\vx}_i}(\vp)\right]
        &=\frac{(1-\chi)\infmu_i(\vp)}{\infd_{G,i}(\vp)},\\
        \widehat{\infG}_{i,j}(\vp,\vp)
        &=\EE\left[Z^{\widehat{\vx}_i}(\vp)Z^{\widehat{\vx}_j}(\vp)\right]
        =\frac{\infG_{i,j}(\vp,\vp)-\chi\infmu_i(\vp)\infmu_j(\vp)}
            {\infd_{G,i}(\vp)\infd_{G,j}(\vp)},\\
        \Cov\left(Z^{\widehat{\vx}_i}(\vp),Z^{\widehat{\vx}_j}(\vp)\right)
        &=\frac{\infG_{i,j}(\vp,\vp)-\infmu_i(\vp)\infmu_j(\vp)}
            {\infd_{G,i}(\vp)\infd_{G,j}(\vp)}.
    \end{aligned}
\]
For each deterministic history $\vp$, normalization is affine in the limiting coordinates and hence preserves joint Gaussianity.
LayerNorm centers each coordinate, whereas RMSNorm divides its mean by $\infd_{G,i}(\vp)$.
Evaluating these moments at random score histories can give random limits.
In the two models below, the unnormalized vectors and attention residuals retain the initial mean $\vmu=(\mu_i)_{i\in[s]}$, so we use $\infmu_i=\mu_i$ with both $\infmG$ and $\infmGamma$.

The \MomentDot integrands $u$, $u^2$ and $(u-a)^2$ are pseudo-Lipschitz polynomials (\cref{lem:pseudo-lipschitz-calculus}).
We compute the mean before the centered second moment and the required statistics before normalization, with scalar dependencies evaluated as in \cref{def:ndp-limiting-laws}.
For this $\epsilon$, the map $r_\epsilon(t,\epsilon)$ agrees with $(t+\epsilon)^{-1/2}$ on the nonnegative empirical second moments, and its products with $u$ and $u-a$ are pseudo-Lipschitz (\cref{lem:normalization-pseudo-lipschitz}).

\subsection{Infinite-width limit of Pre-Norm Transformers}\label{app:prenorm-transformer-limits}

We extend the calculation in \cref{sec:transformer-limits} by applying the normalization formulas in \cref{app:layernorm-rmsnorm} to the attention and FFN inputs.
For LayerNorm, this is the placement inside the residual branches analyzed by \citet{xiong2020layer}.

\begin{figure*}[!htbp]
    \centering
    \includegraphics[width=\linewidth]{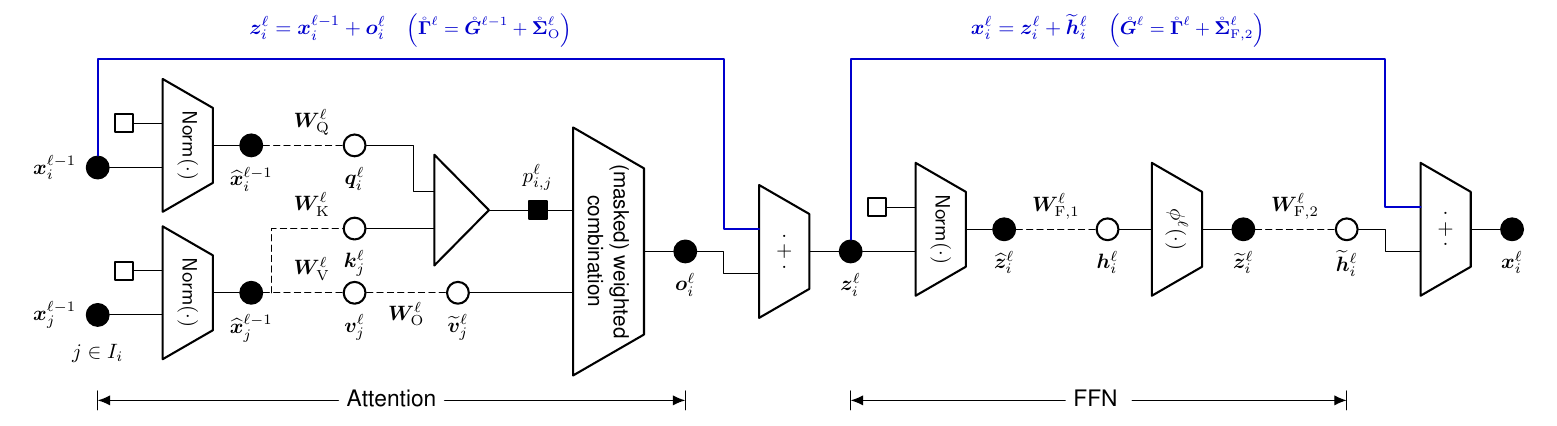}
    \caption{
        \textbf{One layer of the single-head residual Transformer with Pre-Norm.}
        We normalize the attention and FFN branch inputs and retain the unnormalized residual stream.
        We use the normalization mechanism of \cref{fig:layernorm-rmsnorm} and the graphical conventions of \cref{fig:transformer-layer}.
    }
    \label{fig:prenorm-transformer-layer}
\end{figure*}

\paragraph{Setup.}
We use the setup of \cref{sec:transformer-limits}, including its masks $I_i$, pseudo-Lipschitz activations $\phi^\ell$ and independent matrices across layers.
The initial coordinates have mean $\vmu$ and uncentered second-moment matrix $\infmG^0$.
We apply $\Norm$ from \cref{app:layernorm-rmsnorm} to the inputs of both the attention and FFN branches, leaving the residual stream unnormalized.
We set $\widehat{\vx}_i^{\ell-1}=\Norm(\vx_i^{\ell-1})$, form $\vg_{\role,i}^{\ell}=\mW_{\role}^{\ell}\widehat{\vx}_i^{\ell-1}$ for $\role\in\set{\Qrole,\Krole,\Vrole}$, and write these projections as $\vq_i^{\ell},\vk_i^{\ell},\vv_i^{\ell}$.
We compute $p_{i,j}^{\ell}=n^{-1/2}(\vq_i^{\ell})^\transpose\vk_j^{\ell}$, projected values $\widetilde{\vv}_j^{\ell}=\mW_{\Orole}^{\ell}\vv_j^{\ell}$, and the masked weight matrix $\mA^\ell=(A_{i,j}^\ell)_{i,j\in[s]}$, with entries
\[
    A_{i,j}^{\ell}
    =\frac{\1_{\set{j\in I_i}}e^{p_{i,j}^{\ell}}}
        {\sum_{l\in I_i}e^{p_{i,l}^{\ell}}}.
\]
In column-stacked notation, $\ATTN$ uses these masks, giving $\mO^\ell=\mW_{\Orole}^\ell\ATTN(\mQ^\ell,\mK^\ell,\mV^\ell)$.
The finite-width block is
\begin{equation}\label{eqn:prenorm-transformer-forward-recursion}
    \begin{aligned}
        \vo_i^\ell&=\sum_j A_{i,j}^{\ell}\widetilde{\vv}_j^{\ell},
        &\vz_i^\ell&=\vx_i^{\ell-1}+\vo_i^\ell,
        &\widehat{\vz}_i^\ell&=\Norm(\vz_i^\ell),\\
        \vh_i^\ell&=\mW_{\Frole,1}^\ell\widehat{\vz}_i^\ell,
        &\widetilde{\vz}_i^\ell&=\phi^\ell(\vh_i^\ell),&&\\
        \widetilde{\vh}_i^\ell&=\mW_{\Frole,2}^\ell\widetilde{\vz}_i^\ell,
        &\vx_i^\ell&=\vz_i^\ell+\widetilde{\vh}_i^\ell.&&
    \end{aligned}
\end{equation}
Token sums range over $j\in[s]$.
We pass $\vx_i^\ell$ to the next layer and take $\vx_i^L$ as the terminal vector.
The attention-only normalization specialization sets $\widehat{\vz}_i^\ell=\vz_i^\ell$.
We illustrate one layer with both attention and FFN normalization in \cref{fig:prenorm-transformer-layer}.

\paragraph{Applying \cref{thm:ndp-master}.}
The projections are \MatMul operations, the scores are \DotScore outputs, and the residual sums, activations and masked value combinations are \NonlinDotPlus operations.
These coordinatewise maps are pseudo-Lipschitz in their inputs and completed-history arguments (\cref{lem:pseudo-lipschitz-calculus,lem:masked-attention-pseudo-lipschitz}).
Together with the normalization maps verified in \cref{app:layernorm-rmsnorm}, this establishes the assumptions of \cref{thm:ndp-master}.
We update the normalized input moments, generate the shared scores and then sample the coordinate trajectories.

\paragraph{Attention block.}
We again compute scores once per layer.
We define the input uncentered second moments by
\[
    \infG_{i,j}^{\ell-1}
    =
    \EE\left[
        Z^{\vx_i^{\ell-1}}Z^{\vx_j^{\ell-1}}\given\infvp^{<\ell}
    \right].
\]
Since the attention and FFN outputs are conditionally centered, the unnormalized vectors retain the initial mean $\vmu$.
Thus the limiting mean and variance of $\vx_i^{\ell-1}$ are $\mu_i$ and $\infG_{i,i}^{\ell-1}-\mu_i^2$.
Applying \cref{app:layernorm-rmsnorm} to $\infmG^{\ell-1}$ gives the normalized input moments $\widehat{\infmG}^{\ell-1}$.
For $\role\in\set{\Qrole,\Krole,\Vrole}$, the Q/K/V and projected-value coordinates have conditional distributions
\[
    \begin{aligned}
        (Z^{\vg_{\role,i}^{\ell}})_{i\in[s]}\mid\infvp^{<\ell}
        &\sim\fN\left(\vzero,(\sigma_{\role}^{\ell})^2\widehat{\infmG}^{\ell-1}\right),\\
        (Z^{\widetilde{\vv}_i^{\ell}})_{i\in[s]}\mid\infvp^{<\ell}
        &\sim\fN\left(\vzero,(\sigma_{\Orole}^{\ell}\sigma_{\Vrole}^{\ell})^2\widehat{\infmG}^{\ell-1}\right).
    \end{aligned}
\]
Consequently, the limiting attention score matrix $\infmP^\ell=(\infp_{i,j}^\ell)_{i,j\in[s]}$ satisfies
\[
    \vectorize(\infmP^\ell)\mid\infvp^{<\ell}
    \sim\fN\left(\vzero,
    (\sigma_{\Qrole}^{\ell}\sigma_{\Krole}^{\ell})^2
    (\widehat{\infmG}^{\ell-1}\otimes\widehat{\infmG}^{\ell-1})\right).
\]
We generate the full score vector as in \cref{def:ndp-limiting-laws}.
For its attention scores, we use the factorization in \cref{sec:transformer-limits} with the normalized input moments:
\[
    \infmR^{\ell-1}(\infmR^{\ell-1})^\transpose=\widehat{\infmG}^{\ell-1},
    \qquad
    \infmP^\ell=\sigma_{\Qrole}^\ell\sigma_{\Krole}^\ell\infmR^{\ell-1}\mXi^\ell(\infmR^{\ell-1})^\transpose.
\]
Here $\infmR^{\ell-1}$ is an $s\times s$ factor measurable in $\infvp^{<\ell}$, and $\mXi^\ell$ has i.i.d.\ standard Gaussian entries independent of the preceding history, the initial row and the Gaussian variables used to sample coordinates.
We form $\infmA^\ell=(\infA_{i,j}^\ell)_{i,j\in[s]}$ from these attention scores using the finite-width masked Softmax formula.
Conditional on $\infvp^{\le\ell}$, the limiting attention-output coordinates are jointly Gaussian with zero mean; their conditional covariance is
\[
    \infmSigma^\ell_{\Orole}
    \coloneqq
    \Cov\left(
        (Z^{\vo_i^\ell})_{i\in[s]}
        \given\infvp^{\le\ell}
    \right)
    =(\sigma_{\Orole}^{\ell}\sigma_{\Vrole}^{\ell})^2
    \infmA^\ell \widehat{\infmG}^{\ell-1}(\infmA^\ell)^\transpose.
\]
The residual conditional uncentered second moments satisfy
\[
    \infGamma_{i,j}^\ell
    \coloneqq
    \EE\left[
        Z^{\vz_i^\ell}Z^{\vz_j^\ell}
        \given\infvp^{\le\ell}
    \right]
    =\infG_{i,j}^{\ell-1}+(\infmSigma^\ell_{\Orole})_{i,j}.
\]
Normalization acts on the branch inputs, while the residual update adds $Z^{\vo_i^\ell}$ to the unnormalized coordinate $Z^{\vx_i^{\ell-1}}$.
For coordinate sampling, we use $1/2$ powers for symmetric positive semidefinite square roots and draw
\[
    (Z^{\vo_i^\ell})_{i\in[s]}
    =(\infmSigma^\ell_{\Orole})^{1/2}\vxi_o.
\]
Here and below, we draw mutually independent $\vxi_o,\vxi_h,\vxi_{\widetilde{h}}\sim\fN(\vzero,\mI_s)$ for each layer and coordinate index.
The draws are independent across layers and coordinate indices and independent of the initial row and the score process.
We retain the sampled input row in $Z^{\vz_i^\ell}=Z^{\vx_i^{\ell-1}}+Z^{\vo_i^\ell}$.

\paragraph{FFN block.}
We normalize the FFN inputs using $\infmGamma^\ell$ and $\vmu$ as in \cref{app:layernorm-rmsnorm}.
Conditional on $\infvp^{\le\ell}$, the first projection has distribution
\[
    \left(
        Z^{\vh_i^\ell}
    \right)_{i\in[s]}\mid\infvp^{\le\ell}
    \sim
    \fN\left(
        \vzero,(\sigma_{\Frole,1}^\ell)^2\widehat{\infmGamma}^\ell
    \right).
\]
For normalization of the FFN input $\vz_i^\ell$, the statistics $(\mu,m_2,\sigma^2)$ have limits $\mu_i,\infGamma_{i,i}^\ell$ and $\infGamma_{i,i}^\ell-\mu_i^2$ at the completed history $\infvp^{\le\ell}$.
We form $Z^{\widetilde{\vz}_i^\ell}=\phi^\ell(Z^{\vh_i^\ell})$, with a generally non-Gaussian joint distribution.
Under the same conditioning, the FFN output projection is centered Gaussian with covariance
\[
    \left(\infmSigma_{\Frole,2}^\ell\right)_{i,j}=(\sigma_{\Frole,2}^\ell)^2
    \EE\left[
        \phi^\ell(Z^{\vh_i^\ell})\phi^\ell(Z^{\vh_j^\ell})\given\infvp^{\le\ell}
    \right].
\]
We evaluate this activation-product expectation under the displayed conditional Gaussian distribution by quadrature or Monte Carlo.
The FFN projections are sampled as
\[
    \begin{aligned}
        (Z^{\vh_i^\ell})_{i\in[s]}
        &=\sigma_{\Frole,1}^\ell
        (\widehat{\infmGamma}^\ell)^{1/2}\vxi_h,\\
        (Z^{\widetilde{\vh}_i^\ell})_{i\in[s]}
        &=(\infmSigma^\ell_{\Frole,2})^{1/2}\vxi_{\widetilde h}.
    \end{aligned}
\]
Thus $Z^{\vx_i^\ell}=Z^{\vz_i^\ell}+Z^{\widetilde{\vh}_i^\ell}$, with conditional uncentered second moments
\[
    \infG_{i,j}^\ell
    \coloneqq
    \EE\left[
        Z^{\vx_i^\ell}Z^{\vx_j^\ell}
        \given\infvp^{\le\ell}
    \right]
    =\infGamma_{i,j}^\ell+(\infmSigma^\ell_{\Frole,2})_{i,j}.
\]
For attention-only normalization, the FFN formulas use $\widehat{\infmGamma}^\ell=\infmGamma^\ell$ and $Z^{\widehat{\vz}_i^\ell}=Z^{\vz_i^\ell}$.

\paragraph{Limiting distribution of $\vx^L$.}
Iterating the unnormalized residual updates gives
\[
    (Z^{\vx_i^L})_{i\in[s]}\mid\infvp^{\le L}
    \sim
    \fN\left(\vmu,\infmG^L-\vmu\vmu^\transpose\right).
\]
Averaging over $\infvp^{\le L}$ gives a Gaussian mixture.

\subsection{Infinite-width limit of looped Pre-Norm Transformers}\label{app:looped-prenorm-transformer-limits}

We extend the shared-weight calculation of \cref{app:looped-transformer-limits} using the normalization formulas in \cref{app:layernorm-rmsnorm}.

\begin{figure*}[!htbp]
    \centering
    \includegraphics[width=\linewidth]{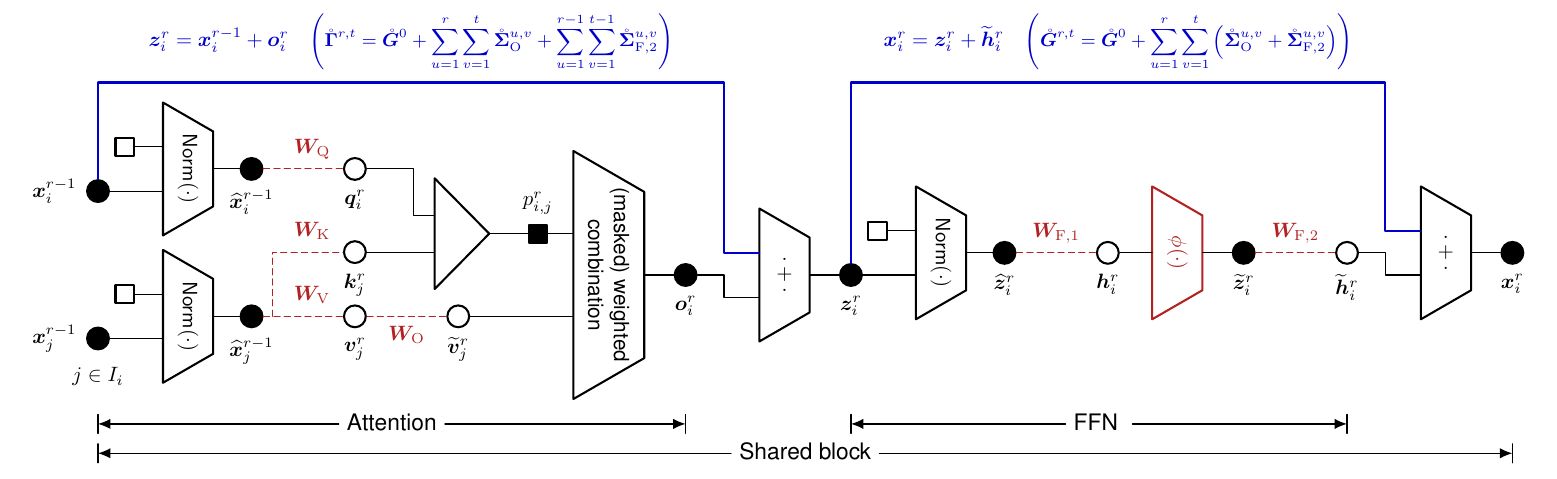}
    \caption{
        \textbf{One shared residual Transformer block with Pre-Norm.}
        We repeat this block for $r=1,\dots,N$, reusing all six matrices and $\phi$.
        We normalize the attention and FFN branch inputs and retain the unnormalized residual stream.
        We use the normalization mechanism of \cref{fig:layernorm-rmsnorm} and the graphical conventions and treatment of history arguments of \cref{fig:looped-transformer-block}.
    }
    \label{fig:looped-prenorm-transformer-block}
\end{figure*}

\paragraph{Setup.}
We repeat the Pre-Norm block in \cref{eqn:prenorm-transformer-forward-recursion} $N$ times, writing $r$ in place of $\ell$.
We use the initialization, sequence length $s$ and masks of \cref{app:looped-transformer-limits} and reuse all six matrices and the same pseudo-Lipschitz activation $\phi$ across loops.
We use the same $\Norm$ from \cref{app:layernorm-rmsnorm} throughout, with $\widehat{\vz}_i^r=\vz_i^r$ if we normalize only the attention inputs.
By the regularity argument in \cref{app:prenorm-transformer-limits}, the resulting finite program satisfies the assumptions of \cref{thm:ndp-master}.
We illustrate one loop in \cref{fig:looped-prenorm-transformer-block}.

\paragraph{Attention block.}
For the normalized program, we use the joint random row functions of \cref{def:ndp-limiting-laws} at deterministic completed-history arguments $\vp,\vp'$, with each vector or scalar restricted to its own completed history.
We retain the full uncentered cross-loop and cross-history moments
\[
    \begin{aligned}
        \infG_{i,j}^{r,t}(\vp,\vp')
        &\coloneqq\EE\left[
            Z^{\vx_i^r}(\vp)Z^{\vx_j^t}(\vp')
        \right],\\
        \infGamma_{i,j}^{r,t}(\vp,\vp')
        &\coloneqq\EE\left[
            Z^{\vz_i^r}(\vp)Z^{\vz_j^t}(\vp')
        \right].
    \end{aligned}
\]
The common initial row gives $\infmG^{0,t}=\infmG^{t,0}=\infmG^0$.
The coordinate functions of the attention and FFN output projections have mean zero at every argument, so the unnormalized vectors and attention residuals retain the mean $\vmu$.
Applying \cref{app:layernorm-rmsnorm} separately to the two endpoints gives
\[
    \begin{aligned}
        \infd_{G,i}^r(\vp)&=\sqrt{\infG_{i,i}^{r,r}(\vp,\vp)-\chi\mu_i^2+\epsilon},\\
        \infd_{\Gamma,i}^r(\vp)&=\sqrt{\infGamma_{i,i}^{r,r}(\vp,\vp)-\chi\mu_i^2+\epsilon},\\
        \widehat{\infG}_{i,j}^{r,t}(\vp,\vp')
        &=\frac{\infG_{i,j}^{r,t}(\vp,\vp')-\chi\mu_i\mu_j}
            {\infd_{G,i}^r(\vp)\infd_{G,j}^t(\vp')},\\
        \widehat{\infGamma}_{i,j}^{r,t}(\vp,\vp')
        &=\frac{\infGamma_{i,j}^{r,t}(\vp,\vp')-\chi\mu_i\mu_j}
            {\infd_{\Gamma,i}^r(\vp)\infd_{\Gamma,j}^t(\vp')}.
    \end{aligned}
\]
At loop $r$, we normalize the attention inputs using $\infmG^{r-1,r-1}$ at $\infvp^{<r}$ and the FFN inputs using $\infmGamma^{r,r}$ at $\infvp^{\le r}$.
In each case, the diagonal entry for token $i$ gives its limiting second moment, from which we subtract $\mu_i^2$ to obtain the variance.
As in \cref{app:looped-transformer-limits}, these formulas hold jointly for any finite collection of histories.

The Q/K/V and projected-value coordinates are jointly centered Gaussian over all loops and arguments, with
\[
    \begin{aligned}
        &\Cov\left(Z^{\vg_{\role,i}^r}(\vp),Z^{\vg_{\role,j}^t}(\vp')\right)
        =
        \sigma_{\role}^2\widehat{\infG}_{i,j}^{r-1,t-1}(\vp,\vp'),\\
        &\Cov\left(Z^{\widetilde{\vv}_j^r}(\vp),Z^{\widetilde{\vv}_{j'}^t}(\vp')\right)
        =
        (\sigma_{\Orole}\sigma_{\Vrole})^2
        \widehat{\infG}_{j,j'}^{r-1,t-1}(\vp,\vp'),
    \end{aligned}
\]
where $\role\in\set{\Qrole,\Krole,\Vrole}$ and each vector uses its own completed history.
For $u,v\in[N]$ and $i,j\in[s]$, let $\infp_{i,j}^{u,v}(\vp)$ be the common score-process component associated with $p_{i,j}^{u,v}=n^{-1/2}(\vq_i^u)^\transpose\vk_j^v$.
The score vector $\infvp^r$ collects all pairs with $\max(u,v)=r$ in their prescribed order, retaining auxiliary scores and exact duplicate positions.
The common score process is centered Gaussian and independent of the initial row and the random row functions, with covariance
\[
    \Cov\left(\infp_{i,j}^{u,v}(\vp),\infp_{i',j'}^{u',v'}(\vp')\right)
    =\sigma_{\Qrole}^2\sigma_{\Krole}^2
    \widehat{\infG}_{i,i'}^{u-1,u'-1}(\vp,\vp')
    \widehat{\infG}_{j,j'}^{v-1,v'-1}(\vp,\vp').
\]
For $\vy=\infvp^{<r}$, we form the prior covariance blocks from the normalized score covariance above, evaluating each earlier score at its own history argument as in \cref{app:looped-transformer-limits}.
Conditioning on the preceding scores gives
\[
    \infvp^r\mid\infvp^{<r}
    \sim\fN\left(
        \infvmu_{\prole}^r(\vy),
        \infmSigma_{\prole}^r(\vy)
    \right),
\]
with the conditional mean and covariance computed from these blocks (\cref{lem:tools-adaptive-gaussian-evaluation}).
We sample the full score vector using
\[
    \infvp^r=\infvmu_{\prole}^r(\vy)+\mD_{\prole}^r(\vy)\vxi_{\prole}^r,
    \qquad
    \mD_{\prole}^r(\vy)(\mD_{\prole}^r(\vy))^\transpose=\infmSigma_{\prole}^r(\vy).
\]
Here the factor is measurable in $\vy$, and $\vxi_{\prole}^r$ is a standard Gaussian vector independent of the preceding score draws, the initial row and the Gaussian variables used to sample coordinates.
As in \cref{app:looped-transformer-limits}, the first score vector is centered but later conditional means can be nonzero.
For $N=2$, we obtain
\begin{equation}\label{eqn:looped-prenorm-transformer-two-loop-scores}
    \infvp^1=\left(\infp_t^1(\varnothing)\right)_{t=1}^{d_1},
    \qquad
    \infvp^2=\left(\infp_t^2(\infvp^1)\right)_{t=1}^{d_2}.
\end{equation}
At each loop, we extract $\infmP^r=(\infp_{i,j}^r)_{i,j\in[s]}$, where $\infp_{i,j}^r=\infp_{i,j}^{r,r}(\infvp^{<r})$, from $\infvp^r$.
For a history $\vp$, let $p_{i,j}^r$ denote its corresponding attention-score component.
We set
\[
    \infA_{i,j}^r(\vp)
    =\frac{\1_{\set{j\in I_i}}e^{p_{i,j}^r}}
            {\sum_{l\in I_i}e^{p_{i,l}^r}},
    \qquad
    Z^{\vo_i^r}(\vp)
    =\sum_{j=1}^s\infA_{i,j}^r(\vp)
                        Z^{\widetilde{\vv}_j^r}(\vp).
\]
Writing $\infmA^r(\vp)=(\infA_{i,j}^r(\vp))_{i,j\in[s]}$, the attention coordinates are centered jointly Gaussian over loops and deterministic histories, with covariance blocks
\[
    \infmSigma^{r,t}_{\Orole}(\vp,\vp')
    =(\sigma_{\Orole}\sigma_{\Vrole})^2
    \infmA^r(\vp)\widehat{\infmG}^{r-1,t-1}(\vp,\vp')
    (\infmA^t(\vp'))^\transpose.
\]
After sampling $\infvp^r$, we set $\infmA^r=\infmA^r(\infvp^{\le r})$ and complete the residual and FFN updates before sampling the scores for the next loop.

\paragraph{FFN block.}
We suppress history arguments when unambiguous.
By independence of the Gaussian families for different matrices in \cref{app:looped-transformer-limits,def:ndp-limiting-laws}, the unnormalized residual row and its moments satisfy
\[
    \begin{aligned}
        Z^{\vz_i^r}
        &=
        Z^{\vx_i^0}+\sum_{u=1}^rZ^{\vo_i^u}+\sum_{u<r}Z^{\widetilde{\vh}_i^u},\\
        \infmGamma^{r,t}
        &=
        \infmG^0+\sum_{u\le r,v\le t}\infmSigma^{u,v}_{\Orole}
        +\sum_{u<r,v<t}\infmSigma^{u,v}_{\Frole,2}.
    \end{aligned}
\]
Applying \ZMatMul to the two FFN projections, with inputs $\widehat{\vz}_i^r$ and $\phi(\vh_i^r)$, respectively, gives
\[
    \begin{aligned}
        \Cov\left(
            Z^{\vh_i^r}(\vp),Z^{\vh_j^t}(\vp')
        \right)
        &=
        \sigma_{\Frole,1}^2\widehat{\infGamma}_{i,j}^{r,t}(\vp,\vp'),\\
        \left(
            \infmSigma_{\Frole,2}^{r,t}(\vp,\vp')
        \right)_{i,j}
        &=
        \sigma_{\Frole,2}^2
        \EE\left[
            \phi(Z^{\vh_i^r}(\vp))\phi(Z^{\vh_j^t}(\vp'))
        \right].
    \end{aligned}
\]
We evaluate the expectation by quadrature or Monte Carlo under the centered joint Gaussian distribution of the two first-projection coordinates, with the displayed covariance and variances $\sigma_{\Frole,1}^2\widehat{\infGamma}_{i,i}^{r,r}(\vp,\vp)$ and $\sigma_{\Frole,1}^2\widehat{\infGamma}_{j,j}^{t,t}(\vp',\vp')$.
For attention-only normalization, we leave $\vz_i^r$ unnormalized at the FFN input and use $\widehat{\infmGamma}^{r,t}=\infmGamma^{r,t}$ there.

For each shared matrix $\mW\in\fW\setminus(\fW_{\Qrole}\sqcup\fW_{\Krole})$, write its loop-$r$ inputs and outputs as $\vu_{W,i}^r$ and $\vy_{W,i}^r=\mW\vu_{W,i}^r$.
For $W=\Vrole,\Orole,(\Frole,1),(\Frole,2)$, the input--output pairs are respectively $(\widehat{\vx}_i^{r-1},\vv_i^r)$, $(\vv_i^r,\widetilde{\vv}_i^r)$, $(\widehat{\vz}_i^r,\vh_i^r)$ and $(\widetilde{\vz}_i^r,\widetilde{\vh}_i^r)$.
Define the uncentered input-moment blocks by
\[
    \left(
        \infmG_W^{a,b}(\vp,\vp')
    \right)_{i,j}
    =
    \EE\left[
        Z^{\vu_{W,i}^a}(\vp)Z^{\vu_{W,j}^b}(\vp')
    \right].
\]
These input-moment blocks are
\[
    \begin{aligned}
        \infmG_{\Vrole}^{a,b}(\vp,\vp')
        &=\widehat{\infmG}^{a-1,b-1}(\vp,\vp'),\\
        \infmG_{\Orole}^{a,b}(\vp,\vp')
        &=\sigma_{\Vrole}^2 \widehat{\infmG}^{a-1,b-1}(\vp,\vp'),\\
        \infmG_{\Frole,1}^{a,b}(\vp,\vp')
        &=\widehat{\infmGamma}^{a,b}(\vp,\vp'),\\
        \left(\infmG_{\Frole,2}^{a,b}(\vp,\vp')\right)_{i,j}
        &=\EE\left[
            \phi\left(Z^{\vh_i^a}(\vp)\right)
            \phi\left(Z^{\vh_j^b}(\vp')\right)
        \right].
    \end{aligned}
\]
The expectation uses the joint Gaussian first-projection law specified above.
Using these input-moment blocks, we sample $(Z^{\vy_{W,i}^r})_{r,i}$ for each such $\mW$ by the Gaussian conditioning rule in \cref{app:looped-transformer-limits}.
The joint sampling across loops and history arguments follows the same recipe, with the same initial coordinates and random row-function copy at each coordinate index.
The unnormalized coordinates and their uncentered second moments satisfy
\[
    \begin{aligned}
        Z^{\vx_i^r}
        &=
        Z^{\vx_i^0}+\sum_{u=1}^r\left(Z^{\vo_i^u}+Z^{\widetilde{\vh}_i^u}\right),\\
        \infmG^{r,t}
        &=
        \infmG^0+
        \sum_{u\le r,v\le t}\left(\infmSigma^{u,v}_{\Orole}+\infmSigma^{u,v}_{\Frole,2}\right).
    \end{aligned}
\]
All sum indices start at one; empty sums vanish.
We compute the full cross-loop and cross-history blocks in increasing $\max(r,t)$: attention, unnormalized residuals and normalized moments, FFN moments, then uncentered vector moments.

\paragraph{Limiting distribution of $\vx^N$.}
The unnormalized residual sums above give
\[
    \left(Z^{\vx_i^N}\right)_{i\in[s]}\mid\infvp^{\le N}
    \sim
    \fN\left(
        \vmu,\infmG^{N,N}-\vmu\vmu^\transpose
    \right).
\]
Averaging over $\infvp^{\le N}$ gives a Gaussian mixture.

\FloatBarrier
\section{Additional Experiments}\label{app:experiments}

Transformer experiments use the setup in \cref{sec:experiments}, with the architecture changes specified below.
The attention-only comparison uses the setup in \cref{fig:attention-two-layer-full-scores}.

\paragraph{Rao--Blackwell estimation.}
For comparisons with finite widths, we use conditional Monte Carlo (Rao--Blackwellization) \citep{robert2004monte} to estimate the limiting densities, Q--Q curves and summary statistics of scores and vector coordinates.
In the experiments with matrices sampled independently across layers, the attention scores are conditionally centered Gaussian given the preceding score history.
For the Gaussian inputs used here, the coordinates of the unnormalized vectors are conditionally Gaussian given their completed score history, with the initial mean.
We draw $B=10{,}000$ independent histories from the corresponding limiting score distribution and average the conditional Gaussian densities and cumulative distribution functions (CDFs).
When the conditional mean is constant across histories, the conditional second and fourth central moments for draw $b$ are $v^{(b)}$ and $3(v^{(b)})^2$, where $v^{(b)}$ is the conditional variance.
Averaging these moments gives
\[
    \overline{v}\coloneqq\frac{1}{B}\sum_{b=1}^B v^{(b)},
    \qquad \mathrm{sd}=\sqrt{\overline{v}},
    \qquad g_2=\frac{3}{B\overline{v}^2}\sum_{b=1}^B\left(v^{(b)}-\overline{v}\right)^2.
\]
We obtain the limiting Q--Q curves by inverting the averaged CDF and standardizing its quantiles using the corresponding mean and the estimated standard deviation $\mathrm{sd}$.
For the first-layer attention scores, we use the analytic $\fN(0,1)$ density and quantiles, with $\mathrm{sd}=1$ and $g_2=0$.
For looped attention scores, we retain the history-dependent conditional means from \cref{app:looped-transformer-limits} when averaging the Gaussian densities, and use moments about the mixture mean for $\mathrm{sd}$ and $g_2$.

We evaluate the conditional moments from \cref{sec:attention-second-layer,sec:transformer-limits,app:nd-examples,app:ndp-examples} at the sampled histories, using the exact ReLU kernel for FFN updates.

\paragraph{Jensen--Shannon distance.}
In the width comparisons, we plot Gaussian kernel density estimates at finite width and the limiting densities above for scores and vector coordinates.
For empirical moments, we use Gaussian kernel density estimates for continuous laws and red arrows for limiting point masses.
For the JS comparison, we convolve both the finite empirical law and the limiting estimate with the same Gaussian kernel.
We use bandwidth $h=0.9\,\mathrm{sd}_{\infty}B^{-1/5}$, where $\mathrm{sd}_{\infty}$ is the estimated limiting standard deviation for the chosen statistic, token and layer or loop.
We use the same bandwidth at all widths.
When the limiting law is a point mass, we use the corresponding finite-width standard deviation at $n=32$ in place of $\mathrm{sd}_{\infty}$.
For the resulting densities $f,g$ and $m=(f+g)/2$, we compute the Jensen--Shannon distance
\[
    d_{\mathrm{JS}}(f,g)
    \coloneqq\left[\frac{1}{2}\int_{\RR}f(x)\log\frac{f(x)}{m(x)}\,dx
    +\frac{1}{2}\int_{\RR}g(x)\log\frac{g(x)}{m(x)}\,dx\right]^{1/2}.
\]
We use natural logarithms and integrate over the full numerical range, including the tails outside the displayed density range.

\subsection{Causal masking}\label{app:experiments-causal-masking}

\begin{figure*}[!htbp]
    \centering
    \includegraphics[width=0.7\linewidth]{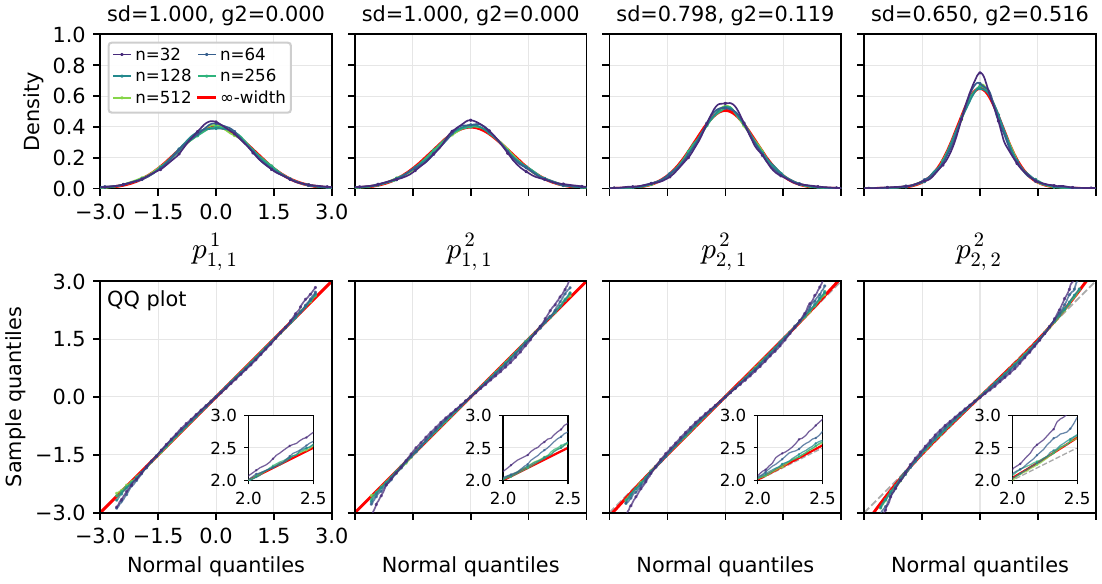}
    \caption{
        \textbf{Causal attention.}
        With mask $I_i=[i]$, columns show the indicated attention scores, with densities above and standardized Gaussian Q--Q plots below.
    }
    \label{fig:attention-two-layer-causal-scores}
\end{figure*}

\paragraph{Attention with causal mask.}
Causal masking breaks the second-layer score symmetry present under full attention (\cref{fig:attention-two-layer-full-scores,fig:attention-two-layer-causal-scores}).
The conditional law in \cref{sec:attention-second-layer} gives $\infp_{1,1}^2\sim\fN(0,1)$ since $\infG_{1,1}^1=1$, while the other second-layer scores have random conditional variances and positive excess kurtosis.

\begin{figure*}[!htbp]
    \centering
    \includegraphics[width=1.0\linewidth]{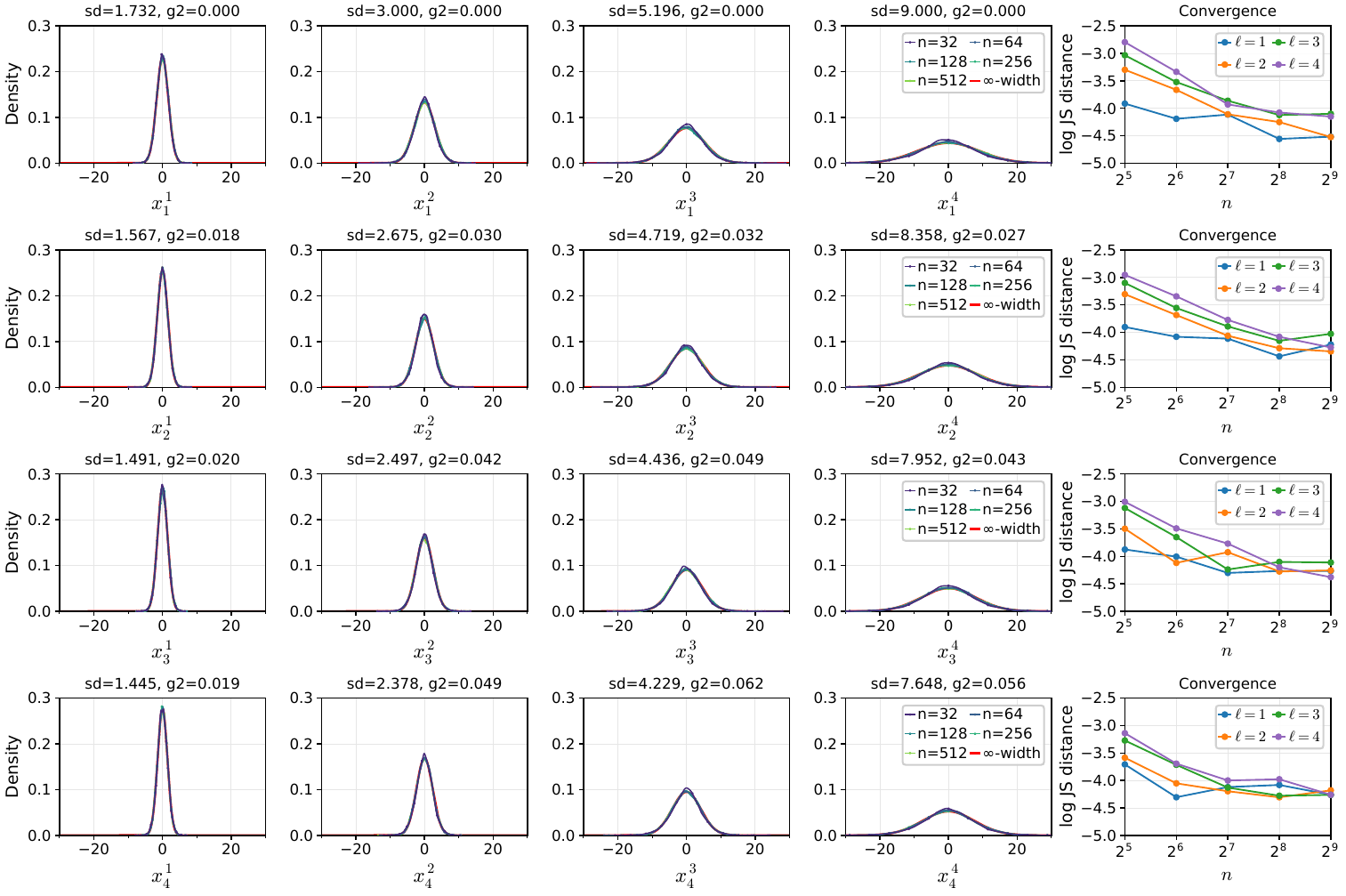}
    \caption{
        \textbf{Causal-attention Transformers.}
        With mask $I_i=[i]$, rows correspond to tokens $i=1,\dots,4$; the first four columns show densities of $x_{i,1}^{\ell}=(\vx_i^\ell)_1$ at layers $\ell=1,\dots,4$.
        The last column shows the natural logarithm of the JS distance against $n$, with one curve per layer.
    }
    \label{fig:transformer-causal-attention-coordinates}
\end{figure*}

\paragraph{Transformers with causal mask.}
Causal masking breaks the token symmetry present under full attention (\cref{fig:transformer-full-attention-coordinates,fig:transformer-causal-attention-coordinates}).
With the experimental initialization and ReLU FFNs, the first token attends only to itself, and the residual updates in \cref{sec:transformer-limits} give $\infG_{1,1}^\ell=3^\ell$ and $Z^{\vx_1^\ell}\sim\fN(0,3^\ell)$.
Later tokens retain random conditional variances and small positive excess kurtosis.

\FloatBarrier

\subsection{Looped Transformers}\label{app:experiments-looped-transformers}

\begin{figure*}[!htbp]
    \centering
    \includegraphics[width=\linewidth]{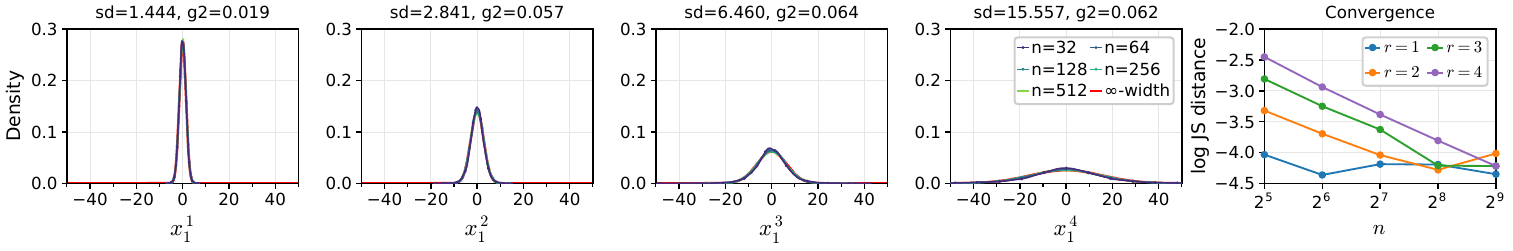}
    \caption{
        \textbf{Full-attention looped Transformers.}
        One block is repeated for $N=4$ loops, indexed by $r$, with all six matrices shared.
    }
    \label{fig:looped-transformer-full-attention-coordinates}
\end{figure*}

\begin{figure*}[!htbp]
    \centering
    \includegraphics[width=\linewidth]{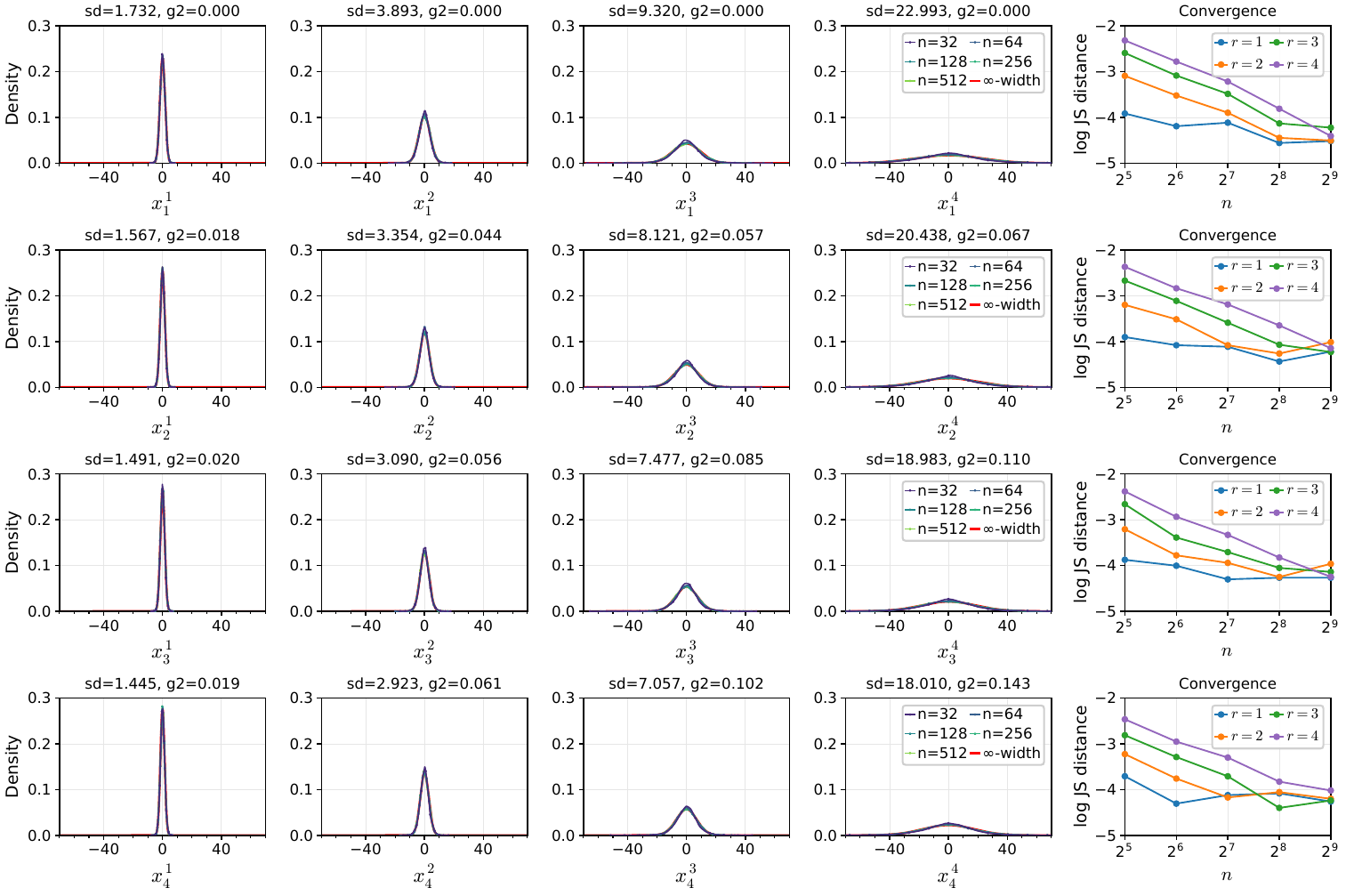}
    \caption{
        \textbf{Causal-attention looped Transformers.}
        One shared block is repeated for four loops with mask $I_i=[i]$; rows correspond to tokens $i=1,\dots,4$.
    }
    \label{fig:looped-transformer-causal-attention-coordinates}
\end{figure*}

With full attention, the first loop has the same limiting coordinate distribution as the first independent layer, but later loops give broader distributions in \cref{fig:looped-transformer-full-attention-coordinates,fig:transformer-full-attention-coordinates}.
We observe a similar difference for the fourth-step score in \cref{fig:transformer-independent-and-looped-scores}.
With causal attention, the first token remains Gaussian and has larger variance in later loops than in the corresponding independent layers (\cref{fig:looped-transformer-causal-attention-coordinates,fig:transformer-causal-attention-coordinates}).

\FloatBarrier

\subsection{Multi-head and grouped-query attention}\label{app:experiments-mha-gqa}

\begin{figure*}[!htbp]
    \centering
    \includegraphics[width=\linewidth]{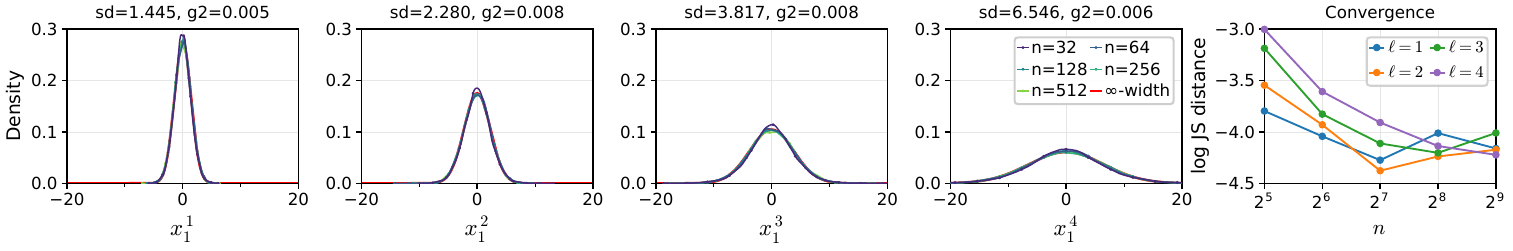}
    \caption{
        \textbf{Multi-head Transformers.}
        Attention uses $H=4$ heads, each of width $n_H=n/4$, at total embedding width $n$.
    }
    \label{fig:mha-transformer-coordinates}
\end{figure*}

\begin{figure*}[!htbp]
    \centering
    \includegraphics[width=\linewidth]{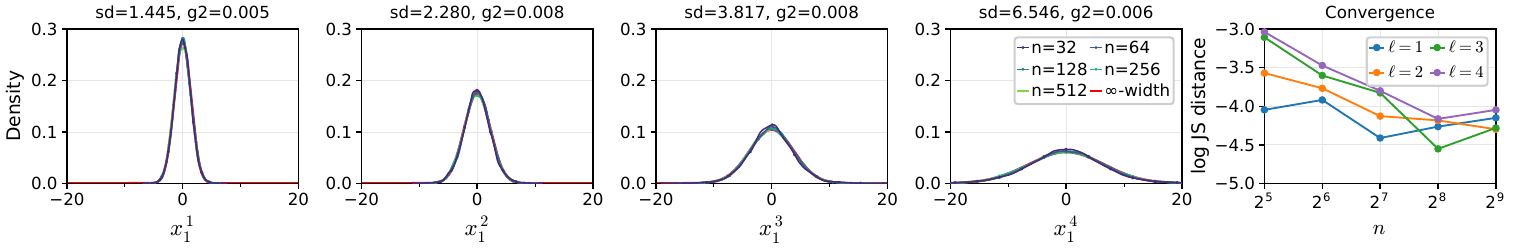}
    \caption{
        \textbf{Grouped-query Transformers.}
        The $H=4$ query heads use $G=2$ key/value groups, sharing K/V maps within pairs $\set{1,2}$ and $\set{3,4}$.
    }
    \label{fig:gqa-transformer-coordinates}
\end{figure*}

We compare the four-head model in \cref{fig:mha-transformer-coordinates} with the single-head model in \cref{fig:transformer-full-attention-coordinates}.
The estimated limiting standard deviations are similar, while the four-head model has smaller positive excess kurtosis.
The positive excess kurtosis reflects the remaining randomness of the conditional coordinate variances.
For the Gaussian initialization used here, with matrices sampled independently across layers, the limiting coordinate marginals plotted for GQA in \cref{fig:gqa-transformer-coordinates} agree with those for MHA.
Independent query and output projections preserve the same marginal coordinate update under K/V sharing (see the GQA extension in \cref{app:multi-head-attention-limits}).

\FloatBarrier

\subsection{Pre-Norm Transformers}\label{app:experiments-prenorm}
\begin{figure*}[!htbp]
    \centering
    \includegraphics[width=\linewidth]{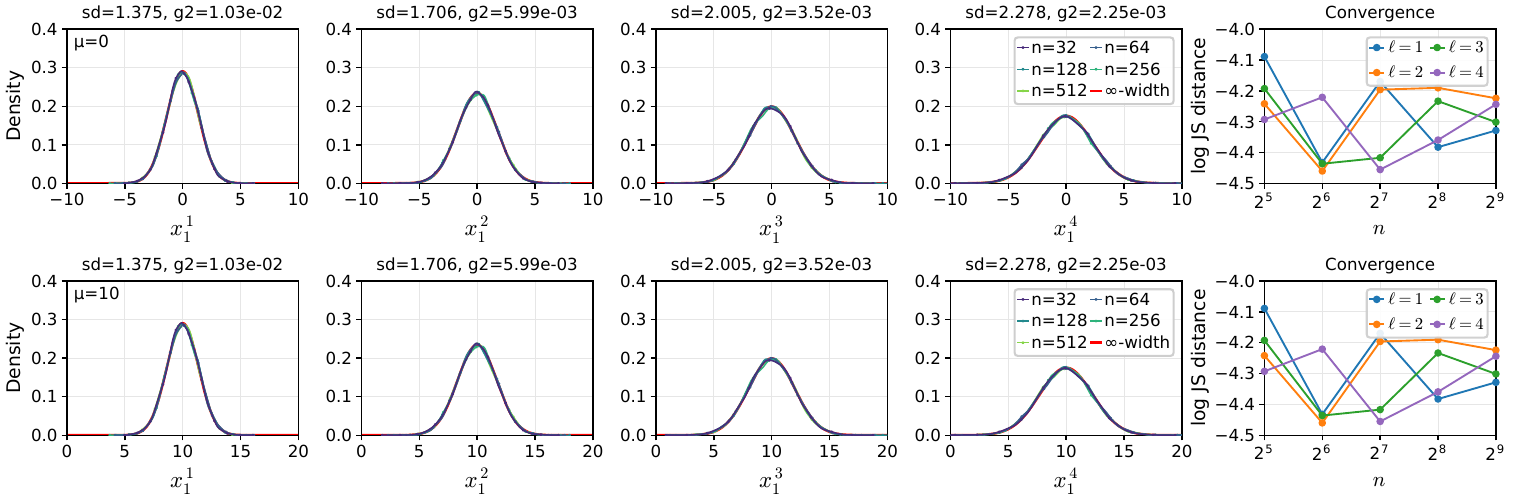}
    \caption{
        \textbf{Transformers with Pre-LayerNorm.}
        LayerNorm is applied at the attention and FFN branch inputs with $\epsilon=10^{-5}$; rows correspond to initial means $\mu=0,10$.
    }
    \label{fig:prenorm-transformer-layernorm-coordinates}
\end{figure*}

\begin{figure*}[!htbp]
    \centering
    \includegraphics[width=\linewidth]{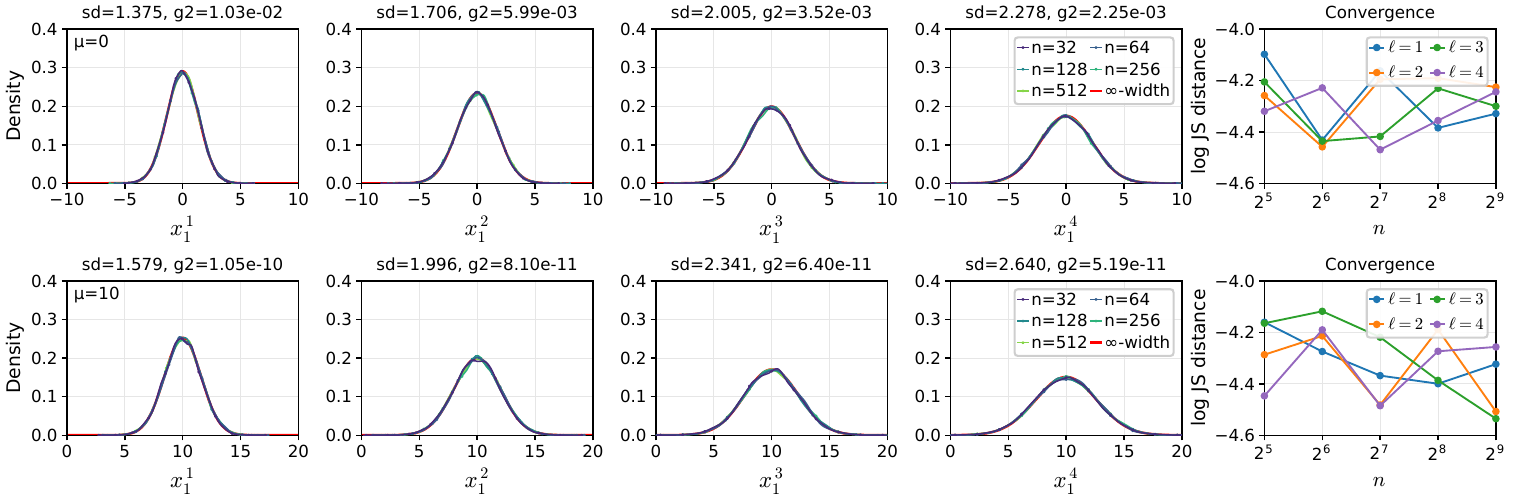}
    \caption{
        \textbf{Transformers with Pre-RMSNorm.}
        RMSNorm is applied at the attention and FFN branch inputs with $\epsilon=10^{-6}$; rows correspond to initial means $\mu=0,10$.
    }
    \label{fig:prenorm-transformer-rmsnorm-coordinates}
\end{figure*}

We use the Pre-Norm model in \cref{app:prenorm-transformer-limits}, with i.i.d.\ $\fN(\mu,1)$ initial coordinates for $\mu=0,10$.
For zero-mean inputs, the limiting LayerNorm and RMSNorm maps in \cref{eqn:layernorm-rmsnorm-coordinate-limits} coincide for equal $\epsilon$; their limiting curves nearly agree at the small, unequal values used here (\cref{fig:prenorm-transformer-layernorm-coordinates,fig:prenorm-transformer-rmsnorm-coordinates}).
LayerNorm removes the initial mean shift from the branch inputs, while the unnormalized residual stream retains it, translating the coordinate distributions without changing their shape (\cref{fig:prenorm-transformer-layernorm-coordinates}).
At $\mu=10$, the limiting coordinate marginals with RMSNorm are nearly Gaussian (\cref{fig:prenorm-transformer-rmsnorm-coordinates}).
One possible explanation is that the scores differ little across keys: Softmax cancels any common shift, so small score differences give nearly uniform weights and may reduce fluctuations in the conditional variance.

\begin{figure*}[!htbp]
    \centering
    \includegraphics[width=\linewidth]{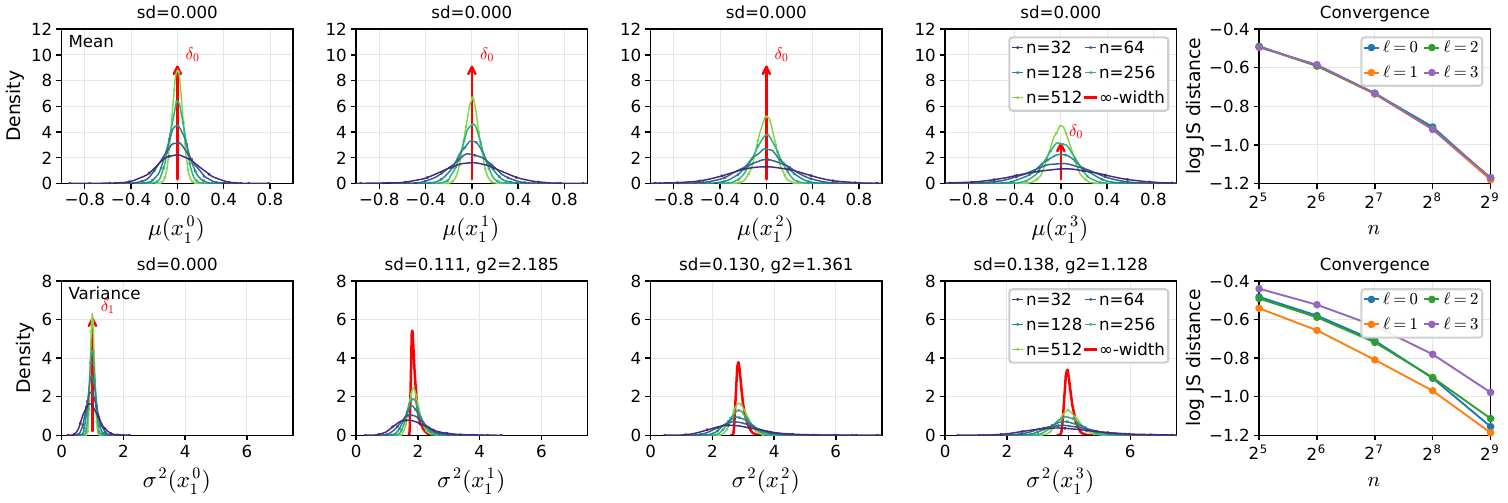}
    \caption{
        \textbf{Empirical moments before LayerNorm.}
        Rows show $\mu(\vx_1^\ell)$ and $\sigma^2(\vx_1^\ell)$ for $\ell=0,\dots,3$; red arrows mark limiting point masses.
        For each statistic and depth, we use the same Gaussian kernel for both laws and all widths when computing the log JS distances in the last column.
    }
    \label{fig:prenorm-transformer-layernorm-input-moments}
\end{figure*}

For zero-mean inputs, \cref{fig:prenorm-transformer-layernorm-input-moments} shows the empirical mean and variance before LayerNorm at depths $\ell=0,\dots,3$.
The mean concentrates at zero and the initial variance at one, while the variances at later depths remain random.
The randomness observed without normalization in \cref{fig:transformer-final-layer-empirical-moments} therefore also persists in the unnormalized residual stream with LayerNorm.

\begin{figure*}[!htbp]
    \centering
    \includegraphics[width=\linewidth]{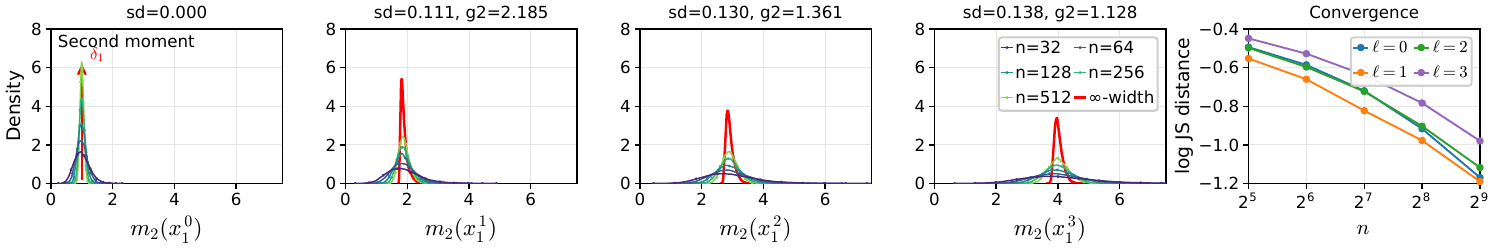}
    \caption{
        \textbf{Empirical second moments before RMSNorm.}
        The first four panels show $m_2(\vx_1^\ell)$ for $\ell=0,\dots,3$, with a red arrow for the initial limiting point mass $\delta_1$.
        The last panel shows the log JS distance against $n$ for each depth.
    }
    \label{fig:prenorm-transformer-rmsnorm-input-second-moments}
\end{figure*}

For RMSNorm with zero-mean inputs, we also track the uncentered empirical second moment $m_2(\vx_1^\ell)$ before attention normalization in \cref{fig:prenorm-transformer-rmsnorm-input-second-moments}.
The initial moment concentrates at one, while the later limiting distributions of $\infG_{1,1}^\ell$ are nondegenerate (\cref{fig:prenorm-transformer-rmsnorm-input-second-moments}).
Thus the empirical moments used by both normalization schemes can retain randomness at infinite width.

\FloatBarrier

\FloatBarrier
\section{Mathematical Tools}\label{app:tools}
We collect tools for uniform averaging, Gaussian conditioning, score limits and uniform control of random functions.
We use them in the proof of \cref{thm:ndp-master,thm:nd-master} to establish convergence at deterministic arguments and then evaluate the resulting functions at random histories.

\subsection{Basics}\label{app:tools-basics}

A family of Borel probability measures $(\mu_i)_{i\in I}$ on a metric space $S$ is uniformly tight if for every $\epsilon>0$ there is a compact $K\subseteq S$ with $\sup_{i\in I}\mu_i(S\setminus K)<\epsilon$.
We use the same definition for a single measure and call a family of random elements tight if its laws are uniformly tight.
For random vectors $\vx_i\in\RR^k$, this is equivalent to
\[
    \lim_{M\to\infty}\sup_{i\in I}\PP(\norm*{\vx_i}>M)=0.
\]

\begin{lemma}[Prokhorov's theorem {\citep[Theorem~2.4]{vandervaart1998}}]\label{lem:tools-prokhorov}
    Let $(\vx_n)_{n\ge1}$ be random vectors in $\RR^k$.
    \begin{enumerate}[label=(\roman*)]
        \item If $\vx_n\dto \vx$ for some random vector $\vx$, then $\set{\vx_n:n\ge1}$ is uniformly tight.
        \item If $\set{\vx_n:n\ge1}$ is uniformly tight, then there are a subsequence $(\vx_{n_j})_{j\ge1}$ and a random vector $\vx$ such that $\vx_{n_j}\dto \vx$ as $j\to\infty$.
    \end{enumerate}
\end{lemma}

\begin{lemma}[Arzel\`a--Ascoli theorem {\citep[Theorem~2.4.7]{dudley2002}}]\label{lem:tools-arzela-ascoli}
    Let $K$ be a compact metric space and let $C(K)$ denote the real-valued continuous functions on $K$, with supremum metric
    \[
        d_{\sup}(f,g)\coloneqq\sup_{x\in K}|f(x)-g(x)|.
    \]
    A family $\fF\subseteq C(K)$ is totally bounded under $d_{\sup}$ if and only if it is uniformly bounded and equicontinuous.
    Such a family is also uniformly equicontinuous.
\end{lemma}

\begin{lemma}[Slutsky's theorem {\citep[Lemma~2.8]{vandervaart1998}}]\label{lem:tools-slutsky}
    Let $(S,d_S)$ and $(T,d_T)$ be complete separable metric spaces.
    Suppose $X_n,X$ are $S$-valued Borel measurable random elements and $Y_n$ are $T$-valued Borel measurable random elements.
    If $X_n\dto X$ and $Y_n\pto y$ for a deterministic $y\in T$, then
    \[
        (X_n,Y_n)\dto(X,y).
    \]
    For a deterministic limit $y$, the conditions $Y_n\dto y$ and $Y_n\pto y$ are equivalent.
    Moreover, if $\widetilde{X}_n$ are $S$-valued Borel measurable random elements with $d_S(X_n,\widetilde{X}_n)\pto0$, then $X_n\dto X$ implies $\widetilde{X}_n\dto X$.
\end{lemma}

\begin{lemma}[Continuous mapping theorem {\citep[Theorem~2.3]{vandervaart1998}}]\label{lem:tools-continuous-mapping}
    Let $S$ and $T$ be complete separable metric spaces, and let $X_n,X$ be $S$-valued Borel measurable random elements.
    Suppose $g:S\to T$ is Borel measurable and continuous at every point of a Borel set $C\subseteq S$ with $\PP(X\in C)=1$.
    \begin{enumerate}[label=(\roman*)]
        \item If $X_n\dto X$, then $g(X_n)\dto g(X)$.
        \item If $X_n\pto X$, then $g(X_n)\pto g(X)$.
        \item If $X_n\asto X$, then $g(X_n)\asto g(X)$.
    \end{enumerate}
    For the last two implications, $X_n$ and $X$ are defined on a common probability space.
\end{lemma}

\begin{lemma}[Portmanteau lemma {\citep[Lemma~2.2]{vandervaart1998}}]\label{lem:tools-portmanteau}
    Let $X_n,X$ be Borel measurable random elements in a complete separable metric space $S$.
    The following statements are equivalent.
    \begin{enumerate}[label=(\roman*)]
        \item $X_n\dto X$.
        \item $\EE[f(X_n)]\to\EE[f(X)]$ for every bounded continuous function $f:S\to\RR$.
        \item $\EE[f(X_n)]\to\EE[f(X)]$ for every bounded Lipschitz function $f:S\to\RR$.
        \item For every nonnegative continuous function $f:S\to[0,\infty)$,
        \[
            \EE[f(X)]
            \le\liminf_{n\to\infty}\EE[f(X_n)].
        \]
    \end{enumerate}
\end{lemma}

\subsection{Uniform law of large numbers}\label{app:tools-uniform-lln}
For $\vu,\vv\in\RR^n$ and $1\le r<\infty$, we use the width-averaged inner product and norm
\[
    \langle\vu,\vv\rangle_{\avg}\coloneqq\frac{1}{n}\vu^\transpose\vv,
    \qquad
    \norm*{\vu}_{r,\avg}\coloneqq
    \left(\frac{1}{n}\sum_{\alpha=1}^n|u_\alpha|^r\right)^{1/r}.
\]
For $\mU\in\RR^{n\times k}$, we use the corresponding row norm
\[
    \norm*{\mU}_{r,\avg}\coloneqq
    \left(\frac{1}{n}\sum_{\alpha=1}^n
    \norm*{\mU_{\alpha,:}}_2^r\right)^{1/r}.
\]
The subscript $\avg$ denotes averaging over the $n$ coordinates or rows, so $\norm{\mU}_{2,\avg}=n^{-1/2}\norm{\mU}_{\mathrm{F}}$.
For $r>0$ and a random element $Y$ in a normed space $E$, we write $\norm{Y}_{L^r}=(\EE[\norm{Y}_E^r])^{1/r}$; for random matrices we use the Frobenius norm on $E$.

By \cref{lem:pseudo-lipschitz-calculus}, finite sums, products and compositions of the program maps are pseudo-Lipschitz of finite order with polynomial envelopes.
Gaussian vectors have moments of all orders, so these envelopes allow us to average uniformly over compact parameter sets.
\begin{lemma}\label{lem:tools-uniform-pseudo-lipschitz-averaging}
    Let $\vu\in\RR^d$ be a Gaussian vector.
    For each $n$, let $\vu_1(n),\dots,\vu_n(n)$ be i.i.d.\ copies of $\vu$.
    For a pseudo-Lipschitz map $F:\RR^d\times\RR^p\to\RR$, set $m(\ve)=\EE_{\vu}[F(\vu;\ve)]$.
    Then for every compact $K\subset\RR^p$,
    \begin{equation}\label{eqn:tools-uniform-empirical-averaging}
        \sup_{\ve \in K}\left| \frac{1}{n}\sum_{\alpha=1}^{n} F(\vu_\alpha(n); \ve)
        -m(\ve) \right| \pto 0.
    \end{equation}
    The same averaging error converges to zero at every tight sequence of random parameters $\ve(n)\in\RR^p$, without requiring independence between $\ve(n)$ and the row array:
    \[
        \frac{1}{n}\sum_{\alpha=1}^nF(\vu_\alpha(n);\ve(n))-m(\ve(n))\pto0.
    \]
\end{lemma}
\begin{proof}
    For $\delta>0$, we choose a finite $\delta$-net $K_\delta\subset K$ and write $D(\ve;n)\coloneqq\frac{1}{n}\sum_{\alpha=1}^{n}F(\vu_\alpha(n);\ve)-m(\ve)$.
    Gaussian moments make the pseudo-Lipschitz envelope square-integrable, so Chebyshev's inequality and a finite union bound show that the maximum empirical error on $K_\delta$ converges to zero in probability.
    For $\ve,\ve'\in K$ with $\norm{\ve-\ve'}\le\delta$, pseudo-Lipschitz regularity gives, for some finite $d_0$,
    \[
        \left|D(\ve;n)-D(\ve';n)\right|
        \le C_K\delta\left[
        n^{-1}\sum_\alpha(1+\norm*{\vu_\alpha(n)}^{d_0})
        +\EE[1+\norm*{\vu}^{d_0}]
        \right].
    \]
    The $\delta$-net and Markov's inequality give, for every $\tau>0$,
    \[
        \PP\left(\sup_{\ve\in K}|D(\ve;n)|>\tau\right)
        \le \PP\left(\max_{\ve\in K_\delta}|D(\ve;n)|>\frac{\tau}{2}\right)
        +\frac{4C_K\delta}{\tau}\EE[1+\norm*{\vu}^{d_0}].
    \]
    We first let $n\to\infty$ at fixed $\delta$ and then let $\delta\downarrow0$, which proves \cref{eqn:tools-uniform-empirical-averaging}.

    For every $\zeta>0$, tightness of the random sequence $(\ve(n))$ gives a compact $K$ and $n_0$ with $\sup_{n\ge n_0}\PP(\ve(n)\notin K)\le\zeta$.
    For every $\tau>0$,
    \[
        \PP\left(|D(\ve(n);n)|>\tau\right)
        \le \PP\!\left(\sup_{\ve\in K}|D(\ve;n)|>\tau\right)
        +\PP(\ve(n)\notin K).
    \]
    The first term vanishes by \cref{eqn:tools-uniform-empirical-averaging}; taking $\limsup_{n\to\infty}$ and then $\zeta\downarrow0$ proves the second claim.
\end{proof}

\subsection{Gaussian conditioning tricks}\label{app:tools-gaussian-conditioning}
We first recall the Gaussian conditioning formula for possibly singular covariance matrices and then apply it to predictable matrix queries.
\begin{lemma}\label{lem:tools-singular-gaussian-conditioning}
    We let $(\vx,\vy)$ be a finite-dimensional jointly Gaussian pair, with possibly singular $\Cov(\vy)$, and define
    \[
        \ve = \vx-\EE[\vx]-\Cov(\vx,\vy)\Cov(\vy)^\pinv(\vy-\EE[\vy]).
    \]
    Then $\ve$ is independent of $\vy$, with
    \[
        \Cov(\ve)=\Cov(\vx)-\Cov(\vx,\vy)\Cov(\vy)^\pinv\Cov(\vy,\vx).
    \]
    If $\fG$ is a sigma-field and the regular conditional distribution $\Law\left((\vx,\vy)\given\fG\right)$ is almost surely jointly Gaussian, define
    \[
        \ve_{\fG}
        = \vx-\EE[\vx\given\fG]
        -\Cov\left(\vx,\vy\given\fG\right)\Cov\left(\vy\given\fG\right)^\pinv
        (\vy-\EE[\vy\given\fG]).
    \]
    Then $\ve_{\fG}$ and $\vy$ are conditionally independent given $\fG$, with
    \[
        \Cov\left(\ve_{\fG}\given\fG\right)
        =\Cov\left(\vx\given\fG\right)
        -\Cov\left(\vx,\vy\given\fG\right)\Cov\left(\vy\given\fG\right)^\pinv
        \Cov\left(\vy,\vx\given\fG\right).
    \]
\end{lemma}

\begin{proof}
    We write $\mSigma_{XX}=\Cov(\vx)$, $\mSigma_{XY}=\Cov(\vx,\vy)$, $\mSigma_{YX}=\mSigma_{XY}^\transpose$, and $\mSigma_{YY}=\Cov(\vy)$, and set $\mPi_Y=\mSigma_{YY}^\pinv\mSigma_{YY}$.
    For $\vb\in\ker\mSigma_{YY}$, zero variance gives $\vb^\transpose(\vy-\EE[\vy])=0$ almost surely, hence $\mSigma_{XY}\vb=\Cov(\vx,\vb^\transpose\vy)=\vzero$.
    Since $\mSigma_{YY}$ is symmetric positive semidefinite, $\mI-\mPi_Y$ projects orthogonally onto $\ker\mSigma_{YY}$; thus $\mSigma_{XY}\mPi_Y=\mSigma_{XY}$ and
    \[
        \Cov(\ve,\vy)=\mSigma_{XY}-\mSigma_{XY}\mSigma_{YY}^\pinv\mSigma_{YY}
        =\mSigma_{XY}(\mI-\mPi_Y)=\mzero.
    \]
    Thus $\ve$ and $\vy$ are independent by joint Gaussianity.
    Using $\mSigma_{XY}\mSigma_{YY}^\pinv\mSigma_{YY}=\mSigma_{XY}$, we compute
    \[
        \Cov(\ve)=\mSigma_{XX}-\mSigma_{XY}\mSigma_{YY}^\pinv\mSigma_{YX}.
    \]

    The conditional covariance matrices are $\fG$-measurable, and the Borel pseudoinverse map preserves this measurability.
    Almost surely, we apply the same argument under the jointly Gaussian conditional distribution of $(\vx,\vy)$ given $\fG$, obtaining the conditional covariance identity and zero cross-covariance, hence conditional independence.
\end{proof}

We treat the scalar inputs and score history as parameters when analyzing matrix queries.
After $t$ single-column queries, let $\fF_t$ be the sigma-field generated by the initial vector array, independently sampled auxiliary Gaussian inputs, and the exposed query inputs and outputs.
We call the next query $\mW\vx$ predictable when $\vx$ is $\fF_t$-measurable.
Coordinatewise computations, \MomentDot outputs and scores are functions of these data and add no matrix information.

For a batch of queries, all input columns are constructed before any output in that batch is exposed.
We expose its columns sequentially in a prescribed order; computations depending on those outputs belong to later batches.

\begin{lemma}\label{lem:tools-predictable-query-posterior}
    Consider the predictable queries above under \cref{stp:nd-initialization}.
    For each $\mW$, let $\mH_W\in\RR^{n\times d_W(t)}$ have as columns the $d_W(t)$ inputs to $\mW$ through time $t$, and let $\mY_W=\mW\mH_W$.
    Conditional on $\fF_t$, the matrices are independent and have the representation
    \begin{equation}\label{eqn:tools-matrix-posterior-decomposition}
        \mW=\mM_W+\widetilde{\mW}\mPi_W,
        \qquad \mM_W=\mY_W\mH_W^\pinv,
        \qquad \mPi_W=\mI-\mH_W\mH_W^\pinv,
    \end{equation}
    where the $\widetilde{\mW}$ are conditionally independent with i.i.d.\ $\fN(0,\sigma_W^2/n)$ entries given $\fF_t$.
    For the next $\fF_t$-measurable input $\vx$ to $\mW$,
    \begin{equation}\label{eqn:tools-predictable-query-law}
        \begin{aligned}
            \mW\vx &= \mM_W\vx + \ve, \\
            \ve\given\fF_t &\sim \fN(\vzero, \tau^2 \mI), \qquad
            \tau^2 = \sigma_W^2\norm*{\mPi_W\vx}_{2,\avg}^2.
        \end{aligned}
    \end{equation}
    Both identities hold for singular query matrices and inputs depending on earlier outputs of the same matrix.
\end{lemma}

\begin{proof}
    We induct on $t$.
    At $t=0$, the matrices are mutually independent and independent of the initial data, giving \cref{eqn:tools-matrix-posterior-decomposition} with $(\mM_W,\mPi_W)=(\mzero,\mI)$.
    Assuming the decomposition at time $t$, we condition on $\fF_t$, set $\vv=\mPi_W\vx$, and split, when $\vv\neq\vzero$,
    \begin{equation}\label{eqn:tools-gaussian-residual-splitting}
        \widetilde{\mW} \mPi_W
        = (\widetilde{\mW}\vv) \frac{\vv^\transpose}{\norm*{\vv}_2^2}
        +\widetilde{\mW}\left(\mPi_W - \frac{\vv\vv^\transpose}{\norm*{\vv}_2^2}\right).
    \end{equation}
    Conditionally on $\fF_t$, the two matrix terms on the right-hand side are jointly Gaussian with zero cross-covariance, hence independent.
    Exposing $\mW\vx$ makes the first $\fF_{t+1}$-measurable; given this updated exposure, the second matrix term is centered Gaussian with row covariance $(\sigma_W^2/n)\mPi'_W$.
    For the augmented query and output matrices $\mH'_W=[\mH_W\mid\vx]$ and $\mY'_W=[\mY_W\mid\mW\vx]$, we set
    \[
        \begin{aligned}
            \mPi'_W &= \mPi_W-\frac{\vv\vv^\transpose}{\norm*{\vv}_2^2},\\
            \mM'_W &= \mM_W+(\mW\vx-\mM_W\vx)
            \frac{\vv^\transpose}{\norm*{\vv}_2^2}.
        \end{aligned}
    \]
    Here $\mM'_W\mH'_W=\mY'_W$ and $\mM'_W$ vanishes on $\range(\mH'_W)^\perp$; hence the Moore--Penrose characterization gives $\mM'_W=\mY'_W(\mH'_W)^\pinv$ and $\mPi'_W=\mI-\mH'_W(\mH'_W)^\pinv$.
    Because $\mPi'_W$ is an orthogonal projector, the remaining term has the required representation $\widetilde{\mW}'\mPi'_W$, where, conditionally on $\fF_{t+1}$, $\widetilde{\mW}'$ has i.i.d.\ $\fN(0,\sigma_W^2/n)$ entries and is independent of the residuals for the other matrices.

    If $\vv=\vzero$ (equivalently, $\vx\in\range(\mH_W)$), the dependent column leaves the represented map and projector unchanged, with $\mY'_W(\mH'_W)^\pinv=\mM_W$ and zero residual in \cref{eqn:tools-predictable-query-law}.
    In either case, the observation depends only on $\mW$ given $\fF_t$, so the conditional distributions of the other matrices remain unchanged.
    The updates are Borel measurable, and each \MomentDot or \DotScore output is measurable with respect to the information already available when it is computed.
    This proves \cref{eqn:tools-matrix-posterior-decomposition} at time $t+1$.
    Applying the decomposition to $\vx$ gives \cref{eqn:tools-predictable-query-law}.
\end{proof}

We represent matrix outputs using independent standard Gaussian variables and coefficient vectors whose Gram matrix is determined by the input Gram matrix.

\begin{lemma}\label{lem:tools-matmul-gram-representation}
    For each matrix $\mW$, we enumerate its input columns as $\vx_W^{(1)},\dots,\vx_W^{(d_W)}$ in query order and set $\mH_W=[\vx_W^{(1)},\dots,\vx_W^{(d_W)}]$ and $\vg_W^{(t)}=\mW\vx_W^{(t)}$.
    We write $g_{W,\alpha}^{(t)}=(\vg_W^{(t)})_\alpha$.
    On an enlarged probability space, we can construct a lower-triangular matrix $\mL_W\in\RR^{d_W\times d_W}$ with nonnegative diagonal and standard Gaussian variables $\xi_{W,\beta,\alpha}$.
    We write $\vl_{W,\vx_W^{(t)}}\in\RR^{1\times d_W}$ for the $t$-th row of $\mL_W$.
    These objects satisfy
    \begin{equation}\label{eqn:tools-matmul-gram-representation}
        g_{W,\alpha}^{(t)} = \sum_{\beta=1}^{d_W}(\vl_{W,\vx_W^{(t)}})_\beta\,\xi_{W,\beta,\alpha}, \qquad
        \mL_{W} \mL_{W}^\transpose = \sigma_W^2 \mH_{W}^\transpose \mH_{W} / n.
    \end{equation}
    The variables $\xi_{W,\beta,\alpha}$ are i.i.d.\ across matrices, components and coordinate indices, and are independent of the initial array.
    For the queries completed so far with this matrix, we use the leading square coefficient block and pad its rows with zeros to the length of the complete query list.
    For two inputs $\vx$ and $\vy$ queried with the same matrix $\mW$ in the combined execution, let $\vl_{W,\vx}$ and $\vl_{W,\vy}$ denote the corresponding padded coefficient rows.
    They satisfy
    \begin{equation}\label{eqn:tools-matmul-coefficient-norms}
        \norm*{\vl_{W,\vx}-\vl_{W,\vy}}_2=\sigma_W\norm*{\vx-\vy}_{2,\avg},
        \qquad
        \norm*{\vl_{W,\vx}}_2=\sigma_W\norm*{\vx}_{2,\avg}.
    \end{equation}
\end{lemma}

\begin{proof}
    We induct over the query order.
    For a new query $\mW\vx$, let $\mH,\mY,\mL$ be the input, output, and coefficient matrices for the $d$ preceding columns, and set
    \[
        \begin{aligned}
            \mG_{\mathrm{in}} &= \mH^\transpose \mH / n,
            &\vc &= \mH^\transpose \vx / n,\\
            \vbeta &= \mG_{\mathrm{in}}^\pinv \vc,
            &\tau^2 &= \sigma_W^2(\norm*{\vx}_{2,\avg}^2 - \vc^\transpose \mG_{\mathrm{in}}^\pinv \vc)\ge0.
        \end{aligned}
    \]
    With $\mPi_W=\mI-\mH\mH^\pinv$ and $\mH^\pinv\vx=\mG_{\mathrm{in}}^\pinv\vc$, \cref{eqn:tools-predictable-query-law} gives $\mW\vx=\mY\vbeta+\ve$, where $\ve\mid\fF_t\sim\fN(\vzero,\tau^2\mI)$ and $\tau=\sigma_W\norm{\mPi_W\vx}_{2,\avg}\ge0$.
    We take $\vxi_{\mathrm{new}}=\ve/\tau$ when $\tau>0$ and otherwise adjoin a standard-Gaussian vector independent of the execution and all preceding auxiliaries.
    Thus $\vxi_{\mathrm{new}}$ is standard Gaussian and independent of the augmented past, and
    \[
        \begin{aligned}
            \mW\vx &= \mY\vbeta+\tau\vxi_{\mathrm{new}},\\
            \vl_{\mathrm{new}} &= (\vbeta^\transpose\mL,\tau)\in\RR^{1\times(d+1)}.
        \end{aligned}
    \]
    If $\vb\in\ker\mG_{\mathrm{in}}$, then $\mH\vb=\vzero$ and $\vb^\transpose\vc=0$, so $\vc\in\range\mG_{\mathrm{in}}$ and $\mG_{\mathrm{in}}\mG_{\mathrm{in}}^\pinv\vc=\vc$.
    Using the induction hypothesis in \cref{eqn:tools-matmul-gram-representation}, we obtain
    \[
        \begin{aligned}
            \mL\mL^\transpose\vbeta
            &=\sigma_W^2\mG_{\mathrm{in}}\mG_{\mathrm{in}}^\pinv\vc=\sigma_W^2\vc,\\
            \norm*{\vl_{\mathrm{new}}}_2^2
            &=\vbeta^\transpose\mL\mL^\transpose\vbeta+\tau^2
            =\sigma_W^2\norm*{\vx}_{2,\avg}^2.
        \end{aligned}
    \]
    These are precisely the new entries of the Gram matrix in \cref{eqn:tools-matmul-gram-representation}, which proves the induction step.
    For any two inputs $\vx,\vy$ to $\mW$, the corresponding entry gives $\vl_{W,\vx}\vl_{W,\vy}^\transpose=\sigma_W^2\langle\vx,\vy\rangle_{\avg}$ after padding the rows with zeros.
    By linearity, $\vl_{W,\vx}-\vl_{W,\vy}$ represents $\mW(\vx-\vy)$, and
    \[
        \norm*{\vl_{W,\vx}-\vl_{W,\vy}}_2^2
        =\sigma_W^2\left(\norm*{\vx}_{2,\avg}^2
        -2\langle\vx,\vy\rangle_{\avg}+\norm*{\vy}_{2,\avg}^2\right)
        =\sigma_W^2\norm*{\vx-\vy}_{2,\avg}^2.
    \]
    Taking nonnegative square roots here and in the diagonal Gram identity proves \cref{eqn:tools-matmul-coefficient-norms}.
\end{proof}

Together, \cref{eqn:tools-matmul-gram-representation,eqn:tools-matmul-coefficient-norms} express the coordinates of \MatMul outputs through common Gaussian variables and control the representation coefficients by the queried inputs.

\subsection{Gaussian limits of scores}\label{app:tools-gaussian-score-limits}
We use products of the independent standard Gaussian families associated with $\fW_{\Qrole}$ and $\fW_{\Krole}$ to analyze score limits at deterministic histories.
We then describe successive evaluations of the limiting process conditional on preceding scores.

\begin{lemma}\label{lem:tools-gaussian-product-matrix-limit}
    We fix a finite interleaving of predictable executions, with $d_W$ standard Gaussian variables per coordinate index in the representation for matrix $\mW$.
    For each $n$, the vectors $(\vu_\alpha(n))_{1\le\alpha\le n}$ collecting the initial row and all added standard Gaussian variables are i.i.d.\ Gaussian with a distribution independent of $n$.
    Their independent standard Gaussian Q/K subvectors $\vxi_{\Qrole,\alpha}(n)$ and $\vxi_{\Krole,\alpha}(n)$ have fixed dimensions
    \[
        D_{\Qrole} = \sum_{W\in\fW_{\Qrole}}d_W,
        \qquad
        D_{\Krole} = \sum_{W\in\fW_{\Krole}}d_W.
    \]
    Define
    \begin{equation}\label{eqn:tools-gaussian-product-matrix}
        \mJ(n) = \frac{1}{\sqrt{n}} \sum_{\alpha = 1}^n
        \vxi_{\Qrole,\alpha}(n) \vxi_{\Krole,\alpha}(n)^\transpose.
    \end{equation}
    For every fixed finite set $I\subset\NN$ and all $n\ge\max I$,
    \[
        \left(\mJ(n),(\vu_\alpha(n))_{\alpha\in I}\right)
        \dto
        \left(\infmJ,(\infvu_\alpha)_{\alpha\in I}\right),
        \qquad \infmJ_{\beta,\gamma}\iid\fN(0,1),
        \qquad \infmJ\perp(\infvu_\alpha)_{\alpha\in I}.
    \]
    For every $r\in(0,\infty)$,
    \[
        \sup_n\EE\norm*{\mJ(n)}_{\mathrm{op}}^r<\infty.
    \]

    For $\vq$ and $\vk$ produced by \MatMul with matrices in $\fW_{\Qrole}$ and $\fW_{\Krole}$, respectively, let $\vl_{\vq}(n)\in\RR^{1\times D_{\Qrole}}$ and $\vl_{\vk}(n)\in\RR^{1\times D_{\Krole}}$ denote their coefficient rows padded with zeros.
    Their score satisfies
    \begin{equation}\label{eqn:tools-score-bilinear-representation}
        p(n) = \vl_{\vq}(n) \mJ(n) \vl_{\vk}(n)^\transpose.
    \end{equation}
    For any two scores $p^{(a)}(n),p^{(b)}(n)$ with endpoint pairs $(\vq^{(a)},\vk^{(a)})$ and $(\vq^{(b)},\vk^{(b)})$ from the same interleaving, including endpoints from different executions on the same matrices,
    \begin{equation}\label{eqn:tools-score-increment-bound}
        \left|p^{(a)}(n)-p^{(b)}(n)\right|
        \le\norm*{\mJ(n)}_{\mathrm{op}}
        \left(
            \norm*{\vl_{\vq^{(a)}}(n)-\vl_{\vq^{(b)}}(n)}_2
            \norm*{\vl_{\vk^{(a)}}(n)}_2
            +\norm*{\vl_{\vq^{(b)}}(n)}_2
            \norm*{\vl_{\vk^{(a)}}(n)-\vl_{\vk^{(b)}}(n)}_2
        \right).
    \end{equation}
\end{lemma}

\begin{proof}
    We write $\vy_\alpha(n)=\vectorize(\vxi_{\Qrole,\alpha}(n)\vxi_{\Krole,\alpha}(n)^\transpose)$.
    The vectors $\vy_\alpha(n)$ are i.i.d.\ and centered, with covariance matrix $\mI$ because
    \[
        \EE\left[\xi_{\Qrole,\beta,\alpha}(n)\xi_{\Krole,\gamma,\alpha}(n)\xi_{\Qrole,\beta',\alpha}(n)\xi_{\Krole,\gamma',\alpha}(n)\right]
        =\delta_{\beta,\beta'}\delta_{\gamma,\gamma'}.
    \]
    The multivariate central limit theorem gives
    \[
        \vectorize(\mJ(n))=\frac{1}{\sqrt{n}}\sum_{\alpha=1}^n\vy_\alpha(n)
        \dto\fN(\vzero,\mI_{D_{\Qrole}D_{\Krole}}).
    \]
    Thus the limiting matrix $\infmJ$ has i.i.d.\ standard Gaussian entries.

    Conditionally on $(\xi_{\Qrole,\beta,\alpha}(n))_{\alpha\le n}$, the entry $(\mJ(n))_{\beta,\gamma}$ is centered Gaussian with variance $V_\beta(n)=n^{-1}\sum_\alpha \xi_{\Qrole,\beta,\alpha}(n)^2$.
    For $r\ge2$, we set $C_r=\EE[|\xi|^r]$, where $\xi\sim\fN(0,1)$, and apply Jensen's inequality:
    \[
        \EE\left[|(\mJ(n))_{\beta,\gamma}|^r\right]
        =C_r\EE\left[V_\beta(n)^{r/2}\right]
        \le C_r\EE\left[n^{-1}\sum_\alpha|\xi_{\Qrole,\beta,\alpha}(n)|^r\right]
        =C_r^2.
    \]
    The fixed dimensions and $\norm{\mJ(n)}_{\mathrm{op}}\le\norm{\mJ(n)}_{\mathrm{F}}$ give uniform operator-norm moments for $r\ge2$; Lyapunov's inequality gives the same bounds for $0<r<2$.

    For such a set $I$ and $n\ge\max I$, we define
    \[
        \mJ^{(-I)}(n)=n^{-1/2}\sum_{\alpha\le n,\,\alpha\notin I}
        \vxi_{\Qrole,\alpha}(n)\vxi_{\Krole,\alpha}(n)^\transpose.
    \]
    Since $I$ is fixed, $\norm{\mJ(n)-\mJ^{(-I)}(n)}_{L^r}=\bigO(n^{-1/2})$ for every $r>0$.
    Now $\mJ^{(-I)}(n)$ is independent of $(\vu_\alpha(n))_{\alpha\in I}$ and has the same limit in distribution as $\mJ(n)$.
    The asserted joint convergence and independence follow from \cref{lem:tools-slutsky}.
    Substituting \cref{eqn:tools-matmul-gram-representation} gives \cref{eqn:tools-score-bilinear-representation}.
    Expanding the difference of the two bilinear forms gives \cref{eqn:tools-score-increment-bound} pointwise, even when the coefficients depend on $\mJ(n)$.
\end{proof}

We evaluate a common Gaussian process at locations determined by its already observed values.
Conditional on those observations, each additional evaluation vector has a Gaussian distribution.

\begin{lemma}\label{lem:tools-adaptive-gaussian-evaluation}
    We let $E$ be a compact metric space or a finite disjoint union of Euclidean spaces, and equip the space $C(E)$ of real-valued continuous functions with the topology of uniform convergence on compact subsets (the uniform-norm topology when $E$ is compact).
    Let $\fU$ be a centered Gaussian random element of $C(E)$ with continuous covariance function.
    Let $X_j=\Phi_j(Y_{<j})$ and $Y_j=\fU(X_j)$ for finitely many Borel maps $\Phi_j$, and write $\vy_{\mathrm{obs}}$ for these observations.
    Let $\vx$ collect the next evaluations at locations that are Borel functions of $\vy_{\mathrm{obs}}$.
    For each history value $\vy$, evaluate $\fU$ at the locations $\Phi_j(\vy_{<j})$ and at the next locations determined by $\vy$.
    Denote the resulting centered Gaussian vector by $(\vy_{\mathrm{obs},\vy},\vx_{\vy})$ and its covariance blocks by $\mSigma_{Y,\vy},\mSigma_{YX,\vy},\mSigma_{XY,\vy},\mSigma_{X,\vy}$.
    Then
    \begin{equation}\label{eqn:tools-adaptive-gaussian-conditional-law}
        \vx\given{\vy_{\mathrm{obs}}=\vy}
        \;\sim\fN\!\left(
            \mSigma_{XY,\vy}\mSigma_{Y,\vy}^\pinv\vy,
            \mSigma_{X,\vy}
            -\mSigma_{XY,\vy}\mSigma_{Y,\vy}^\pinv\mSigma_{YX,\vy}
        \right).
    \end{equation}
    We may choose these regular conditional distributions to depend Borel measurably on the observed history, including for singular $\mSigma_{Y,\vy}$.
    For a finite linear combination $\vd$ of process evaluations, write $\vd_{\vy}$ for its prior evaluation at these locations and $\Cov_{\vy}$ for covariance under that prior.
    If $\vd_{\vy}$ is centered and $\Cov_{\vy}(\vd_{\vy},\vy_{\mathrm{obs},\vy})=\mzero$, then
    \[
        \EE[\vd\given\vy_{\mathrm{obs}}=\vy]=\vzero,\qquad \Cov\left(\vd\given\vy_{\mathrm{obs}}=\vy\right)=\Cov_{\vy}(\vd_{\vy}).
    \]
\end{lemma}

\begin{proof}
    We induct on the number of observations, starting from the Gaussian prior.
    The preceding observations determine the next evaluation locations.
    Applying \cref{lem:tools-singular-gaussian-conditioning} to the current Gaussian posterior and the next evaluation vector is equivalent to conditioning the prior on the concatenated evaluations at these locations.
    Since the prior evaluations at these locations are centered, \cref{lem:tools-singular-gaussian-conditioning} gives \cref{eqn:tools-adaptive-gaussian-conditional-law}, including when the covariance blocks are singular.

    For either permitted $E$, $C(E)$ is Polish in the stated topology and joint evaluation $(f,x)\mapsto f(x)$ is continuous; for Euclidean components, we use a countable compact cube exhaustion.
    The random function therefore admits a Borel measurable regular conditional distribution $K(\vy,\cdot)$ given the observed history.
    Applying the preceding induction jointly with evaluations at finitely many predetermined points in a countable dense subset of $E$ gives, on one set of histories of full measure, their conditional Gaussian distributions.
    These determine $K$ because the dense-set evaluations generate the Borel sigma-field of $C(E)$, and continuity extends the stated mean and covariance to all locations.
    The continuous covariance function, Borel evaluation-location maps, and the Borel pseudoinverse map make the displayed conditional mean and covariance Borel measurable in $\vy$.
    Applying the same Gaussian conditioning formula to $(\vd_{\vy},\vy_{\mathrm{obs},\vy})$ proves the final identities, since the prior mean at these locations and cross-covariance vanish.
\end{proof}

\subsection{Uniform bounds and tightness of random functions}\label{app:tools-random-function-bounds-tightness}
We derive uniform norm and modulus bounds from high-order increment moments, allowing the normed codomain to vary with $n$.
For a fixed finite-dimensional codomain, these bounds give tightness in the uniform topology.
For a compact set $K$ and a normed space $E$, we write $C(K;E)$ for the space of continuous maps from $K$ to $E$, equipped with the uniform norm $\norm{F}_\infty\coloneqq\sup_{\vtau\in K}\norm{F(\vtau)}_E$.
\begin{lemma}\label{lem:tools-increment-bounds-tightness}
    We let $K\subset\RR^d$ be a compact cube, $(E(n),\norm{\cdot}_{E(n)})$ normed spaces, and $X(\cdot;n)\in C(K;E(n))$ random elements.
    Suppose there are $\vtau_0\in K$ and an unbounded set $\fQ\subset[2,\infty)$ such that, for every $q\in\fQ$, constants $C_q,M_q<\infty$ independent of $n$ satisfy
    \[
        \EE\left[\norm*{X(\vtau;n)-X(\vtau';n)}_{E(n)}^q\right]
        \le C_q\norm*{\vtau-\vtau'}_2^q,
    \]
    and $\sup_n\EE\norm{X(\vtau_0;n)}_{E(n)}^q\le M_q$.
    Define
    \[
        \omega(\delta;n)=\sup_{\norm*{\vtau-\vtau'}_2\le\delta}\norm*{X(\vtau;n)-X(\vtau';n)}_{E(n)}.
    \]
    Then the random variables $\sup_{\vtau\in K}\norm{X(\vtau;n)}_{E(n)}$ are tight as $n$ varies and, for every $\varepsilon>0$,
    \[
        \lim_{\delta\downarrow0}\sup_n\PP(\omega(\delta;n)>\varepsilon)=0.
    \]
    If $E(n)=E$ for all $n$ and $E$ is finite-dimensional, these conclusions imply tightness in $C(K;E)$ with the uniform norm.
\end{lemma}

\begin{proof}
    An affine change of coordinates reduces the proof to $K=[0,1]^d$ and changes only the constants in the bounds.
    We choose $q\in\fQ$ with $q>d$ and $0<\gamma<1-d/q$.
    For $j\ge0$, let $\fG_j=2^{-j}\ZZ^d\cap[0,1]^d$, and let $\fE_j$ consist of unordered pairs of grid points that differ by $2^{-j}$ in exactly one coordinate.
    Define
    \[
        H(n)\coloneqq\left(\sum_{j \ge 0} 2^{j \gamma q}
        \sum_{(\vu,\vv) \in \fE_j}\norm*{X(\vu;n)-X(\vv;n)}_{E(n)}^q\right)^{1/q}.
    \]
    There are at most $C_d2^{jd}$ edges, so
    \begin{equation}\label{eqn:tools-dyadic-increment-moment-bound}
        \EE[H(n)^q] \le C \sum_{j \ge 0}
        2^{-j(q(1-\gamma)-d)} < \infty.
    \end{equation}
    By \cref{eqn:tools-dyadic-increment-moment-bound}, $\sup_n\EE[H(n)^q]<\infty$ and $H(n)<\infty$ almost surely; each level-$j$ edge increment is at most $H(n)2^{-j\gamma}$.
    We set $\pi_j(\vtau)_\alpha=2^{-j}\floor{2^j\tau_\alpha}$ and, for distinct $\vtau,\vtau'$, choose $j$ with $2^{-(j+1)}<\norm{\vtau-\vtau'}_\infty\le2^{-j}$.
    We join $\pi_j\vtau$ to $\pi_j\vtau'$ by at most $C_d$ edges in $\fG_j$ and successive projections by at most $C_d$ edges at the finer level.
    The level-$j$ path and two refinement tails are thus bounded by $C_dH(n)\sum_{l\ge j}2^{-l\gamma}$.
    Letting the refinement level tend to infinity, continuity and $\norm{\cdot}_\infty\le\norm{\cdot}_2$ give
    \[
        \norm*{X(\vtau;n)-X(\vtau';n)}_{E(n)}
        \le C_{d,\gamma}H(n)\norm*{\vtau-\vtau'}_2^\gamma.
    \]
    This also yields
    \[
        \sup_{\vtau\in K}\norm*{X(\vtau;n)}_{E(n)}
        \le \norm*{X(\vtau_0;n)}_{E(n)}+C_{d,\gamma}H(n)\operatorname{diam}(K)^\gamma,
    \]
    so the uniform moment bounds at $\vtau_0$ and for $H(n)$ make the suprema tight.

    Since $\omega(\delta;n)\le C_{d,\gamma}H(n)\delta^\gamma$, Markov's inequality and \cref{eqn:tools-dyadic-increment-moment-bound} give
    \[
        \sup_n\PP(\omega(\delta;n)>\varepsilon)
        \le \varepsilon^{-q}C_{d,\gamma}^q\delta^{\gamma q}\sup_n\EE[H(n)^q]
        \to0\qquad(\delta\downarrow0).
    \]
    When $E(n)=E$ for all $n$ and $E$ is finite-dimensional, the paths with $\norm{X(\vtau_0;n)}_E\le R$ and $H(n)\le R$ are uniformly bounded and equicontinuous.
    By \cref{lem:tools-arzela-ascoli} applied coordinatewise and completeness of $C(K;E)$, this family has compact closure.
    Finally,
    \[
        \sup_n\PP\left(\norm*{X(\vtau_0;n)}_{E(n)}>R \enspace \text{or} \enspace H(n)>R\right)
        \le R^{-q}\left(M_q+\sup_n\EE[H(n)^q]\right)
        \to0\qquad(R\to\infty),
    \]
    proving tightness.
\end{proof}

\section{Proof of \NetsorDotPlus Master Theorem}\label{app:ndp-proof}
We prove \cref{thm:ndp-master} in three steps.
First, we treat scalar inputs and score histories as parameters and use \cref{app:tools} to prove joint convergence of the resulting random functions by induction over the computation events.
Next, we recursively substitute computed scalar-parent functions.
Finally, we evaluate at the actual initial scalars and score histories.
We obtain \cref{thm:nd-master} by restricting to \NetsorDot Programs.

\subsection{Preliminaries and induction hypotheses}\label{app:ndp-proof-preliminaries}

\paragraph{Fixed arguments.}
Fix the initial scalars $\vvartheta$ and the score history $\vp$.
For each \MomentDot output $\theta^{(i)}$ used as a scalar input, replace every such input by the same value $t_i$.
Write $\vt=(t_i)_i$ and
\[
    \vtau=(\vvartheta,\vp,\vt),\qquad \vtau'=(\vvartheta',\vp',\vt'),
\]
omitting $\vt$ when it is empty.
We still compute the scores and \MomentDot outputs, but subsequent operations use the corresponding entries of $\vp$ and $\vt$ in the order specified by the program.
At both finite and infinite width, we treat $\vt$ as a parameter until \cref{app:ndp-proof-scalar-substitution}.
Since the initial scalars may depend on the matrices, we substitute their actual values in \cref{app:ndp-proof-history-evaluation} without conditioning on them.

\paragraph{Joint executions.}
We run the program at finitely many deterministic argument values on the same matrices and initial array.
We interleave complete batches in a prescribed order preserving each execution's topological order, using the predictable-query convention of \cref{app:tools-gaussian-conditioning}.
We index the computation events by $m=1,\dots,M$, starting with the initial vectors at $m=0$.
We process each event jointly across the executions and may stop before the next score computation.
An entire score vector $\vp^\lambda$ counts as one event.
Let $\lambda(m)$ count the score vectors completed through event $m$, with $\lambda(0)=0$.
A \MatMul batch, \NonlinDotPlus or \MomentDot leaves this count unchanged, so such an event belongs to stage $\lambda(m)+1$ and uses $\vp^{<\lambda(m)+1}=\vp^{\le\lambda(m)}$.
As in \cref{app:ndp-limiting-variables}, each vector or scalar at position $j$ uses $\vp^{\le\lambda_j}$.
For $i\prec j$, the history for $\theta^{(i)}$ is $\vp^{\le\lambda_i}=\Trunc_{\le\lambda_i}\vp^{\le\lambda_j}$.

Let $\rowwise_\alpha^{(m)}(\vtau;n)$ collect the $\alpha$-th coordinates of the vectors computed through event $m$, in program order.
We construct the limiting row functions $\rowwise^{(m)}(\vtau)$ and the Gaussian score process as in \cref{def:ndp-limiting-laws}, with $t_i$ in place of each computed scalar input in \ZNonlinDotPlus and \ZMomentDot.
Write $\rowwise_\alpha^{(m)}(\vtau)$ for the copy at coordinate $\alpha$.
We recover the functions of \cref{def:ndp-limiting-laws} after the substitution in \cref{lem:ndp-proof-functional-limits-after-substitution}.

At each coordinate index, we use one common random row function across stages, argument values and executions.
For a retained vector $\vh$, $\rowwise_\alpha^{\vh,(m)}$ denotes its component, with the same convention at finite width.
We omit the superscript $(m)$ when the event is clear.
Indexing the scores as in \cref{def:ndp-limiting-laws}, we write
\[
    \vp^\lambda(\vtau;n)=\left(p_t^\lambda(\vtau;n)\right)_{t=1}^{d_\lambda},
    \qquad
    \infvp^\lambda(\vtau)=\left(\infp_t^\lambda(\vtau)\right)_{t=1}^{d_\lambda}.
\]

For each distinct Q/K pair in $\vp^\lambda$, we take its first occurrence as its representative.
Let $\Uniq^\lambda$ extract the representatives in program order and $\Dup^\lambda$ copy them back to all their original positions.
For example, if $\vp^\lambda$ has three entries and only the first and third come from the same Q/K pair, then
\[
    \Uniq^\lambda(a,b,c)=(a,b),
    \qquad
    \Dup^\lambda(a,b)=(a,b,a).
\]
Both maps are linear and depend only on the program.
Define
\[
    \vp_{\mathrm{rep}}^\lambda(\vtau;n)\coloneqq\Uniq^\lambda\vp^\lambda(\vtau;n),
    \qquad
    \infvp_{\mathrm{rep}}^\lambda(\vtau)\coloneqq\Uniq^\lambda\infvp^\lambda(\vtau).
\]
Without regularization, we have
\[
    \vp^\lambda(\vtau;n)=\Dup^\lambda\vp_{\mathrm{rep}}^\lambda(\vtau;n),
    \qquad
    \infvp^\lambda(\vtau)=\Dup^\lambda\infvp_{\mathrm{rep}}^\lambda(\vtau).
\]

\paragraph{Induction hypotheses.}
After event $m$, we maintain four assertions.
The first three assertions concern the functions of $\vtau=(\vvartheta,\vp,\vt)$, while \ihScalars$(m)$ concerns the functions of $(\vvartheta,\vp)$ obtained by substituting the computed scalars.
We consider any finite list of deterministic arguments under the common coupling described above.
\begin{description}
    \item[\phantomsection\label{itm:ndp-proof-induction-empirical-moments}{\ihMoments$(m)$}] For every finite family $(\psi_a)_{a=1}^A$ of pseudo-Lipschitz tests with possibly different orders $d_a<\infty$, and each deterministic argument $\vtau$, the empirical moments satisfy
    \[
        \frac{1}{n}\sum_{\alpha=1}^{n}\psi_a(\rowwise_\alpha(\vtau;n);\vtau)
        \pto
        \EE\left[ \psi_a(\rowwise(\vtau);\vtau) \right]
    \]
    under the joint law of the limiting coordinates at $\vtau$.
    The limits hold jointly over this finite family of tests and any finite list of deterministic argument values.
    We include all Gram and cross-Gram tests required by the combined execution, including cross-execution products, and the \MomentDot integrands in this family.
    These empirical moments are uniformly integrable.

    \item[\phantomsection\label{itm:ndp-proof-induction-coordinate-laws}{\ihLaw$(m)$}] For distinct indices $\alpha_1,\dots,\alpha_b\ge1$,
    \[
        \left(\rowwise_{\alpha_c}(\vtau;n)\right)_{c=1}^b
        \dto\left(\rowwise_{\alpha_c}(\vtau)\right)_{c=1}^b
    \]
    jointly over the given argument values.
    Different $c$ give independent copies of the same random function.

    \item[\phantomsection\label{itm:ndp-proof-induction-score-process}{\ihScores$(m)$}] Jointly with \ihLaw$(m)$ and over the same argument values,
    \[
        \left(\vp_{\mathrm{rep}}^\lambda(\vtau;n)\right)_{\lambda\le\lambda(m)}
        \dto\left(\infvp_{\mathrm{rep}}^\lambda(\vtau)\right)_{\lambda\le\lambda(m)}.
    \]
    The limiting score process defined by \ZScore with external scalar inputs $\vt$ is centered Gaussian and independent of the limiting random row functions.
    For scores $p^{(a)},p^{(b)}$ with endpoint pairs $(\vq^{(a)},\vk^{(a)})$ and $(\vq^{(b)},\vk^{(b)})$, its covariance is
    \[
        \Cov\left(
            \infp^{(a)}(\vtau),
            \infp^{(b)}(\vtau')
        \right)
        =
        \EE\left[
            Z^{\vq^{(a)}}(\vtau)
            Z^{\vk^{(a)}}(\vtau)
            Z^{\vq^{(b)}}(\vtau')
            Z^{\vk^{(b)}}(\vtau')
        \right].
    \]
    Applying $\Dup^\lambda$ restores each score to all its positions in $\vp^\lambda$.

    \item[\phantomsection\label{itm:ndp-proof-induction-scalar-substitution}{\ihScalars$(m)$}] Substituting the computed scalars in program order preserves joint convergence in distribution of the score, row, empirical moment and scalar functions, locally uniformly in $(\vvartheta,\vp)$.
    Each scalar function converges locally uniformly in probability to its deterministic continuous limit $\inftheta^{(j)}$, with each $i\prec j$ evaluated at $\vp^{\le\lambda_i}$.
\end{description}
The bounds in \cref{lem:ndp-proof-moment-increment-bounds} give uniform integrability for each test in \ihMoments$(m)$, uniformly in width, on compact argument sets and over $\zeta\in[0,1]$ when regularization is present.

\paragraph{Proof organization.}
After the base case and moment estimates, we establish \ihMoments$(m)$ in \cref{app:ndp-proof-empirical-limits} and prove \ihLaw$(m)$ and \ihScores$(m)$ jointly in \cref{app:ndp-proof-coordinate-score-limits}.
We then obtain functional convergence and substitute scalar parents in \cref{app:ndp-proof-scalar-substitution}.
Finally, \cref{app:ndp-proof-history-evaluation} evaluates these functions at the actual initial scalars and recursively generated scores.

\subsection{Base case}\label{app:ndp-proof-base-case}
At $m=0$ the rows are i.i.d.\ copies of $Z^{\fV}$ for all argument values, so \ihLaw$(0)$ holds.
Every pseudo-Lipschitz test has polynomial growth by \cref{lem:pseudo-lipschitz-calculus} and hence finite moments of all orders under the Gaussian law.
Thus \cref{lem:tools-uniform-pseudo-lipschitz-averaging} gives \ihMoments$(0)$, including the initial Gram and cross-Gram entries.
The same argument applies when we include the independent auxiliary Gaussian vectors used below.
Since no scores or \MomentDot outputs have been computed, \ihScores$(0)$ and \ihScalars$(0)$ are vacuous.

\subsection{Inductive case: setup}\label{app:ndp-proof-increment-bounds}
Assume the four assertions after event $m-1$ and fix the external arguments $\vtau$.
For \MatMul, all inputs in a batch are known before we observe any of its outputs, so \cref{lem:tools-predictable-query-posterior,lem:tools-matmul-gram-representation} apply.
With the scalar inputs and history treated as parameters, \NonlinDotPlus applies a pseudo-Lipschitz map coordinatewise and \MomentDot averages such a map over the coordinates.
If event $m$ computes $\vp^\lambda$, then $\lambda=\lambda(m)$ and we form the scores for all available Q/K pairs with at least one new vector.

We first prove moment and increment bounds by induction over the operations.
These bounds are uniform in $n$ and in the perturbation parameter introduced below, and give both uniform integrability of the empirical moments and tightness of the random functions.

\begin{lemma}\label{lem:ndp-proof-moment-increment-bounds}
    We fix a finite combined execution $\fE$ with the external-read convention of \cref{app:ndp-proof-preliminaries}, a compact cube $K\subset\RR^d$, and a finite family $\Psi$ of pseudo-Lipschitz row tests containing all \MomentDot integrands in $\fE$, with orders and constants independent of $n$.
    For every vector $\vh$ and every \MomentDot or score scalar $T$ produced by $\fE$ and every $r,q\ge2$, a constant $C=C(\fE,K,\Psi,r,q)<\infty$, independent of $n$ and $\vtau,\vtau'\in K$, satisfies
    \begin{equation}\label{eqn:ndp-proof-moment-increment-bounds}
        \begin{aligned}
            \EE[\norm*{\vh(\vtau;n)}_{r,\avg}^q] + \EE[|T(\vtau;n)|^q] &\le C, \\
            \EE[\norm*{\vh(\vtau;n) - \vh(\vtau';n)}_{r,\avg}^q]
            +\EE[|T(\vtau;n) - T(\vtau';n)|^q] &\le C\norm*{\vtau - \vtau'}_2^q.
        \end{aligned}
    \end{equation}
    The same bounds hold for each coordinate $h_\alpha$ and, for each $\psi\in\Psi$, the average of its values over width coordinates for any finite row family.
    They also cover matrix inputs augmented by $\zeta\vu_{\mathrm{aux}}^{(j)}$, with independent standard-Gaussian initial vectors $\vu_{\mathrm{aux}}^{(j)}$ under one common coupling over $\zeta\in[0,1]$.
    Value bounds are uniform in $\zeta$.
    For $\zeta,\zeta'\in[0,1]$, increments between $(\vtau,\zeta)$ and $(\vtau',\zeta')$ have right-hand side $C(\norm{\vtau-\vtau'}_2+|\zeta-\zeta'|)^q$, with $C$ independent of $n,\vtau,\vtau',\zeta,\zeta'$.
\end{lemma}

\begin{proof}
    We prove \cref{eqn:ndp-proof-moment-increment-bounds} by induction over the finite sequence of operations simultaneously for all $r,q\ge2$, starting from Gaussian initial rows.
    By \cref{lem:pseudo-lipschitz-calculus}, finite compositions of the coordinatewise maps have polynomial growth.
    For \MatMul, we interleave the two executions being compared on the same matrices with common initial and auxiliary rows.
    Let $\vxi_{W,\alpha}$ collect the finitely many independent standard Gaussian variables used for $\mW$ in the combined exposure.
    By \cref{eqn:tools-matmul-gram-representation,eqn:tools-matmul-coefficient-norms},
    \begin{equation}\label{eqn:ndp-proof-matmul-coordinate-bounds}
        \begin{aligned}
            | (\mW\vx)_\alpha | &\le \sigma_W\norm*{\vx}_{2,\avg}\norm*{\vxi_{W,\alpha}}, \\
            | (\mW\vx - \mW\vx')_\alpha | &\le
            \sigma_W\norm*{\vx - \vx'}_{2,\avg}\norm*{\vxi_{W,\alpha}}.
        \end{aligned}
    \end{equation}
    H\"older gives
    \begin{equation}\label{eqn:ndp-proof-matmul-increment-bound}
        \EE\left[\norm*{\mW\vx - \mW\vx'}_{r,\avg}^{q}\right]
        \le \sigma_W^q
        \left(\EE[\norm*{\vx - \vx'}_{2,\avg}^{2q}]\right)^{1/2}
        \left(\EE
        \left[\left(n^{-1} \sum_\alpha\norm*{\vxi_{W,\alpha}}^r\right)^{2q/r}\right]\right)^{1/2}.
    \end{equation}
    Gaussian moments and Jensen's inequality with an integer exponent at least $\max\set{1,2q/r}$ bound the last factor uniformly in $n$.
    By the induction hypothesis for $\vx-\vx'$ with exponents $2$ and $2q$, the square root of the first expectation is at most $C\norm{\vtau-\vtau'}_2^q$.
    The same argument gives the bounds on the values and on individual coordinates.

    For a pseudo-Lipschitz map $\phi$ of order $d_\phi$, we stack its vector/scalar inputs, including constant scalar columns, in $\mU$.
    With the row norm of \cref{app:tools-uniform-lln}, the pseudo-Lipschitz inequality and empirical H\"older give
    \begin{equation}\label{eqn:ndp-proof-pseudo-lipschitz-increment-bound}
        \norm*{\phi(\mU) - \phi(\mU')}_{r,\avg}
        \le C\norm*{\mU - \mU'}_{2r,\avg}
        \left(1 +\norm*{\mU}_{2r(d_\phi-1),\avg}^{d_\phi-1}
        +\norm*{\mU'}_{2r(d_\phi-1),\avg}^{d_\phi-1}\right).
    \end{equation}
    Polynomial growth, H\"older's inequality and the row-wise pseudo-Lipschitz bound give the bounds on values, increments and individual coordinates.
    For each $\psi\in\Psi$, including the \MomentDot integrands, the same estimates bound the corresponding empirical moments and their increments in $L^q$ uniformly in $n$.
    Since $q\ge2$, these bounds imply the uniform integrability used in $\ihMoments$ and in removing the regularization.

    For a score $T=T(\vtau;n)$, write $T'=T(\vtau';n)$ and let $\vl_{\Qrole},\vl_{\Krole}$ be its padded endpoint coefficient rows, with primes at $\vtau'$.
    By \cref{eqn:tools-score-bilinear-representation,eqn:tools-score-increment-bound} and the uniform operator-norm moments of \cref{lem:tools-gaussian-product-matrix-limit}, H\"older at three equal exponents gives
    \[
        \norm*{T-T'}_{L^q}
        \le C_q\norm*{\vl_{\Qrole}-\vl_{\Qrole}'}_{L^{3q}}
        \norm*{\vl_{\Krole}}_{L^{3q}}
        +C_q\norm*{\vl_{\Qrole}'}_{L^{3q}}
        \norm*{\vl_{\Krole}-\vl_{\Krole}'}_{L^{3q}}
        \le C\norm*{\vtau-\vtau'}_2.
    \]
    Here \cref{eqn:tools-matmul-coefficient-norms} and preceding-input $3q$-moment bounds give the last inequality; omitting differences gives the value bound.
    The bound is uniform in $n$ and remains valid when the endpoint coefficients depend on $\mJ(n)$.
    Finally, under the common auxiliary-row coupling, $\zeta\vu_{\mathrm{aux}}^{(j)}$ is pseudo-Lipschitz in its row and $\zeta$ arguments.
    Treating $\zeta\in[0,1]$ as an additional deterministic argument, the same induction on $K\times[0,1]$ gives the regularization bounds.
\end{proof}

\subsection{\texorpdfstring{Inductive step: \ihMoments$(m)$}{Inductive step: Moments(m)}}\label{app:ndp-proof-empirical-limits}
We assume \ihMoments$(m-1)$, \ihLaw$(m-1)$ and \ihScores$(m-1)$ and first prove \ihMoments$(m)$ for each deterministic $\vtau$.
We identify the covariance data and the target joint row distribution for the empirical limits; joint convergence of finitely many coordinates and scores is established in the next subsection.

\begin{lemma}\label{lem:ndp-proof-deterministic-argument-empirical-limits}
    Fix finitely many deterministic arguments $\vtau=(\vvartheta,\vp,\vt)$ and run the program as in \cref{app:ndp-proof-preliminaries}.
    Let $\Psi$ be a finite family of pseudo-Lipschitz tests of finite orders, including the products needed for the Gram matrices within and across executions and all \MomentDot integrands.
    Then, jointly over these arguments and $\psi_a\in\Psi$,
    \[
        \frac{1}{n}\sum_{\alpha=1}^n\psi_a(\rowwise_\alpha(\vtau;n);\vtau)
        \pto\EE[\psi_a(\rowwise(\vtau);\vtau)].
    \]
    The empirical moments are uniformly integrable and their limits are finite and deterministic.
    In particular, each \MomentDot output converges in probability to the expectation of its integrand.
    For each $\mW$, the limiting coordinates of its outputs are jointly centered Gaussian with
    \begin{equation}\label{eqn:ndp-proof-matmul-covariance}
        \Cov\left(Z^{\mW\vx}(\vtau),Z^{\mW\vy}(\vtau')\right)
        =\sigma_W^2\EE\left[Z^{\vx}(\vtau)Z^{\vy}(\vtau')\right],
    \end{equation}
    even when $\vx$ or $\vy$ depends on earlier outputs of $\mW$.
    These Gaussian families are mutually independent for distinct matrices and independent of the initial row.
    Together with the initial law and the coordinatewise maps, they determine the joint row law even for singular covariances.
\end{lemma}

\begin{proof}
    By \cref{eqn:tools-matmul-gram-representation}, we can write the outputs of each $\mW$ at coordinate $\alpha$ as $\mL_W(n)\vxi_{W,\alpha}(n)$, with one row of $\mL_W(n)$ for each use of $\mW$ across the executions.
    Let $\vu_\alpha^0(n)$ contain the initial and auxiliary coordinates.
    Then $\vu_\alpha(n)=(\vu_\alpha^0(n),(\vxi_{W,\alpha}(n))_W)$ are i.i.d.\ Gaussian vectors across $\alpha$, with independent standard Gaussian vectors $\vxi_{W,\alpha}(n)$ independent of $\vu_\alpha^0(n)$.
    Substituting $\mL_W(n)\vxi_{W,\alpha}(n)$ for the corresponding \MatMul outputs and composing the coordinatewise maps with $\psi_a$, we obtain
    \begin{equation}\label{eqn:ndp-proof-gaussian-row-test-representation}
        \psi_a(\rowwise_\alpha(\vtau;n);\vtau)=F(\vu_\alpha(n);\ve(n)),
        \qquad \ve(n)=(\vtau,(\mL_W(n))_W).
    \end{equation}
    By \cref{lem:pseudo-lipschitz-calculus}, $F$ is pseudo-Lipschitz of finite order and has polynomial growth.
    The bounds in \cref{lem:ndp-proof-moment-increment-bounds,eqn:tools-matmul-coefficient-norms} give uniform integrability of the tests and tightness of $\ve(n)$.
    We therefore apply \cref{lem:tools-uniform-pseudo-lipschitz-averaging} at $\ve(n)$, which may depend on the Gaussian rows:
    \begin{equation}\label{eqn:ndp-proof-gaussian-averaging-error}
        \frac{1}{n} \sum_\alpha F(\vu_\alpha(n); \ve(n))
        -\EE_{\vu}[F(\vu; \ve(n))]\ \pto 0.
    \end{equation}

    In $\EE_{\vu}$ we integrate over an independent copy of $\vu$ with $\ve$ fixed.
    Writing $F(\vu;\ve)=\widetilde F(\vu^0,(\mL_W\vxi_W)_W;\vtau)$, we see that this expectation depends on each $\mL_W$ only through $\mSigma_W=\mL_W\mL_W^\transpose$:
    \[
        \EE_{\vu}[F(\vu;\ve)]
        =\EE\left[\widetilde F\left(\vu^0,(\mSigma_W^{1/2}\vxi_W^\prime)_W;\vtau\right)\right],
    \]
    where the $\vxi_W^\prime$ are independent standard Gaussian vectors independent of $\vu^0$.
    On bounded sets of arguments and covariances, the integrand is bounded by a single polynomial in the norms of these Gaussian vectors and $\vu^0$ by \cref{lem:pseudo-lipschitz-calculus}.
    Since the positive semidefinite square root is continuous even at singular matrices, dominated convergence gives continuity in the arguments and covariances.
    Let $\ve$ consist of the same $\vtau$ and any factors of the limiting covariances.
    Then
    \[
        \mSigma_W(n)\pto\infmSigma_W\ \text{for all }W
        \quad\Longrightarrow\quad
        \EE_{\vu}[F(\vu;\ve(n))]\pto\EE_{\vu}[F(\vu;\ve)].
    \]
    We do not need convergence of $\mL_W(n)$.

    We induct over the finite combined sequence of operations from the initial-row law of large numbers.
    At a matrix event, preceding Gram and cross-Gram tests of the already constructed batch inputs and \cref{eqn:tools-matmul-gram-representation} give
    \[
        \mSigma_W(n)
        =\mL_W(n)\mL_W(n)^\transpose
        =\sigma_W^2\mH_W(n)^\transpose\mH_W(n)/n
        \pto\infmSigma_W.
    \]
    The entry for $\mW\vx$ at $\vtau$ and $\mW\vy$ at $\vtau'$ gives \cref{eqn:ndp-proof-matmul-covariance}.
    The limiting Gram matrices determine the joint Gaussian law of all \MatMul coordinates, including repeated uses of a matrix, for which the conditional law follows from \cref{lem:tools-singular-gaussian-conditioning}.
    Composing with the coordinatewise maps determines the joint row law.
    By continuity of the expectation above and \cref{eqn:ndp-proof-gaussian-averaging-error}, we obtain the asserted convergence for every $\psi_a\in\Psi$, in particular for the \MomentDot integrands.
    Since a score computation adds no vector or \MomentDot output in the auxiliary executions, this also proves \ihMoments$(m)$ at a score computation.
\end{proof}

\subsection{\texorpdfstring{Inductive step: \ihLaw$(m)$ and \ihScores$(m)$}{Inductive step: Law(m) and Scores(m)}}\label{app:ndp-proof-coordinate-score-limits}
With \ihMoments$(m)$ established in \cref{app:ndp-proof-empirical-limits}, we now prove \ihLaw$(m)$ and \ihScores$(m)$ jointly, still treating $\vt$ as a parameter.
At a \MomentDot event, both assertions are inherited because no rows or scores are added.

To make the limiting input Gram matrices positive definite, we perturb each input to a matrix multiplication.
Index the individual inputs by $j$ in the order of computation and denote the corresponding matrix by $\mW^{(j)}$.
Using the same initial array and matrices, we replace each input by
\[
    \vx^{(j),\zeta}=\vx^{(j)}+\zeta\vu_{\mathrm{aux}}^{(j)},\qquad 0\le\zeta\le1,
\]
where $\vx^{(j)}$ is computed from the preceding perturbed vectors.
We suppress this dependence on $\zeta$ in $\vx^{(j)}$ and $Z^{\vx^{(j)}}$.
The $\vu_{\mathrm{aux}}^{(j)}$ are independent standard Gaussian vectors, independent of the initial array and matrices, with a separate draw for each use even at repeated arguments.
We use the same draws for all $\zeta$ and recover the original program at $\zeta=0$.
We first let $n\to\infty$ at fixed $\zeta>0$ and then let $\zeta\downarrow0$.

\begin{lemma}\label{lem:ndp-proof-deterministic-argument-joint-limits}
    Fix finitely many deterministic arguments $\vtau=(\vvartheta,\vp,\vt)$, pairwise distinct coordinate indices $\alpha_1,\dots,\alpha_b$ and a finite family $\Psi=\set{\psi_a}_{a=1}^A$ of pseudo-Lipschitz tests of finite orders, independent of $\zeta$.
    For the joint executions above, write $\rowwise_\alpha^\zeta(\vtau;n)$ for the row at coordinate $\alpha$ and $\rowwise_\alpha^\zeta(\vtau)$ for its limit, and set
    \[
        T_\psi^\zeta(\vtau;n)\coloneqq
        n^{-1}\sum_{\alpha=1}^{n}\psi\left(
            h_\alpha^{(1),\zeta}(\vtau;n),\dots,h_\alpha^{(k),\zeta}(\vtau;n);\vtau
        \right).
    \]
    For each fixed $\zeta\in(0,1]$, the full scores, their projections onto the original representative positions, the rows $(\rowwise_{\alpha_c}^\zeta(\vtau;n))_{c=1}^b$ and the empirical moments $T_\psi^\zeta(\vtau;n)$ converge jointly in distribution over the given arguments and tests.
    The limiting rows are independent across distinct coordinates and independent of the centered Gaussian score vector.
    At the same coordinate, different executions retain the dependence induced by the shared matrices and initial row.
    The empirical limits are finite and deterministic:
    \[
        T_\psi^\zeta(\vtau;n)
        \pto
        \EE\left[\psi(\rowwise^\zeta(\vtau);\vtau)\right],
    \]
    where $\rowwise^\zeta$ denotes the limiting row used in $\psi$.

    The limiting \MatMul coordinates satisfy \cref{eqn:ndp-proof-matmul-covariance} with the perturbed inputs.
    For scores $p^{(a),\zeta},p^{(b),\zeta}$ formed from $(\vq^{(a),\zeta},\vk^{(a),\zeta})$ and $(\vq^{(b),\zeta},\vk^{(b),\zeta})$, respectively, we have
    \begin{equation}\label{eqn:ndp-proof-regularized-score-covariance}
        \Cov\left(
            \infp^{(a),\zeta}(\vtau),
            \infp^{(b),\zeta}(\vtau')
        \right)
        =
        \EE\left[
            Z^{\vq^{(a),\zeta}}(\vtau)
            Z^{\vk^{(a),\zeta}}(\vtau)
            Z^{\vq^{(b),\zeta}}(\vtau')
            Z^{\vk^{(b),\zeta}}(\vtau')
        \right].
    \end{equation}
    After $n\to\infty$ and then $\zeta\downarrow0$, we obtain consistent finite-dimensional joint distributions of the unregularized rows, scores and empirical coordinates.
    The row blocks remain mutually independent across distinct coordinates and independent of the centered Gaussian score vector; each $\rowwise_{\alpha_c}$ retains one coupling across executions and argument values, with almost sure equality whenever the same vector is evaluated at the same argument value and coordinate index.
\end{lemma}

\begin{proof}
    We first fix $\zeta>0$.
    Under the common regularized row law, the new $Z^{\vu_{\mathrm{aux}}^{(j)}}$ is independent of $Z^{\vx^{(j)}}$ and all preceding augmented-input coordinates.
    Thus \cref{lem:ndp-proof-deterministic-argument-empirical-limits} identifies the augmented row law and gives, for coefficients $a_i$ on preceding inputs of the same matrix,
    \begin{equation}\label{eqn:ndp-proof-regularized-residual-variance}
        \begin{aligned}
            &\EE\left[
            \left(Z^{\vx^{(j)}}+\zeta Z^{\vu_{\mathrm{aux}}^{(j)}}-\sum_{i<j:\,\mW^{(i)}=\mW^{(j)}}a_i(Z^{\vx^{(i)}}+\zeta Z^{\vu_{\mathrm{aux}}^{(i)}})\right)^2
            \right]\\
            &\qquad=\EE\left[
            \left(Z^{\vx^{(j)}}-\sum_{i<j:\,\mW^{(i)}=\mW^{(j)}}a_i(Z^{\vx^{(i)}}+\zeta Z^{\vu_{\mathrm{aux}}^{(i)}})\right)^2
            \right]+\zeta^2.
        \end{aligned}
    \end{equation}
    For $\mW^{(j)}$, let $\infmG_{\mathrm{in}}^\zeta$ be the limiting Gram of the preceding augmented inputs, $\infvc^\zeta$ its cross-Gram with $Z^{\vx^{(j)}}+\zeta Z^{\vu_{\mathrm{aux}}^{(j)}}$, and $\infd^\zeta=\EE[(Z^{\vx^{(j)}}+\zeta Z^{\vu_{\mathrm{aux}}^{(j)}})^2]$, with empirical analogues $\mG_{\mathrm{in}}^\zeta(n),\vc^\zeta(n),d^\zeta(n)$.
    The residual identity gives
    \[
        \infd^\zeta-(\infvc^\zeta)^\transpose(\infmG_{\mathrm{in}}^\zeta)^{-1}\infvc^\zeta\ge\zeta^2,
        \qquad
        \inftau_\zeta^2
        =\sigma_W^2\left(\infd^\zeta-(\infvc^\zeta)^\transpose(\infmG_{\mathrm{in}}^\zeta)^{-1}\infvc^\zeta\right)
        \ge\sigma_W^2\zeta^2>0.
    \]
    Starting from the empty old family, this bound makes every limiting union Gram positive definite.
    By \cref{lem:ndp-proof-deterministic-argument-empirical-limits}, the empirical Grams converge and are invertible with probability tending to one; \cref{eqn:tools-matmul-gram-representation} then gives
    \[
        \begin{aligned}
            \vbeta^\zeta(n)&=(\mG_{\mathrm{in}}^\zeta(n))^{-1}\vc^\zeta(n)\pto(\infmG_{\mathrm{in}}^\zeta)^{-1}\infvc^\zeta,\\
            (\tau_\zeta(n))^2&=\sigma_W^2\left(d^\zeta(n)-(\vc^\zeta(n))^\transpose(\mG_{\mathrm{in}}^\zeta(n))^{-1}\vc^\zeta(n)\right)
            \pto\inftau_\zeta^2\ge\sigma_W^2\zeta^2.
        \end{aligned}
    \]
    Inducting over the finite query list gives the deterministic lower-triangular limit $\infmL_W^\zeta$ of the coefficient matrix $\mL_W^\zeta(n)$:
    \begin{equation}\label{eqn:ndp-proof-regularized-gram-factor-limit}
        \mL_W^\zeta(n)\pto\infmL_W^\zeta.
    \end{equation}
    The covariances are given by \cref{eqn:ndp-proof-matmul-covariance}; for a reused matrix, the conditional covariance is the corresponding Schur complement.

    In particular, the rows corresponding to $\vq$ and $\vk$ in \cref{eqn:ndp-proof-regularized-gram-factor-limit} converge to deterministic limits:
    \[
        \vl_{\vq}^\zeta(\vtau;n)\pto\infvl_{\vq}^\zeta(\vtau),\qquad
        \vl_{\vk}^\zeta(\vtau;n)\pto\infvl_{\vk}^\zeta(\vtau).
    \]
    By \cref{eqn:tools-score-bilinear-representation,lem:tools-gaussian-product-matrix-limit,lem:tools-slutsky}, the scores converge jointly in distribution, with
    \[
        \infp^\zeta(\vtau)=\infvl_{\vq}^\zeta(\vtau)\infmJ\left(\infvl_{\vk}^\zeta(\vtau)\right)^\transpose.
    \]
    All these limits are linear functions of the same Gaussian matrix $\infmJ$, so they are jointly centered Gaussian with covariance \cref{eqn:ndp-proof-regularized-score-covariance} and independent of $(\infvu_{\alpha_c})_{c=1}^b$.
    At a score computation $\lambda=\lambda(m)$, we keep the full vector $\vp^{\lambda,\zeta}(\vtau;n)$ because independent perturbations can separate scores that coincide at $\zeta=0$.
    Write $\infvp^{\lambda,\zeta}(\vtau)$ for its limit.
    Applying $\Uniq^\lambda$ to both vectors gives the representatives as in \cref{app:ndp-proof-preliminaries}, so by \cref{lem:tools-continuous-mapping},
    \[
        \vp^{\lambda,\zeta}(\vtau;n)\dto\infvp^{\lambda,\zeta}(\vtau),\qquad
        \vp_{\mathrm{rep}}^{\lambda,\zeta}(\vtau;n)\dto\infvp_{\mathrm{rep}}^{\lambda,\zeta}(\vtau).
    \]
    At $\zeta>0$, different executions use distinct auxiliary vectors even at the same coordinate.
    The continuous mapping theorem gives the limiting rows by applying the coordinatewise maps at $\vtau$.
    By \cref{lem:ndp-proof-deterministic-argument-empirical-limits,lem:tools-slutsky}, the \MomentDot outputs and empirical moments converge jointly with these rows and scores to their deterministic limits at these arguments.

    We now remove the perturbations under the common coupling of the original and regularized executions.
    Predictability and \cref{eqn:ndp-proof-moment-increment-bounds} give
    \begin{equation}\label{eqn:ndp-proof-regularization-removal-bound}
        \begin{aligned}
            \sup_n\EE\left[|T^\zeta(n)-T^0(n)|^q\right]
            &\le C_q\zeta^q,\\
            \sup_n\EE\left[\norm*{\vh^\zeta(n)-\vh^0(n)}_{r,\avg}^q\right]
            &\le C_{q,r}\zeta^q.
        \end{aligned}
    \end{equation}
    Here $T^\zeta(n)$ denotes any one of the vector coordinates, \MomentDot outputs, scores or quantities $T_\psi^\zeta(\vtau;n)$ at the chosen arguments; for scores we use \cref{eqn:tools-score-increment-bound}.
    Let $\vy^\zeta(n)\in\RR^D$ collect the retained coordinate rows, all prescribed scores, scalar outputs and the quantities $T_\psi^\zeta(\vtau;n)$ for $\psi\in\Psi$, including the endpoints used below.
    This family and $D$ stay fixed over $\zeta\in[0,1]$.
    By \cref{lem:ndp-proof-moment-increment-bounds}, for every $p\ge2$,
    \[
        \sup_{n,\,0\le\zeta\le1}\EE\left[\norm*{\vy^\zeta(n)}_2^p\right]
        \le M_p<\infty.
    \]
    For $\zeta\in(0,1]$, let $\nu_\zeta$ be the limiting law of $\vy^\zeta(n)$ as $n\to\infty$.
    The uniform $p$-th-moment bound passes to each $\nu_\zeta$ by \cref{lem:tools-portmanteau}.
    Markov's inequality then gives uniform tightness of both the finite-width laws and $\set{\nu_\zeta:0<\zeta\le1}$.
    For probability laws $\nu,\nu'$ on $\RR^D$, use the bounded--Lipschitz metric
    \[
        d_{\mathrm{BL}}(\nu,\nu')\coloneqq
        \sup_{\substack{\norm*{f}_\infty\le1\\\Lip(f)\le1}}
        \left|\int f\,\dif\nu-\int f\,\dif\nu'\right|,
    \]
    over $f:\RR^D\to\RR$.
    By \cref{eqn:ndp-proof-regularization-removal-bound} and the triangle inequality, taking the width limit at fixed $\zeta,\zeta'>0$ gives
    \[
        d_{\mathrm{BL}}(\nu_\zeta,\nu_{\zeta'})\le C(\zeta+\zeta'),
        \qquad
        \limsup_n d_{\mathrm{BL}}(\Law(\vy^0(n)),\nu_\zeta)\le C\zeta.
    \]
    By tightness and \cref{lem:tools-prokhorov}, there is a sequence $\zeta_j\downarrow0$ along which $\nu_{\zeta_j}$ converges weakly to some $\nu_0$.
    Since $d_{\mathrm{BL}}$ metrizes weak convergence on $\RR^D$ \citep[Theorem~11.3.3]{dudley2002}, the preceding bounds give
    \[
        \begin{aligned}
            d_{\mathrm{BL}}(\nu_\zeta,\nu_0)
            &\le\liminf_{j\to\infty}C(\zeta+\zeta_j)=C\zeta,\\
            \limsup_{n\to\infty}d_{\mathrm{BL}}(\Law(\vy^0(n)),\nu_0)
            &\le C\zeta+d_{\mathrm{BL}}(\nu_\zeta,\nu_0)\le2C\zeta.
        \end{aligned}
    \]
    Thus $\nu_\zeta$ converges to the unique law $\nu_0$ and $\vy^0(n)\dto\nu_0$, taking $n\to\infty$ at fixed $\zeta$ before $\zeta\downarrow0$.

    Under the coupling above, the moment bound makes $(\vy^0(n),\vy^{\zeta_1}(n),\dots,\vy^{\zeta_k}(n))$ tight for any $\zeta_1,\dots,\zeta_k>0$.
    A joint subsequential limit has marginals $\nu_\zeta,\nu_0$; we write $\infY_i^\zeta\coloneqq(\infvy^\zeta)_i$ for its scalar entries, also at $\zeta=0$.
    Applying \cref{lem:tools-portmanteau} to the nonnegative continuous function $(\vu,\vv)\mapsto\norm*{\vu-\vv}_2^q$ transfers the removal estimate:
    \[
        \EE\left[\norm*{\infvy^\zeta-\infvy^0}_2^q\right]
        \le C_q\zeta^q.
    \]
    It also transfers the coordinate estimates, allowing comparisons of limiting rows and covariance products without convergence of the unregularized Gaussian coefficients.

    For each $\psi\in\Psi$ and each $p\ge2$, the uniform $p$-moment bound gives, with $B>0$ and $\chi_B(t)=\max\set{-B,\min\set{t,B}}$,
    \[
        \sup_{n,\,0\le\zeta\le1}\EE\left[
            \left|T^\zeta(n)-\chi_B(T^\zeta(n))\right|
        \right]
        \le C_p B^{1-p}
        \to 0\qquad(B\to\infty).
    \]
    Applying \cref{lem:tools-portmanteau} to $t\mapsto|t-\chi_B(t)|$ gives the same bound under each $\nu_\zeta$, so truncation identifies the unbounded empirical coordinates with the deterministic limits from \cref{lem:ndp-proof-deterministic-argument-empirical-limits}.
    For two entries representing the same quantity, argument value and coordinate index, their finite-width counterparts agree at $\zeta=0$.
    The joint limit and transferred removal estimates give
    \[
        \infY_i^0=\infY_j^0,
        \qquad
        \EE\left[
            \left|\infY_i^\zeta-\infY_j^\zeta\right|^q
        \right]\le C_q\zeta^q.
    \]
    Uniqueness of $\nu_0$ transfers the finite-width restriction identities to the limit.
    Thus the limiting rows retain their common coordinate coupling across these executions and argument values.

    For any two retained limiting row coordinates $\infY_i^\zeta,\infY_j^\zeta$, the transferred $L^2$ estimates and H\"older give
    \[
        \left|\EE[\infY_i^\zeta \infY_j^\zeta]-\EE[\infY_i^0\infY_j^0]\right|
        \le\norm*{\infY_i^\zeta-\infY_i^0}_{L^2}\norm*{\infY_j^\zeta}_{L^2}
        +\norm*{\infY_i^0}_{L^2}\norm*{\infY_j^\zeta-\infY_j^0}_{L^2}\le C\zeta.
    \]
    Thus the centered covariances of the limiting endpoint coordinates converge to their unregularized values at the given arguments.
    As in \cref{lem:ndp-proof-deterministic-argument-empirical-limits}, the full covariance matrices and their continuous positive semidefinite square roots identify the joint distribution of the unregularized limiting \MatMul output coordinates, including reused matrices and singular covariances.
    The covariances of these blocks satisfy \cref{eqn:ndp-proof-matmul-covariance}.
    For scores $p^{(a)},p^{(b)}$ with endpoint pairs $(\vq^{(a)},\vk^{(a)})$ and $(\vq^{(b)},\vk^{(b)})$, independence of the Q/K Gaussian families gives
    \begin{equation}\label{eqn:ndp-proof-deterministic-argument-score-covariance}
        \begin{aligned}
            \Cov\left(
                \infp^{(a)}(\vtau),
                \infp^{(b)}(\vtau')
            \right)
            &=
            \Cov\left(
                Z^{\vq^{(a)}}(\vtau),
                Z^{\vq^{(b)}}(\vtau')
            \right)
            \Cov\left(
                Z^{\vk^{(a)}}(\vtau),
                Z^{\vk^{(b)}}(\vtau')
            \right)\\
            &=
            \EE\left[
                Z^{\vq^{(a)}}(\vtau)
                Z^{\vk^{(a)}}(\vtau)
                Z^{\vq^{(b)}}(\vtau')
                Z^{\vk^{(b)}}(\vtau')
            \right].
        \end{aligned}
    \end{equation}
    At $\zeta=0$, the equality of repeated scores at finite width passes to the limit by continuity:
    \[
        \infvp^\lambda(\vtau)
        =\Dup^\lambda\Uniq^\lambda\infvp^\lambda(\vtau)
        =\Dup^\lambda\infvp_{\mathrm{rep}}^\lambda(\vtau).
    \]
    The factorization of the joint characteristic function for $\zeta>0$ passes to $\nu_0$, so the rows at distinct coordinates remain mutually independent and independent of the centered Gaussian scores.
    Continuity of the coordinatewise maps identifies the remaining row coordinates, completing the identification of $\nu_0$ together with the scalar and empirical limits above.
\end{proof}

\subsection{\texorpdfstring{Inductive step: \ihScalars$(m)$}{Inductive step: Scalars(m)}}\label{app:ndp-proof-scalar-substitution}
To prove \ihScalars$(m)$, we first promote the limits from \cref{app:ndp-proof-empirical-limits,app:ndp-proof-coordinate-score-limits} to joint functional convergence on the external argument space $(\vvartheta,\vp,\vt)$.
We then substitute scalar-parent functions in topological order, leaving $(\vvartheta,\vp)$ as arguments.
For each retained scalar $\theta^{(j)}$ computed by \MomentDot, let $f_j(\vtau;n)$ be its value before this substitution; unused external-read coordinates have no effect.
For a pseudo-Lipschitz row test $\psi$, set
\[
    f_\psi(\vtau;n)\coloneqq
    \frac{1}{n}\sum_{\alpha=1}^{n}
    \psi(\rowwise_\alpha(\vtau;n);\vtau).
\]

\begin{lemma}\label{lem:ndp-proof-functional-limits-before-substitution}
    With $\vtau=(\vvartheta,\vp,\vt)$ as in \cref{app:ndp-proof-preliminaries}, fix finitely many \MomentDot outputs, a finite family $\Psi=\set{\psi_a}_{a=1}^A$ of pseudo-Lipschitz tests of finite orders and pairwise distinct coordinate indices $\alpha_1,\dots,\alpha_b$.
    On every compact cube $K\subset\RR^d$, the scores, rows $(\rowwise_{\alpha_c}(\cdot;n))_{c=1}^b$, scalar functions $(f_j(\cdot;n))_j$ and empirical moments $(f_{\psi_a}(\cdot;n))_{a=1}^A$ converge jointly in distribution in the product of the corresponding spaces $C(K;E)$ with the uniform topology.
    The limiting row functions are independent copies across coordinate indices, independent of the score process, with the same copy used across arguments and executions at each index.
    With $\vt$ still a free argument, $f_j$ and $f_\psi(\vtau)=\EE[\psi(\rowwise(\vtau);\vtau)]$ are deterministic and continuous, so
    \[
        \sup_{\vtau\in K}|f_j(\vtau;n)-f_j(\vtau)|\pto0,
        \qquad
        \sup_{\vtau\in K}|f_\psi(\vtau;n)-f_\psi(\vtau)|\pto0.
    \]
\end{lemma}

\begin{proof}
    The sample paths are continuous by composition, and \cref{eqn:ndp-proof-moment-increment-bounds,lem:tools-increment-bounds-tightness} give tightness on $K$.
    By \cref{lem:ndp-proof-deterministic-argument-empirical-limits,lem:ndp-proof-deterministic-argument-joint-limits}, the finite-dimensional distributions converge jointly.
    These limits determine the joint law of the continuous functions since evaluations on a countable dense subset of $K$ generate the Borel sigma-field.
    The same argument gives independence of the limiting row functions across coordinates and their independence of the score process.
    Since the scalar and empirical limits are deterministic, convergence to them is uniform in probability on $K$.
    Taking an increasing sequence of compact cubes exhausting the domain gives the result for locally uniform convergence.
\end{proof}

We now substitute the computed scalars in program order.
For each \MomentDot output $\theta^{(j)}$, define
\[
    \widehat f_j(\vvartheta,\vp^{\le\lambda_j};n)
    =f_j\left(\vvartheta,\vp^{\le\lambda_j},
    (\widehat f_i(\vvartheta,\vp^{\le\lambda_i};n))_{i\prec j};n\right),
\]
where $\vp^{\le\lambda_i}=\Trunc_{\le\lambda_i}\vp^{\le\lambda_j}$.
The recursion includes all $i\prec j$, even when $\theta^{(i)}$ enters through a vector, but each operation uses only its specified inputs.
In the limit we substitute $\inftheta^{(i)}(\vvartheta,\vp^{\le\lambda_i})$ for $t_i$.
With $\vtau=(\vvartheta,\vp^{\le\lambda_j})$, \ZMomentDot in \cref{def:ndp-limiting-laws} then gives the following target, with all vector inputs evaluated at the same coordinate:
\begin{equation}\label{eqn:ndp-proof-scalar-limit-after-substitution}
    \inftheta^{(j)}(\vvartheta,\vp^{\le\lambda_j})
    =\EE\left[\phi^{(j)}\left(Z^{\vu^{(1)}}(\vtau),\dots,Z^{\vu^{(k)}}(\vtau);
    \vvartheta,\infvtheta_j^{<}(\vvartheta,\vp^{\le\lambda_j}),
    \vp^{\le\lambda_j}\right)\right].
\end{equation}
We use the same substitution in vector, matrix-batch and score computations.

\begin{lemma}\label{lem:ndp-proof-functional-limits-after-substitution}
    At each step in program order, substituting the previously computed scalar functions preserves the joint convergence in distribution of \cref{lem:ndp-proof-functional-limits-before-substitution}, now locally uniformly in $(\vvartheta,\vp)$.
    For every \MomentDot output $\theta^{(j)}$, the limit $\inftheta^{(j)}$ in \cref{eqn:ndp-proof-scalar-limit-after-substitution} is deterministic and continuous, and for every compact $K$ in its domain,
    \[
        \sup_{(\vvartheta,\vp^{\le\lambda_j})\in K}
        \left|\widehat f_j(\vvartheta,\vp^{\le\lambda_j};n)
        -\inftheta^{(j)}(\vvartheta,\vp^{\le\lambda_j})\right|\pto0.
    \]
    Each scalar ancestor $i\prec j$ uses its own projected history $\vp^{\le\lambda_i}$, with $\lambda_i\le\lambda_j$.
    At each coordinate index, all retained components use the same copy of the random row function.
\end{lemma}

\begin{proof}
    We proceed by induction in program order, starting from \cref{app:ndp-proof-base-case} and using \cref{lem:ndp-proof-functional-limits-before-substitution}.
    For a scalar $\theta^{(j)}$ computed by \MomentDot, we write $\vtau=(\vvartheta,\vp^{\le\lambda_j})$ and use the local abbreviations
    \[
        \begin{aligned}
            \vt_n(\vtau)&=(\widehat f_i(\vvartheta,\vp^{\le\lambda_i};n))_{i\prec j},\\
            \vt_\infty(\vtau)&=(\inftheta^{(i)}(\vvartheta,\vp^{\le\lambda_i}))_{i\prec j}.
        \end{aligned}
    \]
    We abbreviate $f_j(\vvartheta,\vp^{\le\lambda_j},\vt;n)$ as $f_j(\vtau,\vt;n)$, and use the corresponding abbreviations for the limiting and composed functions.
    The defining expectation for $f_j$ and the already identified limiting parent functions give $f_j(\vtau,\vt_\infty(\vtau))=\inftheta^{(j)}(\vtau)$ as in \cref{eqn:ndp-proof-scalar-limit-after-substitution}.

    Fix a compact set $K$ of initial-scalar and history arguments.
    The continuous deterministic limiting parent functions have compact images.
    By induction, the finite-width parent functions converge locally uniformly in probability, so both argument graphs lie in a common deterministic compact set $K'$ with probability tending to one.
    On this event,
    \[
        \sup_{\vtau\in K}
        \left|\widehat f_j(\vtau;n)-\inftheta^{(j)}(\vtau)\right|
        \le
        \sup_{(\vtau,\vt)\in K'}
        \left|f_j(\vtau,\vt;n)-f_j(\vtau,\vt)\right|
        +
        \sup_{\vtau\in K}
        \left|f_j(\vtau,\vt_n(\vtau))-f_j(\vtau,\vt_\infty(\vtau))\right|.
    \]
    The first term tends to zero in probability by \cref{lem:ndp-proof-functional-limits-before-substitution}.
    The induction hypothesis and uniform continuity of $f_j$ on $K'$ give the same conclusion for the second term.
    By \cref{lem:tools-slutsky}, these scalar functions converge jointly with the raw score and random row functions.

    Composition is continuous for locally uniform convergence, so \cref{lem:tools-continuous-mapping} gives joint convergence of the resulting row, score, empirical moment and scalar functions.
    Substitution in the coordinatewise maps and expectations gives \ZNonlinDotPlus and \ZMomentDot in \cref{def:ndp-limiting-laws}, including \cref{eqn:ndp-proof-scalar-limit-after-substitution}.
    Substitution in the covariance formulas gives the Gaussian families in \ZMatMul and the Gaussian process in \ZScore.
    Since the limiting scalars are deterministic functions of $(\vvartheta,\vp)$, these substitutions preserve the common copy at each coordinate and the independence of the row functions and score process.
    This proves \ihScalars$(m)$.
\end{proof}

Henceforth, we omit $\vt$ after substituting $\widehat f_i$ at finite width and $\inftheta^{(i)}$ in the limit, each evaluated at its own history $\vp^{\le\lambda_i}$.

\subsection{Completion of the \NetsorDotPlus master theorem}\label{app:ndp-proof-history-evaluation}

We now evaluate the composed functions from \cref{lem:ndp-proof-functional-limits-after-substitution} at the actual initial scalars and score histories.

\begin{lemma}\label{lem:ndp-proof-history-evaluation}
    Suppose $\vvartheta(n)\asto\infvvartheta$ for deterministic $\infvvartheta$.
    Fix finitely many events and pairwise distinct coordinate indices $\alpha_1,\dots,\alpha_b$.
    For each such event $m$, write $\lambda=\lambda(m)$ and $\fH^\lambda=\sigma(\infvp^{\le\lambda})$, with $\fH^0$ trivial.
    Use the composed row functions $\rowwise^{(m)}(\infvvartheta,\vp^{\le\lambda})$ of \cref{lem:ndp-proof-functional-limits-after-substitution}, setting unused future arguments to zero and using the same copy $\rowwise_{\alpha_c}^{(m)}$ at coordinate $\alpha_c$ across events.
    For any finite family of vector coordinates, pseudo-Lipschitz tests of finite orders and \MomentDot outputs at these events, the completed histories, coordinates, empirical moments and scalar outputs converge jointly in distribution.
    Each computed scalar $\theta^{(j)}$, including any terminal readout, has limit $\inftheta^{(j)}(\infvvartheta,\infvp^{\le\lambda_j})$, with each $i\prec j$ evaluated at $\infvp^{\le\lambda_i}$.
    The history and row limits are
    \begin{equation}\label{eqn:ndp-proof-history-evaluation-limit}
        \begin{aligned}
            \infvp^{\le0} &= \varnothing,\\
            \infvp^\lambda &= \left(\infp_t^\lambda(\infvvartheta,\infvp^{<\lambda})\right)_{t=1}^{d_\lambda},
            &&1\le\lambda\le\Lambda,\\
            \rowwise_{\alpha_c,\mathrm{actual}}^{(m)} &= \rowwise_{\alpha_c}^{(m)}(\infvvartheta,\infvp^{\le\lambda}),
            &&\lambda=\lambda(m),\quad c\in[b].
        \end{aligned}
    \end{equation}
    Conditional on $\fH^\lambda$, the rows at indices $\alpha_1,\dots,\alpha_b$ are independent copies with law $\Law\left(\rowwise^{(m)}(\infvvartheta,\infvp^{\le\lambda})\given\fH^\lambda\right)$.
    The limiting empirical function $f_{\psi,m}$ after event $m$ satisfies
    \begin{equation}\label{eqn:ndp-proof-conditional-empirical-limit}
        f_{\psi,m}(\infvvartheta, \infvp^{\le\lambda})
        = \EE\left[
            \psi(\rowwise_{\alpha_c,\mathrm{actual}}^{(m)})\given\fH^\lambda
        \right].
    \end{equation}
\end{lemma}

\begin{proof}
    For deterministic $\vvartheta$, acyclicity and the lower-history rule give at each of these events
    \begin{equation}\label{eqn:ndp-proof-finite-width-evaluation-identities}
        \begin{aligned}
            \vp^{\le0}(n)&=\varnothing,\\
            \vp^\lambda(n)&=\Dup^\lambda\vp_{\mathrm{rep}}^\lambda(\vvartheta,\vp^{<\lambda}(n);n),
            &&1\le\lambda\le\Lambda,\\
            h_\alpha(n)&=\rowwise_\alpha^{\vh,(m)}(\vvartheta,\vp^{\le\lambda}(n);n).
        \end{aligned}
    \end{equation}
    By \cref{app:ndp-proof-preliminaries}, the corresponding limiting score functions satisfy
    \[
        \infvp^\lambda(\infvvartheta,\vp^{<\lambda})
        =\Dup^\lambda\infvp_{\mathrm{rep}}^\lambda(\infvvartheta,\vp^{<\lambda}).
    \]
    In the actual program we substitute $\vvartheta(n)$ for $\vvartheta$.
    Since $\vvartheta(n)\asto\infvvartheta$ with deterministic $\infvvartheta$, \cref{lem:ndp-proof-functional-limits-after-substitution,lem:tools-slutsky} give joint convergence of the composed functions and the initial scalars.
    Evaluation is continuous for locally uniform convergence, so we can apply \cref{lem:tools-continuous-mapping} successively to
    \[
        (F,\vtau)\longmapsto(F,\vtau,F(\vtau)).
    \]
    Starting with the empty history, we append each score vector in turn and then evaluate the row, empirical and scalar functions at their respective histories.
    This gives \cref{eqn:ndp-proof-history-evaluation-limit} jointly with all these evaluations.
    For a history $\vy$ through stage $\lambda-1$, the evaluation at stage $r\le\lambda$ uses $(\infvvartheta,\Trunc_{<r}\vy)$.
    Applying \cref{lem:tools-adaptive-gaussian-evaluation} to the common score process at these arguments gives the conditional law in \ZScore of \cref{def:ndp-limiting-laws}.

    For a computed \MomentDot output $\theta^{(j)}$, we use the exact identity $\theta^{(j)}(n)=\widehat f_j(\vvartheta(n),\vp^{\le\lambda_j}(n);n)$.
    On any compact set containing the evaluation arguments, the error against $\inftheta^{(j)}(\vvartheta(n),\vp^{\le\lambda_j}(n))$ is bounded by the uniform error of the scalar functions.
    Tightness and \cref{lem:ndp-proof-functional-limits-after-substitution} therefore give
    \begin{equation}\label{eqn:ndp-proof-scalar-evaluation-error}
        \theta^{(j)}(n)
        -\inftheta^{(j)}(\vvartheta(n),\vp^{\le\lambda_j}(n))
        \pto0.
    \end{equation}
    Every scalar ancestor $i\prec j$ uses $\vp^{\le\lambda_i}(n)$ and converges jointly to its value at $\infvp^{\le\lambda_i}$.

    The history $\infvp^{\le\lambda}$ is a function of the score process, which is independent of the limiting row functions.
    Thus, conditional on $\fH^\lambda$, the rows at distinct coordinates are independent copies evaluated at the same history.
    For each deterministic history $\vp$,
    \[
        f_{\psi,m}(\infvvartheta,\vp)
        =\EE\left[\psi(\rowwise^{(m)}(\infvvartheta,\vp))\right].
    \]
    Evaluating at $\vp=\infvp^{\le\lambda}$ and using the same independence gives \cref{eqn:ndp-proof-conditional-empirical-limit}.
\end{proof}

\begin{proof}[Proof of \cref{thm:ndp-master}]
    Apply \cref{lem:ndp-proof-history-evaluation} jointly to the given finite collection of events, coordinates, scalar outputs and tests.
    This gives \cref{thm:ndp-master}\cref{it1:ndp-master-joint-limit}, including conditional independence across distinct coordinate indices.
    For \cref{thm:ndp-master}\cref{it2:ndp-master-empirical-moment-limit}, fix an event $m$ and a test $\psi$, and write $\lambda=\lambda(m)$ and $\vtau=(\infvvartheta,\infvp^{\le\lambda})$.
    By \cref{eqn:ndp-proof-conditional-empirical-limit}, we have
    \begin{equation}\label{eqn:ndp-proof-joint-score-empirical-limit}
        \left(\vp^{\le\lambda}(n),\frac{1}{n}\sum_{\alpha=1}^{n}
        \psi(h_\alpha^{(1)}(n),\dots,h_\alpha^{(k)}(n))\right)
        \dto
        \left(\infvp^{\le\lambda},
        \EE\left[\psi(Z^{\vh^{(1)}}(\vtau),\dots,Z^{\vh^{(k)}}(\vtau))\given\fH^\lambda\right]\right).
    \end{equation}

    The same joint convergence includes every computed scalar, with each $i\prec j$ evaluated at $\infvp^{\le\lambda_i}$.
    In particular, a terminal \MomentDot readout satisfies $\rho^{(j)}(n)\dto\inftheta^{(j)}(\infvvartheta,\infvp^{\le\lambda_j})$.
    Setting $\vtau=(\infvvartheta,\infvp^{\le\lambda_j})$ in \cref{eqn:ndp-proof-scalar-limit-after-substitution} gives
    \begin{equation}\label{eqn:ndp-proof-scalar-readout-limit}
        \inftheta^{(j)}(\infvvartheta,\infvp^{\le \lambda_j})
        =\EE\left[\phi^{(j)}(Z^{\vu^{(1)}}(\vtau),\dots,Z^{\vu^{(k)}}(\vtau);\infvvartheta,
        \infvtheta_j^{<}(\infvvartheta,\infvp^{\le \lambda_j}),\infvp^{\le \lambda_j})\given\fH^{\lambda_j}\right].
    \end{equation}
    The initial scalars retain their almost-sure deterministic limit from \cref{stp:ndp-initialization}.
    Together these limits give \cref{thm:ndp-master}, jointly for all histories, rows, empirical moments and scalar outputs in these finite families.
\end{proof}

\begin{proof}[Proof of \cref{thm:nd-master}]
    We replace each application of \NonlinDot in a \NetsorDot Program by \NonlinDotPlus with empty additional scalar arguments, take $\fC=\varnothing$, and do not use \MomentDot.
    Then \ihScalars$(m)$ is vacuous and $\fJ=\varnothing$ after every event.
    The conditional law in \ZScore reduces to that of \cref{def:nd-limiting-laws}.
    The remaining conclusions of \cref{thm:ndp-master} give \cref{thm:nd-master}.
\end{proof}

\end{document}